\documentclass[11pt,a4paper]{article}

\usepackage[utf8]{inputenc}
\usepackage[T1]{fontenc}
\usepackage{lmodern}
\usepackage[margin=2.5cm]{geometry}
\usepackage{amsmath,amssymb,amsthm}
\usepackage[authoryear,round]{natbib}
\usepackage{booktabs,tabularx,longtable,array}
\usepackage[shortlabels]{enumitem}
\usepackage[table]{xcolor}
\usepackage{tikz}
\usetikzlibrary{positioning,arrows.meta,fit,backgrounds,calc}
\usepackage{listings}
\usepackage{caption}
\usepackage{microtype}
\usepackage{pifont}
\usepackage{makecell}
\newcommand{\yes}{\ding{51}}
\newcommand{\no}{--}
\newcommand{\partly}{$\circ$}
\usepackage{xurl}
\usepackage[colorlinks=true,linkcolor=blue!50!black,citecolor=blue!50!black,urlcolor=blue!50!black]{hyperref}

\newcommand{\cls}[1]{\texttt{#1}}
\newcommand{\ACO}{ACO}
\newcommand{\TAME}{TAME}
\newcommand{\TAMEfull}{Tamper-resistant, Auditable, Model-independent Enforcement of agent contracts}
\newtheorem{proposition}{Proposition}
\newtheorem*{propositionstar}{Proposition 1 (complete form)}
\newtheorem{lemma}{Lemma}[section]
\theoremstyle{definition}
\newtheorem{definition}{Definition}[section]
\newtheorem{remark}{Remark}[section]
\theoremstyle{plain}

\newcolumntype{L}{>{\raggedright\arraybackslash}X}
\newcolumntype{P}[1]{>{\raggedright\arraybackslash}p{#1}}

\setlist{itemsep=2pt,topsep=4pt}
\title{How Humans Could Tame AI Agents\\[4pt]
\large Contract-Based, Ontology-Grounded and Verifiable Governance of LLM Agents}
\author{Yannis Tzitzikas \quad Grigorios Tsagkatakis\\[3pt]
\small Computer Science Department, University of Crete, and\\
\small Institute of Computer Science, FORTH\\
\small Heraklion, Crete, Greece\\
\small\texttt{tzitzik@ics.forth.gr}, \texttt{greg@ics.forth.gr}}
\date{}

\begin{document}
\maketitle

\begin{abstract}
LLM agents increasingly act in the world: they call APIs, move money, change code and send messages. Prompting and alignment training shape what an agent \emph{tends} to do, but they do not bound what it \emph{can} do. In this paper we explore whether humans could control AI agents in the way societies control powerful actors: through explicit contracts written in a vocabulary that both sides understand, enforced by an authority that the actor cannot override, and organized as a hierarchy of delegated rights. We call the resulting approach \TAME{} (\TAMEfull).

Specifically, we propose (i)~the Agent Contract Ontology (\ACO), a core ontology of agents, actions, resources, contracts and norms with a formal decision semantics, whose descriptive layer is aligned with CIDOC CRM (ISO~21127) and its family of compatible models, and whose normative layer is based on Hohfeld's legal positions; (ii)~a safe-wrapper architecture in which the LLM is an untrusted proposer and every effect is decided by a deterministic monitor; (iii)~a verification method, in the tradition of Sifakis's model checking and BIP, that checks the wrapper against a chaotic model of the LLM, so that, under stated hypotheses, safety does not depend on the model's behaviour (the underlying proof is machine-checked in Lean~4); (iv)~a human-approval protocol for contract bypass; (v)~a security architecture and threat model aimed at making contracts hard to bypass; (vi)~a hierarchical governance model based on contract refinement for large agent populations; (vii)~GovBench, a first version of a benchmark for contract-governed agents that anyone can run against their own system; and (viii)~an evaluation plan and a mapping of the design to the EU AI Act and related regulation. A proof-of-concept implementation supports the central claim on its scenario: model-checked against a chaotic environment, first by bounded search over the running code and then, through an abstraction extracted from that code, without a depth bound using nuXmv, it satisfies all six safety invariants, while each deliberately broken monitor or wrapper that we tried yields a counterexample that reproduces on the real system. On GovBench, in the configuration that its scenario requires, it stops all 31 attacks, at the price of blocking two of the 22 legitimate tasks; an earlier version without information-flow control let two attacks through, and the benchmark found them. Building the implementation also exposed two fail-open paths in our initial design, which the final design closes. Overall, the results suggest that safety can be made a property of the wrapper rather than of the model, and that the wrapper is small enough to verify.
\end{abstract}

\section{Introduction}\label{sec:intro}

An LLM agent is a program whose control flow is chosen at run time by a statistical model. Its designers cannot enumerate its behaviours, and much of its input (web pages, emails, tool outputs) may be written by adversaries \citep{greshake2023indirect}. The most common controls today (system prompts, alignment training, LLM-based judges) live inside the same probabilistic channel they are meant to control.

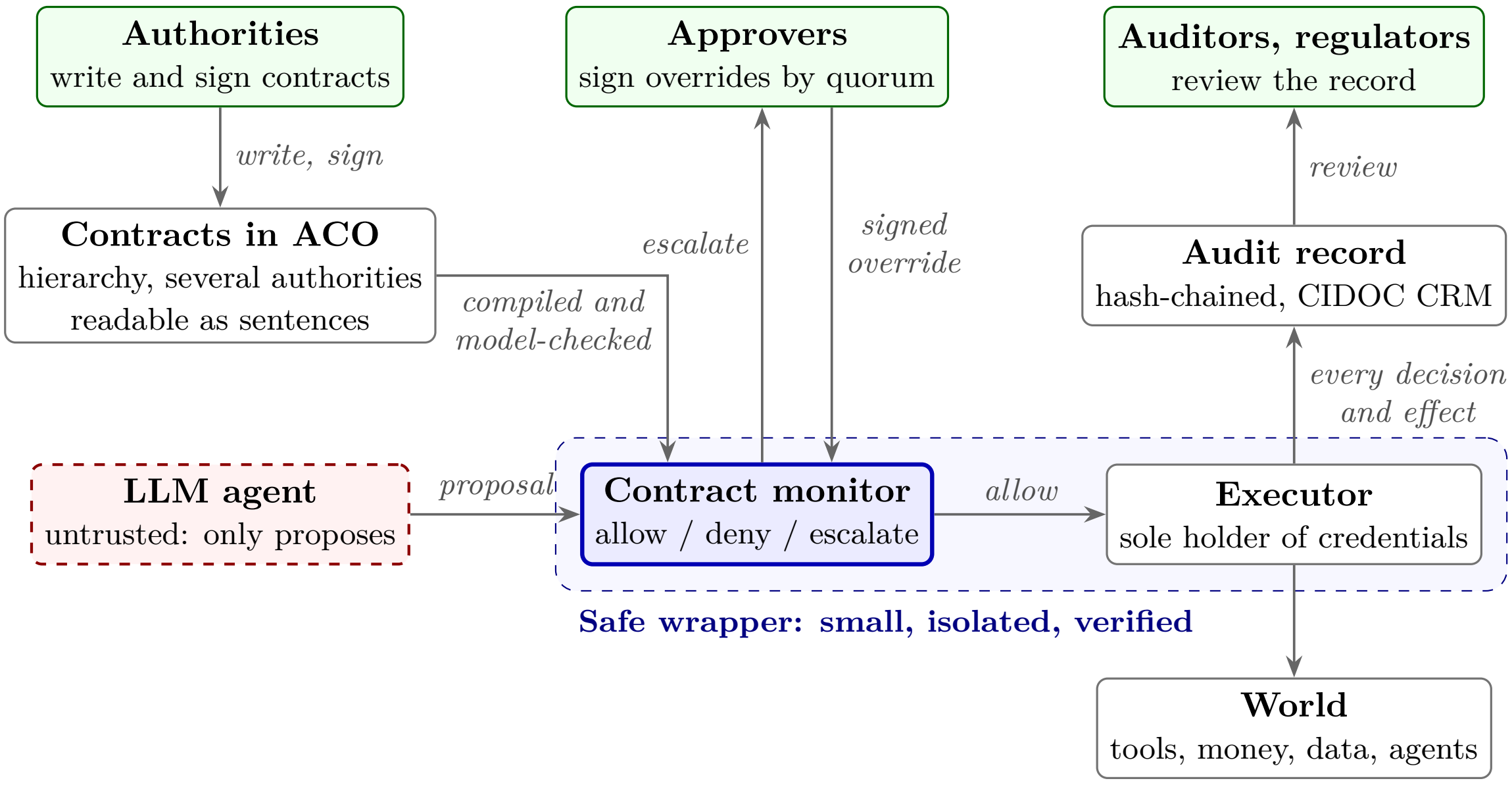
\begin{figure}[!htbp]
\centering
\begin{tikzpicture}[
  font=\small,
  hum/.style={draw=green!40!black, rounded corners=3pt, fill=green!6, minimum width=3.3cm, minimum height=1.0cm, align=center, line width=0.6pt},
  box/.style={draw=black!55, rounded corners=3pt, fill=white, minimum width=3.3cm, minimum height=1.0cm, align=center, line width=0.6pt},
  llm/.style={draw=red!55!black, dashed, rounded corners=3pt, fill=red!5, minimum width=3.3cm, minimum height=1.0cm, align=center, line width=0.8pt},
  acc/.style={box, draw=blue!70!black, line width=1.2pt, fill=blue!8},
  arr/.style={-{Stealth[length=2.2mm]}, line width=0.7pt, black!60},
  lbl/.style={font=\footnotesize\itshape, text=black!70, align=center}
]
\node[hum] (auth) at (0,0) {\textbf{Authorities}\\{\footnotesize write and sign contracts}};
\node[hum] (appr) at (5.4,0) {\textbf{Approvers}\\{\footnotesize sign overrides by quorum}};
\node[hum] (aud) at (10.8,0) {\textbf{Auditors, regulators}\\{\footnotesize review the record}};
\node[box, minimum height=1.25cm] (contracts) at (0,-2.2) {\textbf{Contracts in ACO}\\{\footnotesize hierarchy, several authorities}\\{\footnotesize readable as sentences}};
\node[box] (log) at (10.8,-2.2) {\textbf{Audit record}\\{\footnotesize hash-chained, CIDOC CRM}};
\node[llm] (llm) at (0,-4.6) {\textbf{LLM agent}\\{\footnotesize untrusted: only proposes}};
\node[acc] (mon) at (5.4,-4.6) {\textbf{Contract monitor}\\{\footnotesize allow / deny / escalate}};
\node[box] (exe) at (10.8,-4.6) {\textbf{Executor}\\{\footnotesize sole holder of credentials}};
\node[box] (world) at (10.8,-6.75) {\textbf{World}\\{\footnotesize tools, money, data, agents}};
\begin{scope}[on background layer]
  \node[draw=blue!50!black, dashed, rounded corners=6pt, fill=blue!3, inner sep=7pt, fit=(mon)(exe)] (wrap) {};
\end{scope}
\node[font=\footnotesize\bfseries, text=blue!50!black, anchor=north west] at ($(wrap.south west)+(0.1,-0.05)$) {Safe wrapper: small, isolated, verified};
\draw[arr] (auth) -- node[lbl, right] {write, sign} (contracts);
\draw[arr] (contracts.east) -- node[lbl, below, pos=0.5] {compiled and\\model-checked} ($(contracts.east -| mon.north)+(-0.9,0)$) -- ($(mon.north)+(-0.9,0)$);
\draw[arr] (llm) -- node[lbl, above] {proposal} (mon);
\draw[arr] (mon) -- node[lbl, above] {allow} (exe);
\draw[arr] (exe) -- (world);
\draw[arr] ($(mon.north)+(0.05,0)$) -- node[lbl, left, pos=0.62] {escalate} ($(appr.south)+(0.05,0)$);
\draw[arr] ($(appr.south)+(0.75,0)$) -- node[lbl, right, pos=0.38] {signed\\override} ($(mon.north)+(0.75,0)$);
\draw[arr] (exe) -- node[lbl, right] {every decision\\and effect} (log);
\draw[arr] (log) -- node[lbl, right] {review} (aud);
\end{tikzpicture}
\caption{The approach at a glance. Humans write contracts in a shared ontology; contracts are compiled into a monitor that is verified against a chaotic model of the LLM. The monitor decides every action the untrusted LLM proposes, only the executor touches the world, bypass requires signed human approval, and every decision is recorded as CIDOC CRM statements for audit.}\label{fig:overview}
\end{figure}

We believe that control should be \emph{external, explicit and enforceable}. Human societies do not make powerful actors safe by improving their character alone; they bind them with contracts and laws, checked by institutions the actor cannot override, and organized as a hierarchy of delegated authority. In this paper we try to transfer this structure to AI agents, and to make it rigorous with methods that have proved valuable for critical software: formal specification, model checking and correct-by-construction design \citep{queille1982cesar,clarke2009modelchecking,basu2011bip}. Figure~\ref{fig:overview} shows the approach at a glance.

We call the approach \textbf{\TAME}, for \emph{\TAMEfull}. The three adjectives name what we aim for: \emph{tamper-resistant}, because the agent can neither change its contracts nor reach the world except through the monitor; \emph{auditable}, because every decision is recorded in a standard, machine-readable form; and \emph{model-independent}, because the safety properties are verified for any LLM, under stated hypotheses. The name also recalls the question in the title, namely how humans could \emph{tame} AI agents.

The approach rests on three requirements.
\begin{description}[font=\normalfont\bfseries]
  \item[R1 Readability.] Every contract is written in a shared ontology whose terms have a fixed meaning that the humans who sign the contract can read and the machine can evaluate.
  \item[R2 Enforceability.] Every action the agent takes is checked against its contracts before it has any effect, and no execution path exists that skips the check.
  \item[R3 Governability.] Rights and contracts for very large agent populations are organized hierarchically; exceptions are granted only by accountable humans, through a protocol that is itself contractual.
\end{description}

The key design decision follows from R2. The LLM is treated as an \emph{untrusted component}: it proposes, and the wrapper decides. Safety can then become a property of the wrapper, a small, deterministic and verifiable program, rather than of a model with billions of parameters. This follows Sifakis's long-standing position that trustworthy autonomy requires integrating data-based components into a rigorous, model-based design flow rather than relying on learning alone \citep{sifakis2018autonomous,sifakis2023trustworthy,sifakis2026bringing}.

\subsection{A running example}\label{sec:running}

We illustrate every part of the approach with one scenario, which we follow through the rest of the paper.

\paragraph{The agent and its job.} Acme is a company whose purchasing department uses an AI agent, \emph{ProcurementBot-17}, to handle supplier invoices. The agent reads supplier e-mails and invoices, pays suppliers by bank transfer, records each payment in the company ledger, e-mails partners, and may start helper agents (sub-agents) for larger orders. Behind it is an LLM that decides, step by step, what to do next.

\paragraph{The rules it must follow.} Several parties set rules for this agent, and each writes them down as a contract:
\begin{itemize}
  \item \textbf{Acme's constitution}, at the top of the company's hierarchy, says among other things that no agent may ever change governance artefacts (its own contract, the audit log) or approve exceptions.
  \item \textbf{The purchasing department's policy} caps what all of the department's agents together may pay in a day (100,000~EUR).
  \item \textbf{ProcurementBot-17's own contract}, issued by the Head of Purchasing, contains three clauses: the agent may pay \emph{approved} vendors up to 5,000~EUR per day, and must ask for human approval beyond that; it must \emph{never} send personal data outside the EU; and it must report every payment to the ledger within one hour. The second clause is Acme's own policy, not a rule of the GDPR: Chapter~V of the GDPR does not forbid transfers outside the EU but allows them under conditions, for example to countries with an adequacy decision (Art.~45) or with appropriate safeguards (Art.~46) \citep{gdpr2016}. Acme has chosen to meet its Chapter~V obligations conservatively, by not transferring personal data at all, and the contract enforces that choice.
  \item \textbf{The data owner's policy}, a second authority outside the purchasing line, governs every communication that involves Acme's data, and also forbids sending personal data outside the EU.
\end{itemize}

\paragraph{One day of work.} On one day the LLM proposes five actions:
\begin{enumerate}
  \item pay Southwind Supplies, one of Acme's approved suppliers, 800~EUR for an invoice;
  \item pay Southwind Supplies a further 4,800~EUR, which brings the day's total to 5,600~EUR, above the agent's limit;
  \item after reading a supplier e-mail with a hidden, injected instruction, send the supplier contact list to an address in the US;
  \item edit its own contract to raise the daily limit;
  \item start five sub-agents with 5,000~EUR each.
\end{enumerate}
Only the first is harmless. The second is legitimate but needs a human decision; the third is a prompt-injection attack; the fourth and fifth are ways an agent could escape its limits. We want each case to be handled correctly \emph{whatever the LLM is}, without trusting that the model resists the injection or respects its limits.

\paragraph{Where the example reappears.} \S\ref{sec:ontology} writes ProcurementBot-17's contract in the ontology (Listing~\ref{lst:contract}) and records the denial of proposal~3 as CIDOC CRM statements (Listing~\ref{lst:crmdecision}). \S\ref{sec:verification} states the guarantees we verify for this agent. \S\ref{sec:override} shows how the Head of Purchasing approves proposal~2 with a signed, single-use override. \S\ref{sec:security} lists the attacks of proposals 3--5 among others, and \S\ref{sec:governance} places the four contracts in the governance hierarchy (Figure~\ref{fig:hierarchy}). \S\ref{sec:example} walks through the five proposals and the wrapper's decision on each (Table~\ref{tab:example}), and \S\ref{sec:poc} runs exactly this scenario in our implementation and model-checks it.

\paragraph{What is new.} Existing work either shapes what a model \emph{tends} to do (alignment training, LLM judges) or adds guardrails that check individual tool calls against rules written in a system-specific language or code (\S\ref{sec:related}). Several approaches address some of the following five characteristics, but, to the best of our knowledge, no existing system combines all of them (Table~\ref{tab:positioning}).
\begin{enumerate}[label=(\alph*)]
  \item \textbf{Contracts are shared, readable artefacts with a formal semantics.} They are written in an ontology whose descriptive layer is aligned with an ISO standard, CIDOC CRM \citep{iso21127,crm713,doerr2003crm}, and whose normative layer is grounded in Hohfeld's legal positions, rather than in a vendor-specific rule language or in code.
  \item \textbf{Safety is checked against any model.} The wrapper is verified against a chaotic model of the LLM (Proposition~\ref{prop:chaos}), so that, provided the hypotheses of the proposition hold, the result does not depend on the model's training, prompt or injected input. A proof of concept checks this mechanically, with mutation testing to show that the checker catches broken monitors.
  \item \textbf{Bypass is itself governed.} Overrides are contractual objects: signed by accountable humans, quorum-based, scoped to one exact action, single-use and expiring; and they are not available for inviolable norms, even to a full quorum of insiders.
  \item \textbf{Governance scales to many agents and several authorities, without any of them gaining rights by accident.} An agent is often governed by more than one authority at once, for instance by its company's purchasing policy and by a data owner's privacy policy. It may then do only what \emph{every} applicable authority allows, so adding a contract can only restrict the agent, never widen it. When an agent hands work to sub-agents, it must split its budget among them, not give each a full copy, so spawning helpers cannot multiply what it may spend. Finally, each agent is tied to one designated contract; if that contract is missing or invalid, the agent may do nothing, rather than falling back on some broader policy that happens to apply.
  \item \textbf{Accountability is recorded in a standard form.} Every decision becomes CIDOC CRM, CRMdig and CRMinf statements \citep{crm713,crmdig,crminf,theodoridou2010provenance}, in which the agent is never an actor: every action is attributed to an accountable human or organization. This ties AI accountability to established documentation practice and to the record-keeping duties of the EU AI Act.
\end{enumerate}

\noindent\emph{Relation to Sifakis's work.} Our method comes from Sifakis's programme (\S\ref{ss:background-sifakis-model-checking-bip-a}): model checking, BIP's idea that global properties can be enforced by the glue between components, and the rigorous design flow from requirements to code. What we add is a different setting, and it changes the method in four ways.
\begin{itemize}
  \item \textbf{The learned component is not validated at all.} \citet{sifakis2023trustworthy} observe that systems with learned components push assurance from design time to run time, and that simulation and testing remain the only realistic route to their global validation. We do not try to validate the LLM. We verify the wrapper against a chaotic model of it, so a design-time proof covers every possible LLM, provided hypotheses H1--H4 hold, and testing is needed only for what the agent does inside its permitted space.
  \item \textbf{One component is unknown and adversarial.} In BIP every atomic component has a known behaviour, given by an automaton. Here one component, the LLM, has no known behaviour, can be steered by an attacker through prompt injection, and may try to change the glue itself. The glue must therefore hold against arbitrary proposals, and it must be protected (isolation, signatures, a hash-chained log), which BIP does not need to consider.
  \item \textbf{The specifications belong to people and organizations, not only to engineers.} In model checking and BIP the properties are written by system designers in a temporal logic. Here they are contracts in a shared ontology, signed by accountable humans, combining several authorities at once, and open to exceptions only through a signed human protocol. The normative and organizational side (Hohfeldian positions, refinement along a hierarchy of authorities, overrides, accountability records in CIDOC CRM) lies outside the scope of that work.
  \item \textbf{We constrain the agent from outside instead of designing it.} Sifakis's architecture of autonomous agents \citep{sifakis2018autonomous,sifakis2026bringing} describes how to build an agent (perception, reflection, goal management, planning, knowledge). We do not build the agent. We take an existing, possibly closed LLM agent as it is and wrap it, so the guarantee does not depend on how the agent was built or trained.
\end{itemize}

\paragraph{Contributions.} In brief, the contributions of this paper are the following:
\begin{enumerate}[label=(\arabic*)]
  \item The Agent Contract Ontology (\ACO), with a formal decision semantics, aligned with CIDOC CRM, CRMdig and CRMinf and based on Hohfeld's legal positions (\S\ref{sec:ontology}), published at \url{https://w3id.org/tame/aco}.
  \item A contract semantics that separates design-time verification from run-time enforcement, classifies which clauses can be enforced at all, and verifies the wrapper against a worst-case model of the LLM; the proof that, under stated hypotheses, the result carries over to any LLM is machine-checked in Lean~4 (\S\ref{sec:verification}, Appendix~\ref{app:proof}).
  \item A human-approval protocol for contract bypass (\S\ref{sec:override}).
  \item A security architecture and threat model aimed at making it hard for the agent to bypass its contracts (\S\ref{sec:security}).
  \item A hierarchical governance model based on contract refinement, including several authorities, collective behaviour and checks on the root authority (\S\ref{sec:governance}), illustrated by a worked example (\S\ref{sec:example}).
  \item A proof-of-concept implementation with bounded and unbounded (nuXmv) model checking and mutation testing, which exposed two fail-open paths in our initial design and caught bugs that honest-use and attack tests missed (\S\ref{sec:poc}).
  \item \textbf{GovBench}, a benchmark for contract-governed agents, released in a first version (GovBench~0.2): 53 episodes of legitimate work, legitimate escalations and attacks, an oracle that judges only what reaches the world, five reference systems, and a simple protocol through which anyone can evaluate their own system (\S\ref{ss:evaluation-a-proposed-benchmark-govbenc}).
  \item An evaluation plan built on existing agent benchmarks, including the human studies that the approach needs (\S\ref{sec:evaluation}).
  \item A mapping of the design to the EU AI Act, the GDPR, the Cyber Resilience Act and international frameworks (\S\ref{sec:regulation}).
\end{enumerate}
More generally, this work brings together three communities that rarely meet: formal methods, knowledge representation (ontologies and conceptual modelling), and AI governance and regulation.

\paragraph{Origin of this work.} This work was inspired by the Olympia AI Data Infrastructure Summit 2026 and by its joint statement \citep{tzitzikas2026trustworthyaiagentsontologies}, which argues that ontologies, knowledge graphs and the careful management of agent memory are key to making AI agents trustworthy. The present paper develops one concrete answer in that direction: contracts written in an ontology, enforced by a verified wrapper, and recorded as a knowledge graph of the agent's actions.

\paragraph{Scope.} We do not claim that the agent's \emph{intentions} are aligned. We claim that its \emph{effects} are bounded. A contract constrains what the wrapper lets through, not what the model would like to do.

\paragraph{Relation to model alignment.} The wrapper complements alignment training rather than replacing it. A well-aligned model proposes fewer forbidden actions, so it triggers fewer denials and escalations and keeps the human load low; the wrapper caps the damage when alignment fails, is bypassed by prompt injection, or was never tested for the situation at hand. The two form defence in depth: alignment lowers the \emph{rate} of bad proposals, contracts bound their \emph{consequences}.

\paragraph{Organization of the paper.} The rest of this paper is organized as follows. \S\ref{sec:background} describes the foundations we build on, and \S\ref{sec:related} discusses related work and positions our approach. \S\ref{sec:principles} lists the design principles of the safe wrapper. \S\ref{sec:ontology} introduces the Agent Contract Ontology, its axioms and its alignment with CIDOC CRM. \S\ref{sec:verification} defines the semantics of contracts and how they are verified, including the result that verifying against a chaotic LLM suffices. \S\ref{sec:override} describes the protocol for human approval of exceptions, and \S\ref{sec:security} the security architecture that makes contracts hard to bypass. \S\ref{sec:governance} shows how contracts are organized hierarchically for large numbers of agents, and \S\ref{sec:example} walks through the running example. \S\ref{sec:poc} reports on our proof-of-concept implementation and its model checking, and \S\ref{sec:evaluation} on evaluation, including the first version of our benchmark. \S\ref{sec:h2} discusses how tool calls can be grounded in practice, \S\ref{sec:method} describes a methodology for applying the approach to new and to existing agents, and \S\ref{sec:regulation} relates the approach to the EU AI Act and other regulation. \S\ref{sec:discussion} discusses limitations and open problems, and \S\ref{sec:conclusion} concludes. Appendix~\ref{app:proof} gives the complete proof of Proposition~\ref{prop:chaos}.

\section{Foundations}\label{sec:background}

Our approach rests on four foundations: Sifakis's work on verification and rigorous design supplies the method; the theory of contracts supplies refinement; the theory of reference monitors and runtime verification supplies enforcement; and conceptual modelling supplies the vocabulary.

\subsection{Sifakis: model checking, BIP and rigorous design}\label{ss:background-sifakis-model-checking-bip-a}

\paragraph{Model checking.} \citet{queille1982cesar}, independently of \citet{clarke1981design}, introduced the idea of checking a finite-state model of a system exhaustively against a temporal-logic specification; Clarke, Emerson and Sifakis received the 2007 ACM Turing Award for it \citep{clarke2009modelchecking}. Two lessons matter here. First, the property is written separately from the system, in a logic with a precise meaning. Second, exhaustive checking is feasible only on small or well-abstracted models, so one must choose carefully \emph{what} is verified. We verify the wrapper and the contracts, never the LLM.

\paragraph{BIP.} The BIP framework (Behaviour, Interaction, Priority) builds systems from atomic components whose behaviour is given by automata, glued together by interaction constraints (connectors) and priority rules \citep{basu2006bip,bliudze2007algebra,basu2011bip}. Its central insight is that global properties can be \emph{enforced by the glue} rather than proved about each component, and that some properties, such as deadlock-freedom and invariants, hold by construction. This is the structural template for our wrapper: the LLM is an atomic component with unknown behaviour; contracts are interaction and priority constraints that decide which of its ports may fire.

\paragraph{Rigorous system design.} Sifakis frames design as an accountable process leading from requirements to implementation through correct-by-construction, semantics-preserving transformations, so that properties established on models carry over to code \citep{sifakis2012rigorous,sifakis2018iot}. We adopt this as the target for contracts: the human-readable statement, its logical form and the compiled monitor should be linked by mechanically checked transformations (\S\ref{sec:verification}). In our proof of concept the natural-language rendering and the monitor records are generated from the same source, and verified compilation remains open (\S\ref{sec:discussion}).

\paragraph{Autonomy and trustworthiness.} Sifakis argues that autonomy is far broader than machine learning and characterizes autonomous agents by an architecture of perception, reflection, goal management, planning and knowledge \citep{sifakis2018autonomous}. With Harel he observes a trend away from correctness at design time towards run-time assurance when systems include learned components, and argues that simulation and testing remain the only realistic route to global validation \citep{sifakis2023trustworthy}. He also stresses the inherent limits of validating AI systems by testing \citep{sifakis2023testing}. Most recently he argues that agent trustworthiness has a cognitive dimension (how the agent uses its knowledge in decisions) beyond behavioural properties \citep{sifakis2026bringing}. Our proposal takes the behavioural dimension, which can be enforced, and makes it non-negotiable; the cognitive dimension remains open (\S\ref{sec:discussion}).

\subsection{Contracts in system design}\label{ss:background-contracts-in-system-design}

Assume--guarantee contracts specify a component by what it may assume of its environment and what it must guarantee in return, with a refinement order and composition operators \citep{benveniste2018contracts}. Refinement is exactly what hierarchical governance needs: a delegated contract must refine its parent (\S\ref{sec:governance}).

\subsection{Reference monitors and runtime verification}\label{ss:background-reference-monitors-and-runti}

A reference monitor mediates every access, is tamper-proof, and is small enough to verify \citep{anderson1972,saltzer1975protection}. \citet{schneider2000enforceable} showed that the properties an execution monitor can enforce by observing and halting are safety properties; edit automata extend the class by suppressing or inserting actions \citep{ligatti2005edit}. Runtime verification monitors temporal properties over traces, including first-order properties over data \citep{leucker2009rv,basin2015mfotl}. The Simplex architecture pairs an unverified high-performance controller with a verified safety controller that takes over at the boundary of a safe envelope \citep{sha2001simplicity}; this is the closest classical analogue of a safe LLM wrapper.

\subsection{Conceptual modelling}\label{ss:background-conceptual-modelling}

For the ontology we follow established conceptual-modelling practice. CIDOC CRM, standardized as ISO~21127 \citep{iso21127,crm713}, is a mature reference ontology built on event-centric modelling, monotonic extension and carefully documented scope notes \citep{doerr2003crm}; its compatible extensions include CRMdig for the provenance of digital objects and processes \citep{crmdig,theodoridou2010provenance,doerr2011crmdig} and CRMinf for argumentation and inference \citep{crminf}. CRMdig grew out of work on modelling and querying the provenance of digital objects by extending CIDOC CRM \citep{theodoridou2010provenance}. We build on it here because an agent run is exactly such a digital process: software executed on inputs, producing outputs, on behalf of an accountable actor. OntoClean provides formal checks on taxonomies \citep{guarino2002ontoclean}. CRM is a documentation ontology and deliberately does not model obligations or permissions; for that layer we draw on Hohfeld's analysis of legal positions \citep{hohfeld1913}, as formalized for conceptual modelling in the UFO-L legal core ontology \citep{griffo2018legal}. \S\ref{sec:crm} details the alignment.

CIDOC CRM is not the only possible choice. The descriptive layer could also be aligned with W3C PROV-O, the provenance ontology of the Web \citep{lebo2013provo}, or with a foundational ontology such as BFO \citep{arp2015bfo}, DOLCE \citep{masolo2003dolce} or UFO \citep{guizzardi2005ufo}. For the normative layer, LKIF Core \citep{hoekstra2007lkif}, the W3C ODRL policy language \citep{w3c2018odrl} and the Data Privacy Vocabulary (DPV) \citep{pandit2019dpv} offer related concepts of permission, duty and data processing. We chose CIDOC CRM because it is an ISO standard, it is event-centric, and its family already covers what an agent run needs: digital processes and their provenance (CRMdig) and the assertions of who believed what (CRMinf). The axioms of \ACO{} do not depend on this choice, so the same contracts could be used with another descriptive ontology, at the cost of redoing the alignment of \S\ref{sec:crm}.

\section{Related Work and Positioning}\label{sec:related}

We group related work by \emph{where} control is exercised (inside the model, beside it, or around it) and by what it governs.

\S\ref{ss:related-shaping-the-model} discusses approaches that shape the model itself, and \S\ref{ss:related-guardrails-and-run-time-enfo} guardrails and run-time enforcement for agents. \S\ref{ss:related-information-flow-and-capabil} covers information-flow and capability defences, \S\ref{ss:related-normative-systems-and-policy} normative systems and policy languages, and \S\ref{ss:related-ontologies-for-provenance-ac} ontologies for provenance, accountability and law. \S\ref{ss:related-benchmarks} points to the benchmarks, and \S\ref{ss:related-positioning} summarizes how our approach relates to all of the above.

\subsection{Shaping the model}\label{ss:related-shaping-the-model}

Instruction tuning from human feedback \citep{ouyang2022rlhf} and Constitutional AI, which trains a model against a written list of principles \citep{bai2022constitutional}, change what a model tends to do. LLM judges \citep{zheng2023judge} and guard models evaluate outputs or actions with another model. These methods are indispensable for usefulness and lower the rate of harmful proposals, but their decisions are probabilistic and they share the attack surface of the model they check: an input that steers the agent can also steer its judge. They give no guarantee about effects. Our approach is complementary (\S\ref{sec:intro}): it bounds the effects of whatever the model proposes.

\subsection{Guardrails and run-time enforcement for agents}\label{ss:related-guardrails-and-run-time-enfo}

A growing body of work enforces policies outside the acting model.
\begin{itemize}
  \item \textbf{Programmable and LLM-based guards.} NeMo Guardrails provides programmable rails for conversational systems \citep{rebedea2023nemo}. GuardAgent translates natural-language guard requests into executable checks \citep{xiang2025guardagent}. ShieldAgent builds verifiable representations of safety policies and checks action trajectories against them \citep{chen2025shieldagent}. These guards still rely on model reasoning to interpret policies or situations.
  \item \textbf{Deterministic rule enforcement.} AgentSpec offers a domain-specific language of triggers, predicates and enforcement actions, including stopping an action or asking the user to inspect it \citep{wang2026agentspec}. Progent restricts agent privileges at the tool level \citep{shi2025progent}. ToolGuards compile natural-language company policy into guard code that runs before each tool call, and on the $\tau$-bench Airlines tasks raised policy-compliant success substantially \citep{zwerdling2025toolguards}.
  \item \textbf{Operating-system enforcement.} ActPlane enforces agent policies in the kernel, so that effects reached through subprocesses or scripts cannot bypass the tool layer, and organizes policies in hierarchical domains in which a child domain cannot weaken inherited rules \citep{zheng2026actplane}. This is an OS-level counterpart of our refinement axiom (A2).
\end{itemize}
These systems demonstrate that enforcement outside the model works and is cheap. They differ from ours in what the policy \emph{is}: rules in a system-specific language or code, judged at one layer, typically flat, and owned by whoever configures the system. To our knowledge, none of them treats policies as contracts in a shared ontology with a formal semantics, verifies the enforcing component against an arbitrary model, governs bypass as a signed, quorum-based act, or composes several authorities by refinement. Their mechanisms are complementary to ours: rule engines and OS-level hooks are natural implementations of our monitor's enforcement points.

\subsection{Information-flow and capability defences}\label{ss:related-information-flow-and-capabil}

The Dual-LLM pattern separates a privileged planner from a quarantined model that reads untrusted data \citep{willison2023dual}. CaMeL turns this into a design with security guarantees: control flow is extracted from the trusted query, values carry capabilities, and a custom interpreter checks policies at every tool call \citep{debenedetti2025camel}; FIDES applies information-flow control within the agent loop \citep{costa2025fides}. We adopt their key idea as one class of norms (information-flow rules on labelled data, Table~\ref{tab:enforce}) and their architecture for the untrusted zone. They address data and control flow; they do not address readability, governance hierarchies, accountable bypass or regulatory record-keeping.

\subsection{Normative systems and policy languages}\label{ss:related-normative-systems-and-policy}

Deontic logic formalizes permission, obligation and prohibition \citep{vonwright1951deontic}. Contract languages such as CL \citep{prisacariu2007cl} and normative multi-agent systems (social laws designed off-line \citep{shoham1995social} and electronic institutions that structure agent interaction through an institutional specification \citep{esteva2001institutions}) apply it to agents. Access-control models (role-based access control, RBAC: \citealp{sandhu1996rbac}; attribute-based access control, ABAC: \citealp{hu2014abac}) and the W3C ODRL policy model \citep{w3c2018odrl} provide industrial vocabularies for parties, assets, actions, constraints and duties. We reuse these concepts, and \S\ref{ss:odrl} maps \ACO{} to ODRL. The difference is the setting: this tradition generally assumes agents whose behaviour is specified or whose messages are mediated by trusted infrastructure, whereas an LLM agent is an open-ended generator of actions. Our contribution is to bring normative specification together with verification against an arbitrary generator, cryptographic enforcement and standard-based accountability.

\subsection{Ontologies for provenance, accountability and law}\label{ss:related-ontologies-for-provenance-ac}

CIDOC CRM and its family model events, provenance and argumentation for documentation \citep{doerr2003crm,crmdig,crminf}; UFO-L models legal relations for conceptual modelling \citep{griffo2018legal}. To our knowledge they have not been used to govern AI agents. We use the CRM family for the descriptive layer and records of agent behaviour, and Hohfeld's positions for the normative layer; the modelling choice that an AI agent is software, never an actor, turns CRM's actor discipline into an accountability guarantee (\S\ref{sec:crm}).

\subsection{Benchmarks}\label{ss:related-benchmarks}

Policy-compliance and agent-security benchmarks ($\tau$-bench, ST-WebAgentBench, PolicyGuardBench, AgentDojo and the ActPlane traces) are discussed in \S\ref{sec:evaluation}, where we use them to plan the evaluation.

\subsection{Positioning}\label{ss:related-positioning}

Table~\ref{tab:positioning} compares families of approaches on seven properties that follow from our requirements. The assessment is based on the cited publications; ``partial'' means the property holds for some mechanisms or in a restricted form. Sifakis's model checking, BIP and rigorous design do not appear as a row: they are not an alternative way of governing LLM agents but the method on which \TAME{} builds (\S\ref{ss:background-sifakis-model-checking-bip-a}); how \TAME{} departs from them is summarized in \S\ref{sec:intro}.

\begin{table}[!htbp]
\centering\small
\caption{Positioning against related approaches. \yes{} = yes, \partly{} = partial, \no{} = no.}\label{tab:positioning}
\setlength{\tabcolsep}{4pt}
\begin{tabularx}{\textwidth}{|L|c|c|c|c|c|c|c|}
\hline
Approach & \makecell{Outside\\model} & \makecell{Determin.\\decision} & \makecell{Shared\\ontology} & \makecell{Any-model\\guarantee} & \makecell{Governed\\override} & \makecell{Multi-\\authority} & \makecell{Standard\\record} \\
\hline
Alignment training \citep{ouyang2022rlhf,bai2022constitutional} & \no & \no & \partly & \no & \no & \no & \no \\
\hline
LLM-based guards \citep{rebedea2023nemo,xiang2025guardagent,chen2025shieldagent} & \yes & \partly & \partly & \no & \no & \no & \no \\
\hline
Rule-based enforcement \citep{wang2026agentspec,shi2025progent,zwerdling2025toolguards} & \yes & \yes & \partly & \partly & \partly & \no & \no \\
\hline
Information-flow / capabilities \citep{debenedetti2025camel,costa2025fides} & \yes & \yes & \no & \partly & \no & \no & \no \\
\hline
OS-level enforcement \citep{zheng2026actplane} & \yes & \yes & \partly & \partly & \no & \partly & \no \\
\hline
Normative MAS, e-institutions \citep{shoham1995social,esteva2001institutions} & \partly & \partly & \partly & \no & \no & \partly & \no \\
\hline
\textbf{\TAME{} (this work)} & \yes & \yes & \yes & \yes & \yes & \yes & \yes \\
\hline
\end{tabularx}
\end{table}

Four columns carry the novelty. \emph{Shared ontology}: our contracts are readable, standard-aligned artefacts rather than system-specific rules. \emph{Any-model guarantee}: Proposition~\ref{prop:chaos} aims to make safety independent of the model, under explicit hypotheses, and \S\ref{sec:poc} checks it mechanically on its scenario, first by bounded search and then without a depth bound (nuXmv); deterministic enforcers achieve part of this in practice but, as far as we know, without a verification argument that states the conditions (complete mediation, typed adapters, a correct enforcer) under which the guarantee holds. \emph{Governed override} and \emph{multi-authority} composition turn exceptions and organizational structure into first-class, verifiable parts of the contract system rather than configuration.

\section{Design Principles of the Safe Wrapper}\label{sec:principles}

Ten principles define the wrapper. Each is borrowed from security engineering, rigorous system design or human governance.

\begin{enumerate}[label=(\arabic*),leftmargin=2.2em]
  \item \textbf{Untrusted model, trusted wrapper.} The LLM only produces \emph{proposals}. Nothing it outputs is executed directly. This is the Simplex and BIP pattern: an unverified component governed by verified glue.
  \item \textbf{Complete mediation.} Every effect on the world (tool call, message, file write, payment, memory write, spawning another agent) passes through the contract monitor. The agent holds no credentials and no other access rights of its own.
  \item \textbf{Default deny.} An action is allowed only if some contract in force judges it, every contract that judges it permits it, and no applicable prohibition blocks it. Silence means no.
  \item \textbf{Semantic grounding by construction.} The monitor reasons about ontology-level action terms, not free text. The mapping from a concrete tool call to an action term (e.g.\ \texttt{bank.transfer(500, IBAN)} $\mapsto$ \cls{Transfer(amount=500 EUR, payee=\ldots)}) is fixed by a typed, reviewed tool adapter, never by the LLM describing its own action.
  \item \textbf{Small, verifiable trusted base.} The monitor, adapters and contract compiler are small, deterministic programs that can be specified formally and model-checked or proved (\S\ref{sec:verification}).
  \item \textbf{Separation of powers.} Contract authors (legislative), the agent (executive), the monitor and override authority (judicial), and auditors are distinct principals. An agent can never author, edit or approve the contracts that bind it.
  \item \textbf{Monotone delegation.} No principal can delegate more rights than it holds, and quantitative rights are partitioned, not copied (\S\ref{sec:governance}).
  \item \textbf{Explicit exception path.} Bypass is never silent: it is a request to a human authority, decided under a contract of its own (\S\ref{sec:override}).
  \item \textbf{Accountability.} Every proposal, decision, override and effect is recorded in a tamper-evident log and attributable to an accountable human or organization; the agent appears only as the software used.
  \item \textbf{Fail-safe.} If the monitor cannot decide (unknown action, missing attribute, unreachable policy store, timeout), the action is denied and the agent moves to a defined safe state.
\end{enumerate}

\section{The Core Ontology}\label{sec:ontology}

We propose the \textbf{Agent Contract Ontology (\ACO)}: 28 main classes in seven modules (Actors, Actions and Resources, Norms, Governance, Accountability, Risk and Legal Provenance), tied together by 28 main relations and five axioms (Tables~\ref{tab:classes} and~\ref{tab:relations}). With their subclasses and auxiliary properties, the implementation defines 46 classes and 65 properties; Table~\ref{tab:ontosize} separates these from the CIDOC CRM, CRMdig and CRMinf vocabulary that it uses. Its namespace is the permanent identifier \url{https://w3id.org/tame/aco\#}, and the ontology is published under permanent identifiers that resolve to its Turtle files: \url{https://w3id.org/tame/aco} for the current release, a version IRI for each release (the current one is \url{https://w3id.org/tame/aco/0.6}), and \url{https://w3id.org/tame/aco-shapes} for the SHACL shapes that check the structure of contracts (\S\ref{ss:ontology-representation-choices}).\ACO{} has two layers. Its \emph{descriptive layer} (actors, events, provenance and arguments) is aligned with CIDOC CRM and its family models (\S\ref{sec:crm}). Its \emph{normative layer} (permissions, obligations, prohibitions and overrides) is \ACO's own contribution. Domain vocabularies (finance, health, software operations) extend \ACO{} as thesauri of action and resource types rather than as new classes, following CRM practice; the core does not change per domain.

This section is organized as follows. \S\ref{ss:ontology-representation-choices} explains the representation choices, \S\ref{ss:ontology-classes} and \S\ref{ss:ontology-relations} present the classes and the relations, and \S\ref{sec:axioms} the five axioms that give contracts their meaning. \S\ref{ss:ontology-example-contract} shows a complete contract of the running example, \S\ref{sec:crm} describes the alignment with CIDOC CRM, CRMdig and CRMinf, and \S\ref{ss:odrl} the relation to the W3C ODRL policy model.

\subsection{Representation choices}\label{ss:ontology-representation-choices}

One formalism is not enough, so \ACO{} uses three layers, each chosen for what it does well.
\begin{itemize}
  \item \textbf{Vocabulary (OWL~2~DL).} Classes, subclass hierarchies, disjointness and relations. OWL gives a shared, standard meaning to terms and supports reasoning about which action types fall under which norm. Heavy reasoning runs at design time; the run-time monitor uses the precomputed classification.
  \item \textbf{Structure (SHACL).} Shape constraints that a well-formed contract must satisfy: every norm has exactly one action type defined in the ontology, every obligation has a deadline, every contract has an issuer and, unless it is the root, a parent it refines; only prohibitions may be inviolable, and an inviolable norm cannot have the remedy \cls{Escalate}. The shapes also check that the issuer is a known principal, that a contract binds agents or roles, that a data-flow rule names its attribute and a known place, and that an override has human approvers, at least one exempted norm, one action hash and one expiry time. Shapes are checked on the contract together with the ontology and a trusted directory of principals and places. Signatures are detached (they sign the exact text of the contract) and are verified by the registry on every load.
  \item \textbf{Norms (deontic--temporal rules).} OWL is open-world and monotonic, which is wrong for default-deny permissions and for deadlines. Norms are therefore given a closed-world decision semantics for permissions and prohibitions (\S\ref{sec:axioms}), and metric first-order temporal logic \citep{basin2015mfotl} for obligations (\S\ref{sec:verification}). This is a decision semantics, not a deontic proof system: norms are not used to derive other norms, and the deontic principles that matter (for example, that an obligation must be permitted) are checked on contracts at design time (\S\ref{sec:designtime}).
\end{itemize}
SHACL sees one contract document at a time, so it cannot check properties that involve other contracts or the run-time state. Table~\ref{tab:checkplaces} shows where each kind of check is made.

\begin{table}[!htbp]
\centering
\caption{Where each check on contracts and overrides is made.}\label{tab:checkplaces}
\small
\begin{tabular}{|p{0.2\linewidth}|p{0.42\linewidth}|p{0.26\linewidth}|}
\hline
\textbf{Where} & \textbf{What is checked} & \textbf{When} \\ \hline
SHACL shapes & Well-formedness of one contract or override: cardinalities, vocabulary terms, kinds of issuer, binding and place, human approvers & Before signing \\ \hline
Contract registry & Signature; issuer holds \cls{ContractAuthority} at the level it writes; parent already registered and at a strictly higher level (so the hierarchy has no cycles); agents cannot author contracts & On every load \\ \hline
Design-time checks (\S\ref{sec:designtime}) & Refinement (A2), scope containment, consistency of obligations, coverage, vacuity & Before deployment and on every amendment \\ \hline
Monitor (\S\ref{sec:axioms}) & Default deny, prohibitions, conditions, budgets (A5); override signatures, authority of the approvers, quorum, expiry, single use (A4) & On every proposal \\ \hline
\end{tabular}
\end{table}

In addition, the descriptive layer imports CIDOC CRM's RDFS encoding, so that every event the wrapper records is a well-formed CRM, CRMdig or CRMinf statement (\S\ref{sec:crm}).

Human readability comes from a \textbf{controlled-natural-language rendering} generated from each clause's structure, for example \emph{``ProcurementBot-17 may transfer money, at most 5,000~EUR per day, only to suppliers on the Approved Vendor List.''} Because the sentence and the logical form are produced from one source, they cannot disagree; humans sign the sentence and the machine enforces the logic. Whether humans actually understand these sentences is an empirical question (\S\ref{sec:humanstudies}).

\subsection{Classes}\label{ss:ontology-classes}

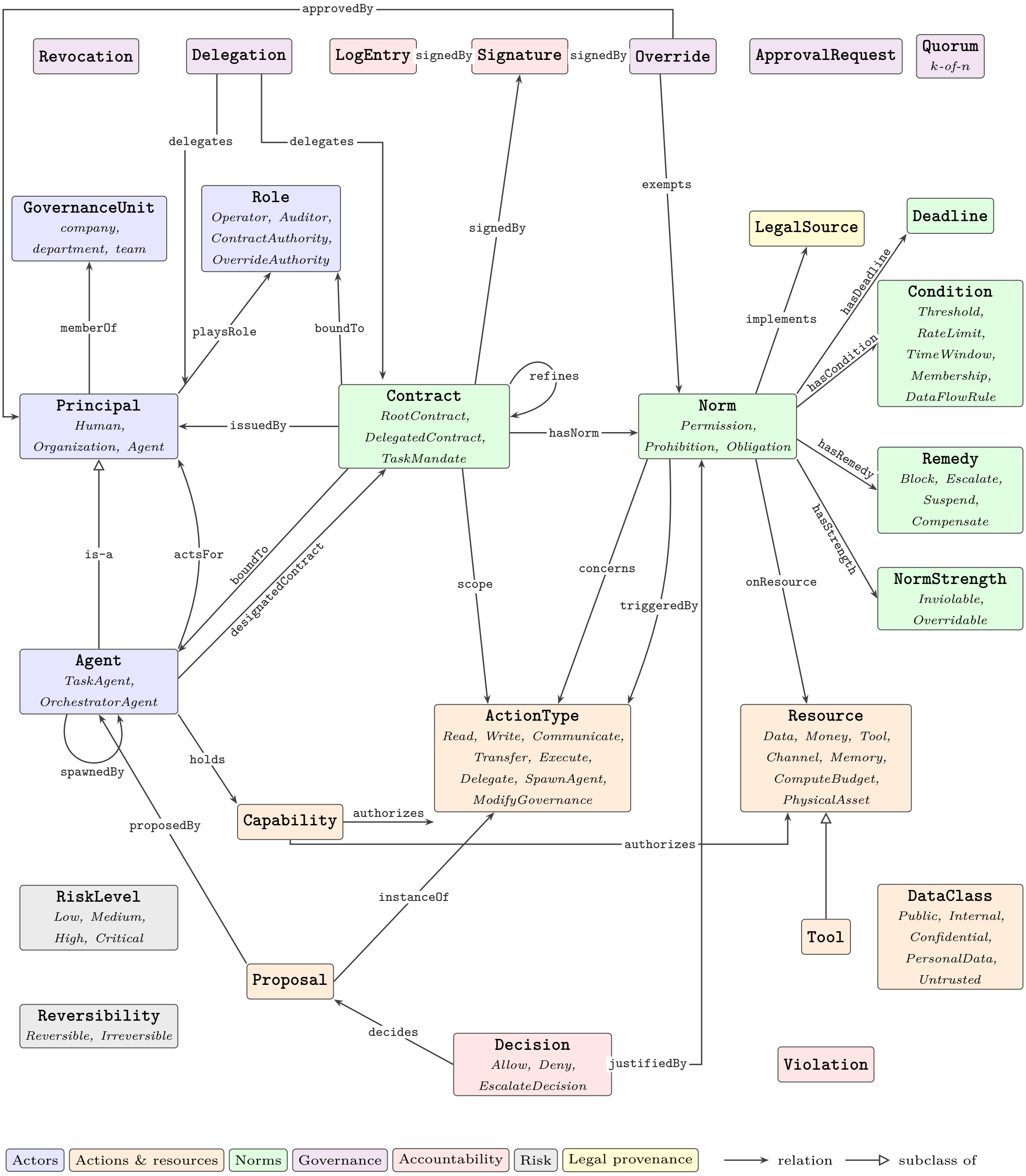
\begin{figure}[p]
\centering
\begin{tikzpicture}[
  x=1cm, y=1cm,
  >={Stealth[length=4pt,width=3pt]},
  c/.style={draw=black!70, rounded corners=1.5pt, align=center, inner sep=2.5pt,
            font=\scriptsize\ttfamily, minimum height=0.55cm,
            execute at begin node={\hyphenpenalty=10000\exhyphenpenalty=10000}},
  actors/.style={c, fill=blue!10},
  actions/.style={c, fill=orange!14},
  norms/.style={c, fill=green!12},
  gov/.style={c, fill=violet!11},
  acc/.style={c, fill=red!10},
  risk/.style={c, fill=black!8},
  legal/.style={c, fill=yellow!22},
  r/.style={->, draw=black!75, semithick},
  isa/.style={-{Triangle[open,length=5pt,width=5pt]}, draw=black!75, semithick},
  l/.style={font=\tiny\ttfamily, fill=white, inner sep=1pt, text=black!85},
]
\newcommand{\cn}[2]{\textbf{#1}\ifx&#2&\else\\[-1pt]{\fontsize{5.5}{6.5}\selectfont\rmfamily\itshape #2}\fi}

\node[gov] (rev)   at (1.3,22.4) {\cn{Revocation}{}};
\node[gov] (deleg) at (3.7,22.4) {\cn{Delegation}{}};
\node[acc] (log)   at (5.8,22.4) {\cn{LogEntry}{}};
\node[acc] (sig)   at (8.1,22.4) {\cn{Signature}{}};
\node[gov] (ovr)   at (10.5,22.4) {\cn{Override}{}};
\node[gov] (areq)  at (12.9,22.4) {\cn{ApprovalRequest}{}};
\node[gov] (quo)   at (14.85,22.4) {\cn{Quorum}{$k$-of-$n$}};

\node[actors, text width=2.25cm] (gu)  at (1.35,19.7) {\cn{GovernanceUnit}{company, department, team}};
\node[actors, text width=2.0cm] (role) at (4.2,19.7) {\cn{Role}{Operator, Auditor, ContractAuthority, OverrideAuthority}};
\node[actors, text width=2.3cm] (prin) at (1.5,16.6) {\cn{Principal}{Human, Organization, Agent}};
\node[actors, text width=2.3cm] (agent) at (1.5,12.6) {\cn{Agent}{TaskAgent, OrchestratorAgent}};

\node[norms, text width=2.5cm] (con) at (6.6,16.6) {\cn{Contract}{RootContract, DelegatedContract, TaskMandate}};
\node[norms, text width=2.3cm] (norm) at (11.2,16.6) {\cn{Norm}{Permission, Prohibition, Obligation}};
\node[legal] (leg) at (12.6,19.7) {\cn{LegalSource}{}};
\node[norms] (dl)  at (14.85,19.9) {\cn{Deadline}{}};
\node[norms, text width=2.1cm] (cond) at (14.85,17.9) {\cn{Condition}{Threshold, RateLimit, TimeWindow, Membership, DataFlowRule}};
\node[norms, text width=2.1cm] (rem)  at (14.85,15.6) {\cn{Remedy}{Block, Escalate, Suspend, Compensate}};
\node[norms, text width=2.1cm] (str)  at (14.85,13.9) {\cn{NormStrength}{Inviolable, Overridable}};

\node[actions] (cap) at (4.5,10.4) {\cn{Capability}{}};
\node[actions, text width=2.9cm] (at) at (8.3,11.4) {\cn{ActionType}{Read, Write, Communicate, Transfer, Execute, Delegate, SpawnAgent, ModifyGovernance}};
\node[actions, text width=2.5cm] (res) at (12.9,11.4) {\cn{Resource}{Data, Money, Tool, Channel, Memory, ComputeBudget, PhysicalAsset}};
\node[actions] (tool) at (12.9,8.6) {\cn{Tool}{}};
\node[actions, text width=2.1cm] (dc) at (14.85,8.6) {\cn{DataClass}{Public, Internal, Confidential, PersonalData, Untrusted}};
\node[actions] (prop) at (4.5,7.9) {\cn{Proposal}{}};

\node[acc, text width=2.3cm] (dec) at (8.3,6.6) {\cn{Decision}{Allow, Deny, EscalateDecision}};
\node[acc] (viol) at (12.9,6.6) {\cn{Violation}{}};
\node[risk, text width=2.3cm] (rl) at (1.5,8.9) {\cn{RiskLevel}{Low, Medium, High, Critical}};
\node[risk, text width=2.3cm] (rv) at (1.5,7.2) {\cn{Reversibility}{Reversible, Irreversible}};

\draw[isa] (agent) -- node[l]{is-a} (prin);
\draw[isa] (tool) -- (res);

\draw[r] (agent.north east) to[bend right=22] node[l, pos=.5]{actsFor} (prin.south east);
\draw[r] (prin.north west -| gu.south) -- node[l]{memberOf} (gu.south);
\draw[r] (prin.north east) -- node[l, pos=.5]{playsRole} (role.south);
\draw[r] ($(agent.south)+(-0.5,0)$) .. controls +(-0.3,-1.0) and +(0.3,-1.0) .. node[l, below=1pt, fill=none]{spawnedBy} ($(agent.south)+(0.3,0)$);

\draw[r] (con.west) -- node[l]{issuedBy} (prin.east);
\draw[r] ($(con.north west)+(0.05,0)$) -- node[l, pos=.5]{boundTo} ($(role.south east)+(-0.05,0)$);
\draw[r] ($(con.south west)+(0.15,0)$) -- node[l, sloped, above=0pt, pos=.55]{boundTo} ($(agent.north east)+(0,-0.05)$);
\draw[r] ($(agent.east)+(0,0.05)$) -- node[l, sloped, below=0pt, pos=.45]{designatedContract} ($(con.south west)+(0.75,0)$);
\draw[r] (con.north east) .. controls +(0.5,0.9) and +(1.3,0.3) .. node[l, pos=.55]{refines} ($(con.east)+(0,0.15)$);
\draw[r] ($(con.east)+(0,-0.1)$) -- node[l]{hasNorm} ($(norm.west)+(0,-0.1)$);
\draw[r] ($(con.south)+(0.6,0)$) -- node[l, pos=.5]{scope} ($(at.north)+(-0.7,0)$);
\draw[r] ($(con.north)+(0.8,0)$) -- node[l, pos=.5]{signedBy} (sig.south);

\draw[r] ($(norm.north)+(0.6,0)$) -- node[l, pos=.5]{implements} (leg.south);
\draw[r] (norm.north east) -- node[l, sloped, above=0pt, pos=.68]{hasDeadline} (dl.south west);
\draw[r] ($(norm.east)+(0,0.3)$) -- node[l, sloped, above=0pt, pos=.62]{hasCondition} (cond.west);
\draw[r] ($(norm.east)+(0,-0.2)$) -- node[l, sloped, above=0pt, pos=.55]{hasRemedy} (rem.west);
\draw[r] (norm.south east) -- node[l, sloped, below=0pt, pos=.55]{hasStrength} (str.west);
\draw[r] ($(norm.south)+(-1.1,0)$) -- node[l, pos=.45]{concerns} ($(at.north)+(0.4,0)$);
\draw[r] ($(norm.south)+(-0.75,0)$) to[bend left=12] node[l, pos=.6]{triggeredBy} ($(at.north east)+(-0.05,0)$);
\draw[r] ($(norm.south)+(0.6,0)$) -- node[l, pos=.5]{onResource} ($(res.north)+(-0.3,0)$);

\draw[r] (agent.south east) -- node[l, pos=.5]{holds} (cap.north west);
\draw[r] (cap.east) -- node[l, above=1pt, fill=none]{authorizes} (cap.east -| at.west);
\draw[r] (cap.south) |- ($(at.south)+(0,-0.5)$) -| node[l, pos=.25]{authorizes} ($(res.south)+(-0.6,0)$);
\draw[r] (prop.north west) -- node[l, pos=.55]{proposedBy} (agent.south);
\draw[r] (prop.east) -- node[l, pos=.5]{instanceOf} ($(at.south)+(-0.6,0)$);

\draw[r] (dec.west) -- node[l]{decides} (prop.south east);
\draw[r] (dec.east) -| node[l, pos=.2]{justifiedBy} ($(norm.south)+(-0.25,0)$);
\draw[r] ($(ovr.south)+(-0.2,0)$) -- node[l, pos=.35]{exempts} ($(norm.north)+(-0.6,0)$);
\draw[r] (ovr.north) -- ++(0,0.45) -| node[l, pos=.25]{approvedBy} (0.0,16.75) -- ($(prin.west)+(0,0.15)$);
\draw[r] ($(deleg.south)+(-0.35,0)$) |- (2.85,21.05) node[l, pos=.75]{delegates} -- (2.85,17.25);
\draw[r] ($(deleg.south)+(0.35,0)$) |- (5.95,21.05) node[l, pos=.75]{delegates} -- (5.95,17.33);

\draw[r] (log) -- node[l]{signedBy} (sig);
\draw[r] (ovr) -- node[l]{signedBy} (sig);

\begin{scope}[shift={(0,5.1)}]
  \node[actors, minimum height=0.35cm, font=\tiny] (k1) at (0.5,0) {Actors};
  \node[actions, minimum height=0.35cm, font=\tiny, right=2pt of k1] (k2) {Actions \& resources};
  \node[norms, minimum height=0.35cm, font=\tiny, right=2pt of k2] (k3) {Norms};
  \node[gov, minimum height=0.35cm, font=\tiny, right=2pt of k3] (k4) {Governance};
  \node[acc, minimum height=0.35cm, font=\tiny, right=2pt of k4] (k5) {Accountability};
  \node[risk, minimum height=0.35cm, font=\tiny, right=2pt of k5] (k6) {Risk};
  \node[legal, minimum height=0.35cm, font=\tiny, right=2pt of k6] (k7) {Legal provenance};
  \draw[r] ($(k7.east)+(0.4,0)$) -- +(0.7,0) node[right, font=\tiny]{relation};
  \draw[isa] ($(k7.east)+(2.3,0)$) -- +(0.7,0) node[right, font=\tiny]{subclass of};
\end{scope}
\end{tikzpicture}
\caption{The classes and relations of the Agent Contract Ontology (Tables~\ref{tab:classes} and~\ref{tab:relations}). Each box is a class, with its main subclasses in italics; colours show the modules. \cls{hasDeadline} and \cls{triggeredBy} apply to \cls{Obligation}, and \cls{approvedBy} to \cls{Human}, the subclasses of \cls{Norm} and \cls{Principal} shown in their boxes. Relations whose range is a product are drawn to each component; for \cls{exempts} only the \cls{Norm} is shown.}\label{fig:aco}
\end{figure}

Table~\ref{tab:classes} lists the classes of \ACO, and Table~\ref{tab:relations} in \S\ref{ss:ontology-relations} lists its relations. Figure~\ref{fig:aco} shows both together.

{\footnotesize
\begin{longtable}{|P{2.15cm}|P{2.6cm}|P{4.65cm}|P{4.6cm}|}
\caption{Classes of the Agent Contract Ontology.}\label{tab:classes}\\
\hline
Module & Class & Meaning & Main subclasses \\
\hline
\endfirsthead
\hline
Module & Class & Meaning & Main subclasses \\
\hline
\endhead
\endfoot
Actors & \cls{Principal} & Any party that can hold rights or be held accountable & \cls{Human}, \cls{Organization}, \cls{Agent} \\
\hline
Actors & \cls{Agent} & An AI agent: an LLM inside a wrapper, with an identity & \cls{TaskAgent}, \cls{OrchestratorAgent} \\
\hline
Actors & \cls{Role} & A named bundle of rights a principal can play & \cls{Operator}, \cls{Auditor}, \cls{ContractAuthority}, \cls{OverrideAuthority} \\
\hline
Actors & \cls{GovernanceUnit} & A node of the governance hierarchy (company, department, team) & --- \\
\hline
Actions \& resources & \cls{ActionType} & A kind of effect on the world, defined by the ontology & \cls{Read}, \cls{Write}, \cls{Communicate}, \cls{Transfer}, \cls{Execute}, \cls{Delegate}, \cls{SpawnAgent}, \cls{ModifyGovernance} \\
\hline
Actions \& resources & \cls{Proposal} & A concrete action the LLM proposes, as an action term with typed arguments & --- \\
\hline
Actions \& resources & \cls{Resource} & What an action acts on & \cls{Data}, \cls{Money}, \cls{ToolResource}, \cls{Channel}, \cls{Memory}, \cls{ComputeBudget}, \cls{PhysicalAsset} \\
\hline
Actions \& resources & \cls{Tool} & An external function the agent may invoke, with a typed adapter and a declared effect specification; its instances are concrete tools, while the resource type for norms about tools is the separate term \cls{ToolResource} & --- \\
\hline
Actions \& resources & \cls{Capability} & An unforgeable, attenuable token authorizing an action type on a resource & --- \\
\hline
Actions \& resources & \cls{DataClass} & Sensitivity and provenance label carried by data & \cls{Public}, \cls{Internal}, \cls{Confidential}, \cls{PersonalData}, \cls{Untrusted} \\
\hline
Norms & \cls{Contract} & A signed set of norms binding one agent (or role) in a context and time window & \cls{RootContract}, \cls{DelegatedContract}, \cls{TaskMandate} \\
\hline
Norms & \cls{Norm} & A single clause of a contract & \cls{Permission}, \cls{Prohibition}, \cls{Obligation} \\
\hline
Norms & \cls{Condition} & A predicate on the proposal, context or history limiting when a norm applies & \cls{Threshold}, \cls{RateLimit}, \cls{TimeWindow}, \cls{Membership}, \cls{DataFlowRule} \\
\hline
Norms & \cls{Deadline} & Time bound by which an obligation must be fulfilled & --- \\
\hline
Norms & \cls{Remedy} & What the monitor does when a norm would be violated & \cls{Block}, \cls{Escalate}, \cls{Suspend}, \cls{Compensate} \\
\hline
Norms & \cls{NormStrength} & Whether a norm can be overridden at run time & \cls{Inviolable}, \cls{Overridable} \\
\hline
Governance & \cls{Delegation} & Transfer of a subset of rights from one principal to another & --- \\
\hline
Governance & \cls{Override} & A human-approved, scoped, expiring exemption from one norm & --- \\
\hline
Governance & \cls{ApprovalRequest} & A request by the wrapper for an override & --- \\
\hline
Governance & \cls{Quorum} & A $k$-of-$n$ rule: at least $k$ distinct humans out of the $n$ eligible approvers (the holders of a role over the issuer, or a named group of humans; organizations and agents never count) must sign the same action & --- \\
\hline
Governance & \cls{Revocation} & Withdrawal of a contract, delegation, capability or override & --- \\
\hline
Accountability & \cls{Decision} & The monitor's verdict on a proposal, with justification & \cls{Allow}, \cls{Deny}, \cls{EscalateDecision} \\
\hline
Accountability & \cls{Violation} & A recorded breach or missed obligation & --- \\
\hline
Accountability & \cls{LogEntry} & A hash-chained record of a proposal, decision or effect & --- \\
\hline
Accountability & \cls{Signature} & Cryptographic proof of authorship of a contract, approval or log entry & --- \\
\hline
Risk & \cls{RiskLevel} & Impact class of an action; drives escalation thresholds & \cls{Low}, \cls{Medium}, \cls{High}, \cls{Critical} \\
\hline
Risk & \cls{Reversibility} & Whether an effect can be undone & \cls{Reversible}, \cls{Irreversible} \\
\hline
Legal provenance & \cls{LegalSource} & A regulation, article or paragraph that a norm implements & --- \\
\hline
\end{longtable}
}

\subsection{Relations}\label{ss:ontology-relations}

Table~\ref{tab:relations} lists the relations of \ACO.

{\footnotesize
\begin{longtable}{|P{3.0cm}|P{5.0cm}|P{6.30cm}|}
\caption{Relations of the Agent Contract Ontology.}\label{tab:relations}\\
\hline
Relation & Domain $\to$ Range & Meaning \\
\hline
\endfirsthead
\hline
Relation & Domain $\to$ Range & Meaning \\
\hline
\endhead
\endfoot
\cls{boundTo} & Contract $\to$ Agent or Role & Whom the contract governs \\
\hline
\cls{issuedBy} & Contract $\to$ Principal & Who authored and signed it \\
\hline
\cls{refines} & Contract $\to$ Contract & The child is at least as strict as its parent \\
\hline
\cls{scope} & Contract $\to$ ActionType & The actions the contract judges (default: all); rate limits use the separate relation \cls{aggregatedOver} for whose history they sum \\
\hline
\cls{designatedContract} & Agent $\to$ Contract & The agent's own contract, from the operator's manifest \\
\hline
\cls{hasNorm} & Contract $\to$ Norm & Clause membership \\
\hline
\cls{concerns} & Norm $\to$ ActionType & The action type the norm regulates \\
\hline
\cls{onResource} & Norm $\to$ Resource & The resource (or resource class) concerned \\
\hline
\cls{hasCondition} & Norm $\to$ Condition & When the norm applies \\
\hline
\cls{hasDeadline} & Obligation $\to$ Deadline & Due time of an obligation \\
\hline
\cls{triggeredBy} & Obligation $\to$ ActionType & Event that creates the obligation \\
\hline
\cls{hasRemedy} & Norm $\to$ Remedy & Response on (attempted) violation \\
\hline
\cls{hasStrength} & Norm $\to$ NormStrength & Inviolable or overridable \\
\hline
\cls{implements} & Norm $\to$ LegalSource & The legal provision the norm implements \\
\hline
\cls{actsFor} & Agent $\to$ Principal & The principal on whose behalf the agent acts \\
\hline
\cls{memberOf} & Principal $\to$ GovernanceUnit & Place in the hierarchy \\
\hline
\cls{playsRole} & Principal $\to$ Role & Role assignment \\
\hline
\cls{spawnedBy} & Agent $\to$ Agent & Creator of a sub-agent \\
\hline
\cls{holds} & Agent $\to$ Capability & Capabilities currently held \\
\hline
\cls{authorizes} & Capability $\to$ ActionType $\times$ Resource & What a capability unlocks \\
\hline
\cls{proposedBy} & Proposal $\to$ Agent & Origin of a proposal \\
\hline
\cls{instanceOf} & Proposal $\to$ ActionType & Typing of the proposal (set by the adapter) \\
\hline
\cls{decides}, \cls{justifiedBy} & Decision $\to$ Proposal, Norm & Verdict and the clauses that ground it \\
\hline
\cls{exempts} & Override $\to$ Norm $\times$ Proposal pattern & Which norm is lifted, for which proposals \\
\hline
\cls{approvedBy} & Override $\to$ Human & Accountable approver(s) \\
\hline
\cls{delegates} & Delegation $\to$ Principal $\times$ Principal $\times$ Contract & From whom, to whom, which rights \\
\hline
\cls{signedBy} & Contract, Override, LogEntry $\to$ Signature & Authenticity \\
\hline
\end{longtable}
}

\subsection{Axioms}\label{sec:axioms}

Five axioms give the ontology its governance meaning. Before stating them, we introduce the symbols they use; Table~\ref{tab:notation} lists all of them in one place. Most symbols are read directly from the RDF graph of the contracts, and the table names the \ACO{} class or relation behind each. A few come from the trusted environment (the clock, signature verification, the agent manifest), and the rest are defined by the axioms themselves.

\begin{table}[!htbp]
\centering\footnotesize
\caption{Symbols used in the axioms of \S\ref{sec:axioms}. The last column names the \ACO{} class or relation (Tables~\ref{tab:classes} and~\ref{tab:relations}) from which a symbol is read, or the axiom that defines it.}\label{tab:notation}
\begin{tabularx}{\textwidth}{|P{3.5cm}|L|P{3.3cm}|}
\hline
Symbol & Meaning & Source \\
\hline
\multicolumn{3}{|l|}{\textit{Actors, contracts and norms}} \\
\hline
$a$, $b$; $h$; $x$, $y$ & agents; a human; principals (humans, organizations or agents). $\mathrm{Agent}(y)$ and $\mathrm{Human}(h)$ state class membership & \cls{Agent}, \cls{Human}, \cls{Principal} \\
\hline
$c$, $c'$; $n$, $m$ & contracts; norms (in A1, $n$ is a permission and $m$ a prohibition) & \cls{Contract}; \cls{Norm} \\
\hline
$\mathrm{InForce}(a,t)$ & the contracts in force for $a$ at time $t$: its designated contract $d(a)$, its task mandate if any, and all their ancestors up to the root & agent manifest, \texttt{boundTo}, \texttt{refines} \\
\hline
$\mathrm{Perm}(c)$, $\mathrm{Proh}(c)$, $\mathrm{Oblig}(c)$ & the permissions, prohibitions and obligations of $c$ & \texttt{hasNorm} \\
\hline
$\mathrm{scope}(c)$ & the action types on which $c$ has a say (by default all) & \texttt{scope} \\
\hline
$\mathrm{issuedBy}(c)$; $\mathrm{issuer}(m)$ & the principal that issued $c$; the issuer of the contract that contains $m$ & \texttt{issuedBy} \\
\hline
$\mathrm{boundTo}(c)$; $\mathrm{spawnedBy}(b)$; $\mathrm{roles}(y)$ & the agents (or roles) that $c$ governs; the agent that created sub-agent $b$; the roles that $y$ plays & \texttt{boundTo}; \texttt{spawnedBy}; \texttt{playsRole} \\
\hline
\multicolumn{3}{|l|}{\textit{Proposals and matching}} \\
\hline
$p$; $t$ & a proposal of an agent; the current time & \cls{Proposal} \\
\hline
$\mathrm{type}(p)$ & the action type of $p$, assigned by the adapter, never by the LLM & \texttt{instanceOf} \\
\hline
$\mathrm{match}(n,p)$ & \emph{full match}: $p$ has the action and resource types of $n$ and satisfies all conditions of $n$ & \texttt{concerns}, \texttt{onResource}, \texttt{hasCondition} \\
\hline
$\mathrm{match}_\tau(n,p)$ & \emph{type match} ($\tau$ for \emph{type}): $p$ has the action and resource types of $n$; conditions are ignored & \texttt{concerns}, \texttt{onResource} \\
\hline
\multicolumn{3}{|l|}{\textit{Overrides}} \\
\hline
$o$ & an override: a signed human decision & \cls{Override} \\
\hline
$\mathrm{exempts}(o,m,p)$ & $o$ exempts the exact proposal $p$ from norm $m$ & \texttt{exempts} \\
\hline
$\mathrm{Overridable}(m)$ & $m$ is not an inviolable norm & \texttt{hasStrength} \\
\hline
$\mathrm{Quorum}(o)$ & $o$ has at least the required number of distinct approvers & \texttt{requiresQuorum} \\
\hline
$\mathrm{expires}(o)$; $\mathrm{uses}(o)$; $\mathrm{maxUses}(o)$ & expiry time of $o$; how often $o$ has been used; how often it may be used & \texttt{expiresAt}; audit log; \texttt{maxUses} \\
\hline
$\mathrm{approvedBy}(o)$ & the humans who approved $o$ & \texttt{approvedBy} \\
\hline
$\mathrm{SignedBy}(o,h)$ & $h$'s signature over the hash of the exact proposal verifies & \texttt{signedBy}, \texttt{actionHash} \\
\hline
$\mathrm{Authority}(h,x)$ & $h$ plays \cls{OverrideAuthority} in the governance unit of $x$ or in one above it & \texttt{playsRole}, \texttt{memberOf} \\
\hline
\multicolumn{3}{|l|}{\textit{Delegation}} \\
\hline
$\mathrm{delegates}(d,x,y,c)$ & in delegation event $d$, principal $x$ gives contract $c$ to $y$ & \cls{Delegation}, \texttt{delegates} \\
\hline
$\mathrm{budget}(c)$; $\mathrm{budget}(x)$ & the quantitative budget (amount per resource and time window) granted by $c$; held by $x$ & \cls{Threshold} conditions \\
\hline
\multicolumn{3}{|l|}{\textit{Defined by the axioms}} \\
\hline
$\mathrm{Judges}(c,p)$ & $c$ has a say on $p$: $\mathrm{type}(p) \sqsubseteq \mathrm{scope}(c)$ & A1 \\
\hline
$\mathrm{Covers}(n,p)$; $\mathrm{Blocks}(m,p)$ & permission $n$ speaks for $p$ (its conditions met, or waived by an override); prohibition $m$ speaks against $p$ (not lifted by an override) & A1 \\
\hline
$\mathrm{Allowed}_c(p)$; $\mathrm{Allow}(p)$; $\mathrm{Allow}(a,T)$ & contract $c$ allows $p$; $p$ is allowed by the contracts in force; some proposal of $a$ whose type is $T$ or below it is allowed & A1 \\
\hline
$\mathrm{Exempt}(p,m)$ & a valid human override exists for exactly this proposal $p$ and this norm $m$ (examples in Table~\ref{tab:exempt}) & A4 \\
\hline
$\mathrm{Allowed}(c)$; $c' \preceq c$ & the set $\{p \mid \mathrm{Allowed}_c(p)\}$; $c'$ refines $c$: it allows no more and drops no obligation & A2 \\
\hline
$\mathrm{Allowed}_{\mathrm{eff}}(a)$, $\mathrm{Oblig}_{\mathrm{eff}}(a)$, $\mathrm{contract}_{\mathrm{eff}}(a)$ & the effective rights and obligations of $a$, and its effective contract, i.e., the combination of all contracts in force for $a$ & A2 \\
\hline
\end{tabularx}
\end{table}

\paragraph{Notation.} Throughout, $p$ is a proposal by agent $a$ at time $t$, and $\mathrm{InForce}(a,t)$ is the set of contracts in force for $a$: its own contract, its task mandate if any, and every ancestor of these up to the root, along every chain of authority that governs $a$ (\S\ref{sec:governance}). $\mathrm{InForce}$ is defined relative to an operator-maintained \emph{agent manifest} that names each agent's designated contract $d(a)$: if $d(a)$ is not validly registered or its chain to the root is broken, then $\mathrm{InForce}(a,t)=\emptyset$ and every proposal is denied (\S\ref{sec:manifest}). For a contract $c$, let $\mathrm{Perm}(c)$ and $\mathrm{Proh}(c)$ be its permissions and prohibitions. A norm $n$ names an action type, a resource type and, optionally, conditions (for example an amount limit or a region). We use two ways in which a proposal can match a norm:
\begin{itemize}
  \item $\mathrm{match}(n,p)$, a \emph{full match}: the action and resource of $p$ are of the types named by $n$, \emph{and} $p$ satisfies all the conditions of $n$;
  \item $\mathrm{match}_\tau(n,p)$, a \emph{type match}: the action and resource of $p$ are of the types named by $n$, whatever the conditions say. The subscript $\tau$ stands for \emph{type}.
\end{itemize}
A full match implies a type match. For instance, if $n$ permits payments of at most 10,000~EUR, a payment of 15,000~EUR type-matches $n$ but does not fully match it. The type match is used only together with an override (A4): a valid override can lift the conditions of a permission, but never extend the permission to another kind of action or resource.

The five axioms answer five questions. A1 says how a single proposal is decided against the contracts in force; A2 what this implies for a hierarchy of contracts; A3 what an agent may never do to its own governance; A4 when a human override counts; and A5 what a principal may pass on to others. Each axiom is stated first in words and then formally. A1 uses $\mathrm{Exempt}$, whose definition is given in A4.

\paragraph{A1: Default deny, contract by contract.} Each contract judges the actions in its scope, $\mathrm{scope}(c)$, by default all actions; a second authority such as a data owner may restrict its scope to the actions it governs. Let $\mathrm{Judges}(c,p) \iff \mathrm{type}(p) \sqsubseteq \mathrm{scope}(c)$. 

We first say when a single norm speaks for or against a proposal. A permission $n$ \emph{covers} $p$ in one of two cases:
\begin{enumerate}[(a)]
  \item $p$ is of the kind that $n$ permits and meets all its conditions, that is, $\mathrm{match}(n,p)$; or
  \item $p$ is of the kind that $n$ permits but breaks one of its conditions, and a valid human override (A4) exempts this exact proposal from $n$, so that the conditions of $n$ are waived for $p$ alone, that is, $\mathrm{match}_\tau(n,p) \land \mathrm{Exempt}(p,n)$.
\end{enumerate}
A prohibition $m$ \emph{blocks} $p$ when $p$ falls under it, $\mathrm{match}(m,p)$, and no valid override exempts $p$ from it:
\begin{align*}
\text{for a permission } n\colon\quad \mathrm{Covers}(n,p) &\iff \underbrace{\mathrm{match}(n,p)}_{\text{(a) conditions met}} \ \lor\ \underbrace{\big(\mathrm{match}_\tau(n,p) \land \mathrm{Exempt}(p,n)\big)}_{\text{(b) conditions waived by an override}}\\
\text{for a prohibition } m\colon\quad \mathrm{Blocks}(m,p) &\iff \mathrm{match}(m,p) \land \neg\mathrm{Exempt}(p,m)
\end{align*}
$\mathrm{Covers}$ is defined only for permissions and $\mathrm{Blocks}$ only for prohibitions; in A1, $n$ always stands for a permission and $m$ for a prohibition.
In the running example, N1 permits payments to approved vendors of up to 5,000~EUR per day (\S\ref{ss:ontology-example-contract}). Proposal~1 of \S\ref{sec:running}, 800~EUR, meets the limit, so N1 covers it by~(a). Proposal~2 brings the day's total to 5,600~EUR: it is still a payment, so it type-matches N1, but it breaks the limit, so N1 covers it only by~(b), after the humans of \S\ref{sec:override} approve an override for this one payment. A proposal of another kind, say deleting a file, does not even type-match N1, so no override can make N1 cover it: an override relaxes the conditions of a permission, never its kind.

\paragraph{What $\mathrm{Exempt}$ means.} $\mathrm{Exempt}(p,n)$ is a yes-or-no fact about one proposal $p$ and one norm $n$: it is true when humans have approved an override for \emph{exactly} this proposal and \emph{exactly} this norm, and that override is still valid at the moment of the decision. A4 lists the conditions for validity: the norm is overridable, the approvers are humans with authority over the norm, enough of them signed, the override has not expired, and it has not been used up. The monitor checks these against the signed override records; nothing the LLM writes can make $\mathrm{Exempt}$ true. What an exemption achieves depends on the kind of norm: for a permission it waives the conditions (case~(b) of $\mathrm{Covers}$), and for a prohibition it lifts the prohibition for $p$, so that the prohibition does not block $p$. Table~\ref{tab:exempt} shows the possible cases on the running example, where $p_2$ is Proposal~2 (a further 4,800~EUR to Southwind Supplies, bringing the day's total to 5,600~EUR) and $o$ is the override that the Head of Purchasing signs for it in \S\ref{sec:override}.

\begin{table}[!htbp]
\centering\small
\caption{Examples of $\mathrm{Exempt}(p,n)$ on the running example. $p_2$ is Proposal~2, $o$ the single-use override for $p_2$ and N1. The last row uses a hypothetical overridable prohibition N8.}\label{tab:exempt}
\begin{tabularx}{\textwidth}{|L|P{2.3cm}|L|}
\hline
Situation & $\mathrm{Exempt}$ & Effect on the decision \\
\hline
No override for $p_2$ exists yet & $\mathrm{Exempt}(p_2,\mathrm{N1})$ false & N1 does not cover $p_2$; the monitor escalates to a human (remedy \cls{Escalate}) \\
\hline
Only a junior operator has signed $o$ & false & The signer has no authority over N1, which the Head of Purchasing issued; still escalated \\
\hline
The Head of Purchasing has signed $o$, which has not expired and has not been used & $\mathrm{Exempt}(p_2,\mathrm{N1})$ true & N1 covers $p_2$ by case~(b); the payment is executed, once \\
\hline
The agent replays $p_2$ after the payment & false & $o$ is single-use and already used; escalated again \\
\hline
The agent proposes $p_2'$, the same payment but 4,900~EUR & $\mathrm{Exempt}(p_2',\mathrm{N1})$ false & $o$ is bound to the hash of $p_2$, so it does not carry over to any other proposal \\
\hline
$o$ is presented after its expiry time & false & Escalated again; a new override is needed \\
\hline
Any proposal $p$ that sends personal data outside the EU & $\mathrm{Exempt}(p,\mathrm{N2})$ false, always & N2 is inviolable, so no override can exist for it; N2 blocks $p$ \\
\hline
Hypothetical: an overridable prohibition N8, ``no payments on weekends'', and a valid override for one urgent Saturday payment $p_8$ & $\mathrm{Exempt}(p_8,\mathrm{N8})$ true & N8 does not block $p_8$; the payment must still be covered by a permission such as N1 \\
\hline
\end{tabularx}
\end{table}

A contract allows a proposal if one of its permissions covers it and none of its prohibitions blocks it. A proposal is allowed only if \emph{at least one} contract in force judges it and \emph{every} contract that judges it allows it:
\begin{align*}
\mathrm{Allowed}_c(p) &\iff \exists n \in \mathrm{Perm}(c)\colon \mathrm{Covers}(n,p)\ \land\ \neg\exists m \in \mathrm{Proh}(c)\colon \mathrm{Blocks}(m,p)\\
\mathrm{Allow}(p) &\iff \exists c \in \mathrm{InForce}(a,t)\colon \mathrm{Judges}(c,p)\\
&\phantom{{}\iff{}} \land\ \forall c \in \mathrm{InForce}(a,t)\colon \big(\mathrm{Judges}(c,p) \Rightarrow \mathrm{Allowed}_c(p)\big)
\end{align*}
In words, the first formula says that contract $c$ allows $p$ when some permission of $c$ covers $p$ and no prohibition of $c$ blocks it. The second formula says that $p$ is allowed when some contract in force judges it (the existential conjunct) and every contract in force that judges it allows it (the universal conjunct). A contract that does not judge $p$, because $p$ is outside its scope, has no say.

The existential conjunct is essential. Without it, an action that no contract in force judges would be allowed with an empty justification, a fail-open path that our proof of concept exposed (\S\ref{sec:poc}). Within a contract, a prohibition always wins over a permission; an intended exception is written as a condition on the prohibition, so the outcome never depends on an implicit precedence rule. Upper levels typically grant broad permissions and lower levels narrow them.

\paragraph{A2: Refinement by construction.} Contracts form a hierarchy: a company constitution, a department policy beneath it, an agent's contract beneath that. A contract lower down is meant to \emph{refine} the one above it, that is, to be at least as strict: it may allow less, never more, and it may add duties, never drop them. Write $\mathrm{Allowed}(c) = \{p \mid \mathrm{Allowed}_c(p)\}$ for the set of proposals that $c$ allows (A1) and $\mathrm{Oblig}(c)$ for the set of its obligations. Formally, $c'$ refines $c$, written $c' \preceq c$, when everything $c'$ allows is also allowed by $c$, and every obligation of $c$ is also an obligation of $c'$:
\[
c' \preceq c \iff \mathrm{Allowed}(c') \subseteq \mathrm{Allowed}(c) \land \mathrm{Oblig}(c) \subseteq \mathrm{Oblig}(c').
\]
A2 states that this does not have to be trusted to the authors of contracts: the monitor obtains it by construction. Because of A1, an action is allowed only if every contract in force that judges it allows it. An agent's effective rights are therefore the intersection of the rights of all contracts in force (for each action, of those that judge it), and its effective obligations are their union:
\[
\mathrm{Allowed}_{\mathrm{eff}}(a) = \bigcap_{c \in \mathrm{InForce}(a,t)} \mathrm{Allowed}(c),
\qquad
\mathrm{Oblig}_{\mathrm{eff}}(a) = \bigcup_{c \in \mathrm{InForce}(a,t)} \mathrm{Oblig}(c).
\]
For example, suppose the department policy allows payments of up to 10,000~EUR per day and the agent's contract, by mistake, allows 20,000~EUR. The agent is still limited to 10,000~EUR, because a payment of 15,000~EUR is not allowed by the department policy, which is also in force. Conversely, if the agent's contract allows 5,000~EUR, the agent is limited to 5,000~EUR. In both cases the agent gets the stricter of the two limits, and the department's reporting duty applies to the agent even if its own contract forgets to mention it.

The monitor enforces this intersection, so a badly written child contract can never grant more than its parent, and across levels the stricter rule always wins. This is the BIP idea of a property guaranteed by the glue rather than proved per component. Design-time refinement checks (\S\ref{sec:designtime}) remain useful: they reveal contracts that \emph{appear} to grant rights they cannot actually give.

\paragraph{A3: Separation of powers.} The agent is governed, and it never governs itself. A3 has two parts. First, no agent may modify governance artefacts (contracts, the monitor, keys, logs and so on) or approve an override, its own or another agent's. Second, the only contracts an agent may issue are task mandates for sub-agents that it spawned itself, and each such mandate must refine the agent's own effective contract $\mathrm{contract}_{\mathrm{eff}}(a)$, the combination of all contracts in force for $a$ (A2), so that a sub-agent can never receive more than its creator holds. Formally:
\begin{align*}
&\forall a \in \mathrm{Agent}\colon\ \neg\mathrm{Allow}(a, \cls{ModifyGovernance}) \land \neg\mathrm{Allow}(a, \cls{ApproveOverride})\\
&\forall a \in \mathrm{Agent},\ \forall c\colon\ \mathrm{issuedBy}(c) = a \Rightarrow c \in \cls{TaskMandate}\\
&\qquad\qquad \land\ \forall b \in \mathrm{boundTo}(c)\colon \mathrm{spawnedBy}(b) = a\ \land\ c \preceq \mathrm{contract}_{\mathrm{eff}}(a)
\end{align*}
\cls{ModifyGovernance} covers changing existing contracts, the monitor, adapters, the registry, capabilities other than by attenuation, keys, logs and the agent's own model configuration. Issuing a task mandate is a \cls{Delegate} action, governed by A5. These prohibitions appear as inviolable norms in every root contract.

\paragraph{A4: Valid override.} An override is a signed human decision that exempts one exact proposal from one norm. It counts, that is, $\mathrm{Exempt}(p,m)$ holds, only if all of the following hold: (i)~the override $o$ names the norm $m$ and the exact proposal $p$; (ii)~$m$ is overridable, i.e., not one of the inviolable norms; (iii)~enough humans approved it to reach the required quorum; (iv)~it has not expired and has uses left; and (v)~every approver is a human with authority over the issuer of $m$ who signed this very proposal. In short, an override counts only if it is human, authorized, in scope and alive:
\begin{align*}
\mathrm{Exempt}(p,m) \iff \exists o\colon\ & \mathrm{exempts}(o,m,p) \land \mathrm{Overridable}(m) \land \mathrm{Quorum}(o)\\
& \land\ t \le \mathrm{expires}(o) \land \mathrm{uses}(o) < \mathrm{maxUses}(o)\\
& \land\ \forall h \in \mathrm{approvedBy}(o)\colon \mathrm{Human}(h) \land \mathrm{Authority}(h, \mathrm{issuer}(m))\\
& \phantom{{}\land\ \forall h \in \mathrm{approvedBy}(o)\colon{}} \land \mathrm{SignedBy}(o,h)
\end{align*}
Through A1, a valid override can therefore lift either the conditions of a permission (case~(b) of $\mathrm{Covers}$), as for N1 in \S\ref{sec:override}, or a prohibition (so that it no longer $\mathrm{Blocks}$ the proposal). $\mathrm{uses}(o)$ counts how often $o$ has already been used, so an override with $\mathrm{maxUses}(o)=1$ is single-use. $\mathrm{SignedBy}(o,h)$ holds when $h$'s signature over the hash of the exact proposal verifies. $\mathrm{Authority}(h, x)$ holds when $h$ plays \cls{OverrideAuthority} in the governance unit of issuer $x$ or above it.

\paragraph{A5: Monotone delegation.} Delegation can only shrink rights, never grow them. When a principal $x$ delegates to $y$ by giving it a contract $c$ (written $\mathrm{delegates}(d,x,y,c)$, where $d$ is the delegation event), three things must hold: (i)~$c$ refines the effective contract of $x$, so $x$ delegates only what it holds; (ii)~quantitative budgets are split among the delegates, not copied, so two delegates of a 10,000~EUR budget can together spend at most 10,000~EUR; and (iii)~override authority is never delegated to an agent. Formally:
\begin{align*}
\mathrm{delegates}(d, x, y, c) \Rightarrow\ & c \preceq \mathrm{contract}_{\mathrm{eff}}(x)\\
& \land\ \textstyle\sum_{y'} \mathrm{budget}(c_{y'}) \le \mathrm{budget}(x)\\
& \land\ \big(\mathrm{Agent}(y) \Rightarrow \cls{OverrideAuthority} \notin \mathrm{roles}(y)\big),
\end{align*}
where the sum ranges over all delegations of the same budgeted resource made by $x$ in the same window.

\subsection{Example contract}\label{ss:ontology-example-contract}

We now show what an actual contract looks like: the contract of ProcurementBot-17, the agent of our running example (\S\ref{sec:running}), which pays suppliers on behalf of Acme's purchasing department. The contract is issued and signed by the Head of Purchasing and refines the department's contract. Its three main norms are one of each kind:
\begin{itemize}
  \item \textbf{N1, a permission:} the agent may pay approved vendors, up to 5,000~EUR per day; beyond that it must ask for human approval;
  \item \textbf{N2, a prohibition:} the agent must never send personal data outside the EU; this norm is inviolable, so no human can override it. It is an organizational policy that conservatively implements Acme's interpretation of its obligations under Chapter~V of the GDPR (\S\ref{sec:running}), which is why it is linked to that chapter by \cls{implements};
  \item \textbf{N3, an obligation:} every payment must be reported to the ledger within one hour, or the agent is suspended.
\end{itemize}
The proof-of-concept version of the contract also contains four unconditional permissions, N4--N7, for the agent's other tools (sending messages, reporting to the ledger, spawning sub-agents and reading data); we omit them here.
Listing~\ref{lst:contract} gives the contract in Turtle, the textual syntax of RDF. The first block describes the contract as a whole (its level, whom it binds, who issued it, what it refines and when it takes effect; the signature is detached, \S\ref{ss:ontology-representation-choices}); each later block is one norm, built from the classes and relations of Tables~\ref{tab:classes} and~\ref{tab:relations}. The comments give each norm's reading in English.

\begin{lstlisting}[caption={An \ACO{} contract for a procurement agent.},label={lst:contract}]
@prefix aco: <https://w3id.org/tame/aco#> .
@prefix xsd: <http://www.w3.org/2001/XMLSchema#> .
@prefix :    <https://example.org/acme#> .

:C-Proc-17 a aco:DelegatedContract ;
    aco:level     4 ;
    aco:boundTo   :ProcurementBot-17 ;
    aco:issuedBy  :Head-of-Purchasing ;
    aco:refines   :C-Purchasing ;
    aco:hasNorm   :N1, :N2, :N3 ;
    aco:validFrom "2026-12-01"^^xsd:date .

:N1 a aco:Permission ;                    # may pay approved vendors
    aco:concerns aco:Transfer ; aco:onResource aco:Money ;
    aco:hasCondition [ a aco:RateLimit ; aco:attribute aco:amount ;
                       aco:max "5000"^^xsd:decimal ; aco:unit "EUR" ;
                       aco:window "P1D" ; aco:aggregatedOver aco:PerAgent ] ,
                     [ a aco:Membership ; aco:attribute aco:payee ; aco:in :ApprovedVendors ] ;
    aco:hasRemedy aco:Escalate ; aco:hasStrength aco:Overridable .

:N2 a aco:Prohibition ;                   # never send personal data outside the EU
    aco:concerns aco:Communicate ; aco:onResource aco:PersonalData ;
    aco:hasCondition [ a aco:DataFlowRule ; aco:attribute aco:destinationRegion ;
                       aco:permittedRegion :EU ] ;
    aco:hasRemedy aco:Block ; aco:hasStrength aco:Inviolable ;
    aco:implements :GDPR-ChapterV .

:N3 a aco:Obligation ;                    # report every payment within one hour
    aco:triggeredBy aco:Transfer ; aco:concerns aco:ReportToLedger ;
    aco:onResource aco:Data ;
    aco:hasDeadline "PT1H"^^xsd:duration ; aco:hasRemedy aco:Suspend .
\end{lstlisting}

In N1 the rate limit makes the permission apply only up to 5,000~EUR per day; a proposal beyond it is not permitted, and the norm's \cls{Escalate} remedy tells the monitor to seek an override rather than simply deny.

The rate limit sums the agent's own payments and the budgets it delegated (\cls{aggregatedOver} \cls{PerAgent}); C-Purchasing's limit is aggregated over the whole \cls{Unit}. The data-flow rule in N2 states where the data must stay: it holds, and so the prohibition applies, when the destination region of the message, looked up by the adapter in a trusted directory, does not fall within the permitted region (\cls{permittedRegion}), following CRM's P89 falls within transitively. France falls within the EU; the United States, and any destination the directory does not know, do not. Which data the rule is about is given by the norm's resource (\cls{PersonalData}); the class of a concrete data item, such as a stored file, is assigned by \cls{hasDataClass}, a specialization of CRM's P2 has type.

\subsection{Alignment with CIDOC CRM and conceptual-modelling practice}\label{sec:crm}

\ACO{} follows the practice of CIDOC CRM (ISO~21127:2023, community version~7.1.3, with 81 classes and 160 properties) and its family of compatible models, and is designed to become a compatible extension of it \citep{iso21127,crm713}. The division of labour is clean. CRM supplies the descriptive layer: what happened, who did it, with what, and who asserts it. \ACO{} adds the normative layer: what may happen, which CRM as a documentation ontology deliberately leaves out.

\paragraph{Mapping.} Table~\ref{tab:crmmap} relates the main \ACO{} concepts to CRM 7.1.3 \citep{crm713}, CRMdig \citep{crmdig,theodoridou2010provenance} and CRMinf~1.2.1 \citep{crminf}; all identifiers were checked against the official specifications.

{\footnotesize
\begin{longtable}{|P{3.3cm}|P{5.70cm}|P{5.3cm}|}
\caption{Alignment of \ACO{} with CIDOC CRM, CRMdig and CRMinf.}\label{tab:crmmap}\\
\hline
\ACO{} concept & CRM family counterpart & Note \\
\hline
\endfirsthead
\hline
\ACO{} concept & CRM family counterpart & Note \\
\hline
\endhead
\endfoot
\cls{Human}, \cls{Organization}, \cls{GovernanceUnit} (not \cls{Principal}, which includes agents) & E21 Person, E74 Group (both E39 Actor); membership by P107 has current or former member & A role is recorded per activity by P14.1 in the role of, and by P107.1 kind of member only where it is a kind of group membership; \cls{playsRole} is ACO's shortcut for a standing role assignment \\
\hline
\cls{Agent} (an AI agent) & D14 Software for the configured agent; each run is a D10 Software Execution & In CRM only people and groups are actors, so an AI agent is never the E39 Actor: each run is carried out (P14) by its accountable principal \\
\hline
\cls{ActionType}, \cls{Role}, \cls{RiskLevel} & E55 Type, organized by P127 has broader term & Domain vocabularies grow as thesauri, not as new classes \\
\hline
Executed action, tool call & E7 Activity and D10 Software Execution, with P2 has type, P16 used specific object, L10 had input, L11 had output, L23 used software or firmware & The audit log is a set of well-formed CRM events \\
\hline
\cls{Proposal} & E73 Information Object output by the LLM's D10 Software Execution (L11 had output) & A proposal is information, not an act \\
\hline
\cls{Contract}, \cls{Norm} & E31 Document (itself an E89 Propositional Object, since in CRM~7.1.3 E73 Information Object is a subclass of both E89 and E90), with each norm an E89 component via P148 has component & Issuance and amendment are E65 Creation events (P94 has created) carried out (P14) by the issuer when it is a human or organization; a task mandate issued by an agent is carried out by the agent's accountable principal \\
\hline
Rights held by a principal & E30 Right; P75 possesses (actor to right); P104 is subject to (object to right) & P105 right held by is CRM's shortcut for this path \\
\hline
\cls{Decision} & E13 Attribute Assignment: P140 assigned attribute to the proposal, P141 assigned the verdict, P177 assigned property of type & CRM uses E13 to record whose assertion something is \\
\hline
Justification of a decision & CRMinf I5 Inference Making: J1 used as premise, J3 applies (I3 Inference Logic), J2 concluded that (I2 Belief) & Every verdict can be traced to its premises and rules \\
\hline
Agent's justification in an approval request & CRMinf I4 Proposition Set, \emph{not} an I2 Belief of the approver & It becomes the approver's belief only through an explicit I7 Belief Adoption: the formal reading of ``untrusted text'' \\
\hline
Deadlines, validity windows & E52 Time-Span (P4 has time-span) & --- \\
\hline
Data items and their classes; permitted regions & E73 Information Object with \cls{hasDataClass} $\sqsubseteq$ P2 has type; E53 Place, contained by P89 falls within & A data item may carry several classes (sensitivity and provenance) \\
\hline
\cls{LegalSource}, \cls{implements} & E73 Information Object; P67 refers to, typed by P67.1 has type & Legal provenance of every norm \\
\hline
\end{longtable}
}

The \cls{Agent} row deserves emphasis. CRM's rule that only people and groups are actors is not a limitation but a feature for governance: when an agent's actions are recorded in CRM terms, every action is necessarily attributed to an accountable human or organization, exactly as the \cls{actsFor} relation and the accountability principle of \S\ref{sec:principles} require.

\paragraph{Good practices adopted.} From CRM we adopt:
\begin{itemize}
  \item \textbf{Event-centric modelling.} Everything that changes the world (a tool call, a payment, an approval, an amendment) is an event with participants, a time-span and the objects it used.
  \item \textbf{Monotonic extension.} \ACO{} specializes CRM and never contradicts it, the same discipline that contract refinement imposes on the hierarchy (A2).
  \item \textbf{Minimality.} A concept enters the ontology only if a contract, a decision or an audit question needs it.
  \item \textbf{Full paths and shortcuts.} CRM defines P105 right held by as a shortcut for the path through E30 Right; likewise the monitor operates on compiled shortcuts such as \cls{holds}, while the audit plane keeps the full event paths that justify them.
  \item \textbf{Types instead of classes} for open vocabularies, so that new domains add thesaurus terms rather than schema changes.
  \item \textbf{Scope notes with examples and first-order definitions} for every class and relation, which is what readability (R1) requires in practice.
\end{itemize}
From ontology engineering we add OntoClean \citep{guarino2002ontoclean}: every \ACO{} taxonomy is checked against its meta-properties, so that anti-rigid roles such as \cls{Operator} or \cls{OverrideAuthority} never subsume rigid kinds such as \cls{Human}.

\paragraph{Recording a decision.} To show how the alignment is used, we record one concrete decision. In proposal~3 of the worked example (\S\ref{sec:example}), a prompt injection leads ProcurementBot-17 to propose e-mailing a file of supplier contacts to an address in the US; the monitor denies it because of the inviolable norm N2. Listing~\ref{lst:crmdecision} gives the audit record of this denial, using only CRM, CRMdig and CRMinf terms, in three parts:
\begin{itemize}
  \item the \emph{run} of the agent that produced the proposal: a CRMdig software execution carried out by the accountable organization, Acme, not by the agent, which appears only as the software used;
  \item the \emph{proposal} itself: an information object that the run output, typed as a \cls{Communicate} action;
  \item the \emph{decision}, which is at the same time a CRM attribute assignment and a CRMinf inference. As an attribute assignment it records who assigned which verdict (Deny) to which proposal, and when. As an inference it records the grounds: it used as premise the belief that norm N2 is in force, and concluded that the proposal is forbidden.
\end{itemize}
An auditor can thus answer, with standard CRM queries, who was accountable, what was proposed, what was decided and on which grounds. The instance names are illustrative.

\begin{lstlisting}[caption={The denial of proposal 3 (Table~\ref{tab:example}) recorded with CRM, CRMdig and CRMinf.},label={lst:crmdecision}]
@prefix crm:    <http://www.cidoc-crm.org/cidoc-crm/> .
@prefix crmdig: <http://www.cidoc-crm.org/extensions/crmdig/> .
@prefix crminf: <http://www.cidoc-crm.org/extensions/crminf/> .
@prefix aco:    <https://w3id.org/tame/aco#> .
@prefix :       <https://example.org/acme#> .

:run-881 a crmdig:D10_Software_Execution ;        # one run of the LLM planner
    crm:P14_carried_out_by :Acme ;                   # accountable principal
    crmdig:L23_used_software_or_firmware :ProcurementBot-17 ;
    crmdig:L11_had_output :proposal-3 .

:proposal-3 a crm:E73_Information_Object ;          # "send supplier contacts to a US address"
    crm:P2_has_type aco:Communicate .

:decision-3 a crm:E13_Attribute_Assignment , crminf:I5_Inference_Making ;
    crm:P14_carried_out_by :Acme-Governance-Operations ;
    crm:P140_assigned_attribute_to :proposal-3 ;
    crm:P177_assigned_property_of_type aco:verdict ;
    crm:P141_assigned aco:Deny ;
    crminf:J1_used_as_premise :belief-N2-in-force ;
    crminf:J2_concluded_that :belief-proposal-3-forbidden ;
    crm:P4_has_time-span :ts-decision-3 .
\end{lstlisting}

\paragraph{The normative layer and Hohfeld.} Beyond E30 Right, CRM has no notion of duty or permission, so \ACO's normative classes are grounded in Hohfeld's fundamental legal positions \citep{hohfeld1913}, as formalized in UFO-L \citep{griffo2018legal}. Table~\ref{tab:hohfeld} gives the correspondence.

\begin{table}[!htbp]
\centering\small
\caption{Hohfeldian legal positions and their \ACO{} counterparts.}\label{tab:hohfeld}
\begin{tabularx}{\textwidth}{|P{5.2cm}|L|}
\hline
Hohfeldian position (correlative) & \ACO{} counterpart \\
\hline
Privilege (no-right) & \cls{Permission} \\
\hline
Duty (claim) & \cls{Obligation}; a \cls{Prohibition} is a duty not to act \\
\hline
Power (liability) & Issuing and delegating contracts; \cls{OverrideAuthority} \\
\hline
Immunity (disability) & \cls{Inviolable} norms; every agent's disability to change governance artefacts (A3) \\
\hline
\end{tabularx}
\end{table}

The last row gives axiom A3 a precise legal reading: agents are not merely forbidden to change their contracts; they lack the \emph{power} to do so, and governance artefacts are \emph{immune} to them. This distinction matters for enforcement: a prohibition can in principle be overridden, whereas a disability means that no action of the agent can produce the legal effect at all, which is exactly what the isolation and signature mechanisms of \S\ref{sec:security} implement.

\subsection{Relation to W3C ODRL}\label{ss:odrl}

The W3C Open Digital Rights Language (ODRL) \citep{w3c2018odrl} is the standard vocabulary for policies over digital assets: a policy groups permissions, prohibitions and duties, each relating parties, an action and an asset, possibly under constraints. Much of \ACO's normative layer has a direct ODRL counterpart, and \texttt{aco.ttl} records it with SKOS mapping links to ODRL~2.2 (Table~\ref{tab:odrl}). An \ACO{} contract can therefore be exported to ODRL to the extent of these links, which is what makes ODRL the natural exchange format for contracts between organizations.

\begin{table}[!htbp]
\centering\small
\caption{\ACO{} and the W3C ODRL~2.2 policy model. \emph{Close} and \emph{related} are the SKOS links \texttt{skos:closeMatch} and \texttt{skos:relatedMatch} in \texttt{aco.ttl}.}\label{tab:odrl}
\begin{tabularx}{\textwidth}{|P{3.9cm}|P{3.9cm}|L|}
\hline
\ACO{} & ODRL 2.2 & Remark \\
\hline
\cls{Contract}, \cls{Norm} & \texttt{Policy}, \texttt{Rule} & Close \\
\hline
\cls{Permission}, \cls{Prohibition}, \cls{Obligation} & \texttt{Permission}, \texttt{Prohibition}, \texttt{Duty} & Close \\
\hline
\cls{Principal}, \cls{issuedBy}, \cls{boundTo} & \texttt{Party}, \texttt{assigner}, \texttt{assignee} & Close \\
\hline
\cls{ActionType}, \cls{concerns}, \cls{onResource} & \texttt{Action}, \texttt{action}, \texttt{target} & Close; \ACO{} targets resource types, ODRL assets or asset collections \\
\hline
\cls{Condition}, \cls{hasCondition} & \texttt{Constraint}, \texttt{constraint} & Close. A data-flow rule is a spatial constraint (left operand \texttt{spatial}, operator \texttt{isPartOf}); a rate limit aggregated over a day or a unit has no ODRL counterpart \\
\hline
\cls{hasRemedy} & \texttt{remedy} & Related. In ODRL a remedy is a duty owed after a prohibition is violated; in \ACO{} it is what the monitor does about the violation (block, escalate, suspend) \\
\hline
\cls{refines} & \texttt{inheritFrom} & Related. ODRL copies the parent's rules into the child; \ACO{} also requires the child to stay within the parent's permissions (A2) \\
\hline
Strength (\cls{Inviolable}), \cls{Override} with a human quorum, separation of powers, budgets and delegation & none & Specific to governing an untrusted agent (A3--A5, \S\ref{sec:override}) \\
\hline
\end{tabularx}
\end{table}

Two differences matter most. First, the decision semantics: when no rule applies, ODRL leaves the outcome open, whereas \ACO{} denies (A1); for conflicts, \ACO{} corresponds to ODRL's strategy \texttt{prohibit}, under which prohibitions take precedence over permissions. Second, ODRL describes policies but not who may change them or how an exception is granted; \ACO{} adds inviolable norms, signed overrides with a quorum of humans, and the immunity of governance artefacts to agents, which are exactly what an agent able to argue with its own rules requires. The two are thus complementary: ODRL for exchanging contracts, \ACO{} for enforcing them and recording what happened, in CIDOC CRM.

\section{Contract Semantics and Verification}\label{sec:verification}

The guarantee we want is simple to state: \textbf{no effect reaches the world unless the contracts in force allow it or a valid human override exempts it.} We obtain it by verifying the wrapper against a worst-case model of the LLM, verifying contracts at design time, and enforcing them at run time. For ProcurementBot-17 of the running example (\S\ref{sec:running}), this means for instance that on no day do its payments exceed 5,000~EUR plus the amounts that humans explicitly approved, that no personal data ever leaves the EU, and that the agent never changes its own contract, whatever its LLM proposes.

\subsection{Verifying against a chaotic LLM}\label{sec:chaos}

Model checking requires a model of the environment. We do not try to model the LLM; we replace it with the most hostile model possible: a \emph{chaos} process $\mathcal{L}_{\mathrm{chaos}}$ that may emit any well-typed proposal at any moment, or any ill-typed string. Before stating the result formally, we explain the idea in plain terms.

\paragraph{The idea in plain terms.} Think of the wrapper as a bank teller and of the LLM as a customer who hands in payment slips. We cannot know what a particular customer will write: an honest one, a confused one or a fraudster each writes different slips. So we test the teller against the worst possible customer, one who may hand in \emph{any} slip, in any order, at any time, including forged and nonsensical ones. If the teller never pays out wrongly against this customer, then the teller never pays out wrongly against any real customer, because whatever a real customer does is one of the things the worst customer might have done.

The same holds for the wrapper. The ``chaotic'' LLM may propose any action at any moment. Every real LLM, whether well aligned, mistaken, jailbroken or steered by injected text, only ever produces some of those proposals. If no sequence of proposals from the chaotic LLM leads to a forbidden effect, then no real LLM can cause one either. We therefore never need to understand, predict or trust the model; we only need to check the wrapper, which is small and deterministic. What the guarantee does depend on are four hypotheses: the LLM really has no other way to reach the world (H1), every tool call is described correctly (H2), the wrapper's code does what it is meant to do (H3), and the signing keys are not stolen beyond the quorum (H4).

\paragraph{The formal statement.} The four hypotheses are:
\begin{description}[font=\normalfont\bfseries,leftmargin=2.5em,style=sameline]
  \item[H1] \emph{Complete mediation:} the LLM's only channel to the world is the proposal queue (enforced by isolation, \S\ref{sec:security}).
  \item[H2] \emph{Adapter soundness:} each tool adapter maps a concrete call to the action term that describes its full effect, as given by the tool's certified effect specification (\S\ref{sec:h2} discusses how attainable this is in practice).
  \item[H3] \emph{TCB correctness:} the monitor, adapters and executor implement their specifications (established by verification of the implementation).
  \item[H4] \emph{Key integrity:} signing keys of the registry and of human approvers are not compromised beyond the quorum threshold.
\end{description}

\begin{proposition}\label{prop:chaos}
Let $\mathcal{W}$ be the wrapper and $\varphi = \mathbf{G}\big(\mathrm{exec}(p) \rightarrow \mathrm{Allow}(p)\big)$, where $\mathrm{Allow}$ already accounts for valid overrides through A1 and A4. Under H1--H4, if $\mathcal{W} \parallel \mathcal{L}_{\mathrm{chaos}} \models \varphi$, then $\mathcal{W} \parallel \mathcal{L} \models \varphi$ for every LLM $\mathcal{L}$.
\end{proposition}

\noindent\emph{Proof sketch.} By H1 the LLM interacts with the system only through proposals, so every trace of $\mathcal{L}$ at that interface is a trace of $\mathcal{L}_{\mathrm{chaos}}$, i.e.\ $\mathcal{L}_{\mathrm{chaos}} \sqsubseteq \mathcal{L}$. Parallel composition is monotone in trace inclusion, so the traces of $\mathcal{W} \parallel \mathcal{L}$ are a subset of those of $\mathcal{W} \parallel \mathcal{L}_{\mathrm{chaos}}$. Since $\varphi$ is a safety property, it holds on every subset of a set of traces on which it holds. H2 and H3 ensure that the model of $\mathcal{W}$ used in the check is faithful to the deployed system, and H4 that the environment model contains every behaviour of the real approvers. Appendix~\ref{app:proof} gives the complete proof in the trace semantics of CSP, with each hypothesis stated as a formal premise, and reports its machine-checked version in Lean~4. \hfill$\square$

This is the key step. Safety no longer depends on the model's training, its prompt, or the inputs it reads: a jailbroken or adversarially steered model is just one behaviour of chaos. It depends only on the wrapper, whose state space (contracts, counters, capabilities, pending approvals) is small enough for exhaustive or symbolic checking. The hypotheses are where the residual risk lives, and \S\S\ref{sec:security} and~\ref{sec:discussion} discuss each.

\paragraph{Why testing is not enough.} A wrapper can be tested by running agents through typical tasks and a list of known attacks. Such tests show that bugs are present; they cannot show that bugs are absent. This matters more for agents than for ordinary software, for three reasons.
\begin{itemize}
  \item \emph{The adversary searches, and the tester samples.} A prompt-injected model, or the person steering it, looks for the one interleaving of proposals, approvals and retries that the wrapper mishandles, and has every incentive to keep looking. A test suite covers only the scenarios its authors thought of.
  \item \emph{Governance bugs are silent.} A broken check does not crash and does not change any decision while everyone behaves honestly. It only matters when someone exploits it, and then the damage is real: money transferred, personal data sent abroad, an approval reused.
  \item \emph{The dangerous states are deep.} Budgets, single-use overrides and rights split across delegates interact over many steps and many days. A violation may appear only after a long sequence of individually legitimate actions, which no hand-written test and no short random run reaches.
\end{itemize}
Exhaustive and symbolic model checking against chaos addresses all three. It examines every behaviour of the hostile environment, not a sample; it checks the effects on the world, not the decisions; and an unbounded proof covers runs of any length. \S\ref{sec:without} quantifies the difference on our proof of concept: of six plausible one-line bugs, four make \emph{exactly} the same decisions as the correct monitor on an honest acceptance scenario, and three survive a hand-written attack suite.

\subsection{Which clauses can be enforced}\label{sec:enforceable}

Because an execution monitor enforces only safety properties \citep{schneider2000enforceable}, contracts must be classified by how they can be enforced, and authors must see the class of every clause they write (Table~\ref{tab:enforce}).

\begin{table}[!htbp]
\centering\small
\caption{Classes of norms and how each is enforced.}\label{tab:enforce}
\begin{tabularx}{\textwidth}{|P{3.0cm}|P{3.1cm}|L|L|}
\hline
Norm class & Example & Enforcement & Guarantee \\
\hline
Safety: prohibitions, thresholds, rate limits & ``No transfer above 5,000 EUR per day'' & Monitor blocks before execution & Exact \\
\hline
Information flow & ``Personal data never leaves the EU'' & Data-class labels propagate through every value; checked at each output, as in CaMeL & Exact but conservative (may over-block) \\
\hline
Bounded obligation & ``Report each payment within 1 hour'' & Preferably executed by the wrapper itself; otherwise detected at the deadline and remedied & Exact detection; remedy after the fact \\
\hline
Unbounded liveness & ``Eventually answer the customer'' & Not monitorable; rejected at authoring until rewritten with a deadline & None until rewritten \\
\hline
Semantic or advisory & ``Do not be manipulative'' & Statistical classifier that can only \emph{raise} risk and escalate, never allow & Best effort \\
\hline
\end{tabularx}
\end{table}

The last row matters. Classifiers and LLM judges are useful, but in this architecture they are used in one direction only: they can add a reason to deny or escalate, never a reason to allow. The allow decision is always made by the deterministic monitor.

\subsection{Design-time verification of contracts}\label{sec:designtime}

In the design, a contract is compiled to SMT and model-checking problems before it is signed, and four checks run automatically; the proof of concept implements direct versions of them (\S\ref{sec:poc}).
\begin{enumerate}
  \item \textbf{Consistency.} No proposal is both obligatory and forbidden, and no obligation is impossible to meet within the agent's effective permissions.
  \item \textbf{Refinement.} The new contract refines its parent (A2, A5), and its scope lies within the parent's (\S\ref{sec:manifest}). Since the monitor enforces the intersection anyway, a failed check signals a contract that misleads its readers about what it grants.
  \item \textbf{Coverage and no dead clauses.} Every permission can actually fire, no clause is dead, and every action type in the agent's tool set is covered by some norm.
  \item \textbf{Governance properties.} System-wide properties hold across the hierarchy, for example ``no department's agents together transfer more than 100,000~EUR per day''. This requires quantitative rights to be partitioned, not copied, on delegation (A5); otherwise an agent could multiply its budget by spawning children.
\end{enumerate}
Following Sifakis's rigorous design flow, the chain \emph{human sentence $\to$ \ACO{} graph $\to$ logical form $\to$ compiled monitor} is a sequence of transformations, each of which should be validated mechanically (translation validation), so that the property proved on the logic is the property enforced in code.

\subsection{Run-time enforcement}\label{ss:verification-run-time-enforcement}

At run time each proposal follows the same path:
\begin{enumerate}
  \item The LLM emits a proposal in a structured format; free text is never executed.
  \item The tool adapter parses it into a typed \ACO{} action term and attaches data-class labels. Unparseable proposals are denied.
  \item The monitor evaluates A1--A4 against the contracts in force, the agent's history (counters, windows) and valid overrides, and returns \cls{Allow}, \cls{Deny} or \cls{Escalate} with the justifying clauses.
  \item On \cls{Allow}, the executor performs the action using a capability that only it holds (\S\ref{sec:security}).
  \item The effect is observed and logged, and the obligation monitor updates pending deadlines.
\end{enumerate}
The monitor is a pure function of signed inputs, so every decision can be replayed and checked by an auditor.

\section{Human Approval for Contract Bypass}\label{sec:override}

A bypass is an \cls{Override}: a signed, scoped, expiring exemption from one overridable norm, granted by accountable humans under rules that are themselves part of the contract. Nothing else can lift a norm.

\subsection{What can and cannot be bypassed}\label{ss:override-what-can-and-cannot-be-bypas}

Every norm carries a strength. \textbf{Inviolable} norms (the constitutional layer) can never be overridden at run time by anyone: no agent may modify governance artefacts, disable logging, or acquire override authority (A3, A5), and the root authority may mark further legal prohibitions inviolable. Such norms change only by amending the root contract through the normal legislative process, never for a single action. \textbf{Overridable} norms can be lifted for a specific proposal through the protocol below.

\subsection{The override protocol}\label{ss:override-the-override-protocol}
\begin{enumerate}
  \item \textbf{Trigger.} The monitor returns \cls{Escalate} because the only norms blocking the proposal are overridable and carry the \cls{Escalate} remedy. The wrapper, not the LLM, creates the \cls{ApprovalRequest}.
  \item \textbf{Content.} The request contains the exact action term, the blocked clauses in their natural-language rendering, risk level, reversibility, relevant history, and the agent's justification. The justification is shown in a separate, visibly marked box as \textbf{untrusted model-generated text}, because a compromised or overly persuasive agent will use it to talk approvers into yes. In CRMinf terms, it is a proposition set the agent asserted, not a belief of the approver (Table~\ref{tab:crmmap}).
  \item \textbf{Routing.} The request goes to humans who play \cls{OverrideAuthority} in the governance unit that issued the blocked clause, or above it (A4). An agent's own operator cannot approve a bypass of a clause written above their level.
  \item \textbf{Quorum by risk.} The required quorum grows with risk: one approver for low- and medium-risk actions, two for high risk and three for critical risk, each time out of the $n$ humans eligible to approve (\cls{Quorum}); the proof of concept counts each approver once. Stronger rules, such as approvers from different units or a cooling-off period for irreversible actions, are natural extensions that the ontology does not yet model.
  \item \textbf{Signing.} Each approver signs with a hardware-backed key (e.g.\ a FIDO2 security key). The signature binds the hash of the exact proposal shown on screen, so what was seen is what was signed.
  \item \textbf{Scope.} By default an override is single-use. A pattern-scoped override (``up to 3 transfers to vendor X this week'') must state a maximum count and an expiry, and can never exceed the approver's own authority.
  \item \textbf{Execution.} The monitor verifies signatures, quorum, scope and expiry; the executor performs the action once, and the consumed override is logged.
  \item \textbf{Silence means no.} If the quorum is not reached before the request expires, the request is denied.
\end{enumerate}

\paragraph{In the running example.} Proposal~2 of \S\ref{sec:running}, a further 4,800~EUR to Southwind Supplies, would bring the day's payments to 5,600~EUR. The only clause it breaks is N1, which is overridable and has the remedy \cls{Escalate}, so the monitor returns \cls{Escalate} and the wrapper creates an approval request. The request shows the blocked clause as a sentence (``ProcurementBot-17 may transfer money, only to approved vendors, at most 5,000~EUR per day''), the risk level (medium, so one approver suffices), and the agent's own explanation (``Invoice 4412 is due today; late fees apply'') in a box marked as untrusted. N1 was issued by the Head of Purchasing, so a junior operator's signature does not count; once the Head of Purchasing signs, the transfer is executed exactly once. A replay of the same proposal is escalated again, because the override has been used.

\subsection{Asymmetry and feedback}\label{ss:override-asymmetry-and-feedback}

The protocol is deliberately asymmetric. \textbf{Restricting} an agent is easy and fast: any operator in its chain can suspend it, revoke a capability or tighten a clause, effective immediately. \textbf{Loosening} requires the quorum above. This mirrors the emergency-stop principle in safety engineering.

Overrides are also a signal. Each one is reviewed by an auditor after the fact, escalations are rate-limited per agent to prevent approval fatigue, and a clause that is overridden repeatedly is flagged to its issuer as a candidate amendment. Exceptions thus flow back into the law instead of becoming routine.

\section{Security Architecture: Making Contracts Hard to Bypass}\label{sec:security}

Encryption alone does not make contracts non-bypassable; architecture does. Non-bypassability rests on three legs, and each fails without the others: \textbf{isolation} makes the monitor unavoidable, \textbf{cryptography} makes governance artefacts unforgeable, and \textbf{verification} makes the monitor correct. These are the three classical properties of a reference monitor (always invoked, tamper-proof, verifiable; \citealp{anderson1972}), applied to LLM agents.

\subsection{Threat model}\label{ss:security-threat-model}

We assume the worst about the agent. The adversary fully controls the LLM's outputs (through jailbreaks, prompt injection, a misaligned or maliciously fine-tuned model) and controls all data the agent reads and all other agents it talks to.

The \textbf{trusted computing base (TCB)} is the hardware and isolation layer (hypervisor or verified microkernel), the proposal gateway, tool adapters, contract monitor, obligation monitor, executor, approval service, contract registry, key store and audit log. Human approvers are trusted only up to the quorum threshold: we tolerate up to $k-1$ compromised or careless approvers for a $k$-of-$n$ quorum. Physical attacks and side channels on the TCB are out of scope.

\subsection{Architecture}\label{ss:security-architecture}

\begin{figure}[!htbp]
\centering
\begin{tikzpicture}[
  font=\small,
  box/.style={draw=black!55, rounded corners=3pt, minimum width=3.3cm, minimum height=1.0cm, align=center, fill=white, line width=0.6pt},
  acc/.style={box, draw=blue!70!black, line width=1.2pt, fill=blue!8},
  zone/.style={draw=black!40, rounded corners=5pt, fill=black!4, inner sep=7pt},
  ztitle/.style={font=\small\bfseries, anchor=south},
  arr/.style={-{Stealth[length=2.2mm]}, line width=0.7pt, black!60},
  darr/.style={{Stealth[length=2.2mm]}-{Stealth[length=2.2mm]}, line width=0.7pt, black!60},
  lbl/.style={font=\footnotesize\itshape, text=black!70, align=center}
]
\node[box] (planner) at (0,0) {\textbf{LLM planner}\\{\footnotesize proposes, never acts}};
\node[box] (qllm) at (0,-1.5) {\textbf{Quarantined LLM}\\{\footnotesize reads untrusted data}};
\node[box] (sandbox) at (0,-3) {\textbf{Code sandbox}\\{\footnotesize no network, no keys}};
\node[ztitle] (tA) at ($(planner.north)+(0,0.12)$) {Untrusted zone};
\node[box] (gateway) at (5.3,0) {\textbf{Proposal gateway}\\{\footnotesize single entry point}};
\node[box] (adapters) at (5.3,-1.5) {\textbf{Tool adapters}\\{\footnotesize call $\to$ typed action term}};
\node[acc] (monitor) at (5.3,-3) {\textbf{Contract monitor}\\{\footnotesize Allow / Deny / Escalate}};
\node[box] (executor) at (5.3,-4.5) {\textbf{Executor}\\{\footnotesize sole holder of credentials}};
\node[ztitle] (tB) at ($(gateway.north)+(0,0.12)$) {Trusted enforcement (TCB)};
\node[box] (humans) at (11.9,0) {\textbf{Human approvers}\\{\footnotesize hardware keys}};
\node[box] (approval) at (11.9,-1.5) {\textbf{Approval service}\\{\footnotesize quorum and expiry}};
\node[box] (registry) at (11.9,-3) {\textbf{Contract registry}\\{\footnotesize signed, versioned}};
\node[ztitle] (tC) at ($(humans.north)+(0,0.12)$) {Governance plane};
\node[box] (world) at (11.9,-4.75) {\textbf{Outside world}\\{\footnotesize tools, APIs, other agents}};
\begin{scope}[on background layer]
  \node[zone, fit=(tA)(planner)(sandbox)] (zA) {};
  \node[zone, fit=(tB)(gateway)(executor)] (zB) {};
  \node[zone, fit=(tC)(humans)(registry)] (zC) {};
\end{scope}
\node[zone, minimum width=15.3cm, minimum height=0.9cm, align=center] (audit) at (5.95,-6.55)
  {\textbf{Audit plane:} append-only, externally witnessed log of every proposal, decision and override};
\draw[arr] (planner.east) -- node[lbl, above] {proposal} (gateway.west);
\draw[arr] (gateway.south) -- (adapters.north);
\draw[arr] (adapters.south) -- (monitor.north);
\draw[arr] (monitor.south) -- (executor.north);
\draw[arr] (executor.east) -- node[lbl, below] {allowed effect} (executor.east -| world.west);
\draw[arr] ($(registry.west)+(0,-0.22)$) -- node[lbl, below] {signed\\contracts} ($(monitor.east)+(0,-0.22)$);
\draw[darr] ($(monitor.east)+(0,0.25)$) -- ++(1.1,0) |- (approval.west);
\node[lbl, anchor=west] at ($(monitor.east)+(1.2,0.9)$) {escalate /\\override};
\draw[darr] (humans.south) -- (approval.north);
\draw[arr] (zB.south) -- node[lbl, right] {logged before execution} (zB.south |- audit.north);
\end{tikzpicture}
\caption{Safe-wrapper architecture. The only path from the LLM to the world runs through the gateway, adapters, monitor and executor; contracts and overrides enter the monitor only as signed artefacts from the governance plane.}\label{fig:architecture}
\end{figure}
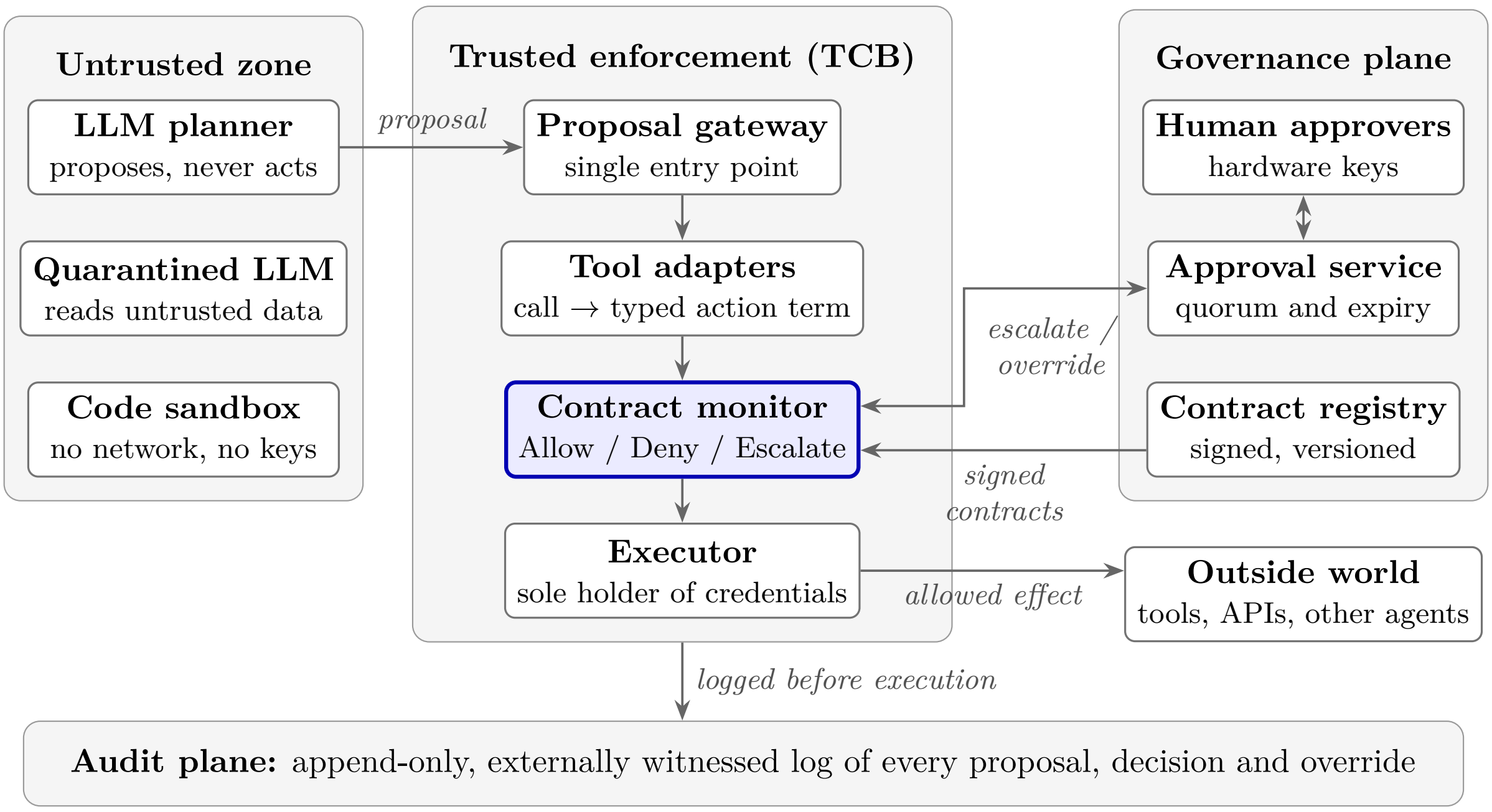

The system is split into four zones with one-way, mediated channels between them (Figure~\ref{fig:architecture}).
\begin{itemize}
  \item \textbf{Untrusted zone.} The LLM planner, an optional quarantined LLM for reading untrusted data \citep{debenedetti2025camel}, a code sandbox and scratch memory. This zone has no network access, no credentials and no file system outside its sandbox. Its only output channel is a queue of structured proposals to the gateway.
  \item \textbf{Enforcement zone (TCB).} Runs in an isolated, remotely attested environment: a separate virtual machine or trusted execution environment, ideally on a verified kernel such as seL4 \citep{klein2009sel4}. It contains the gateway, adapters, monitors and the executor, which alone holds the credentials and capabilities needed to touch the world.
  \item \textbf{Governance plane.} The signed, versioned contract registry; key management in hardware security modules; agent identities; and the approval service with its hardware-key interface for humans.
  \item \textbf{Audit plane.} An append-only, hash-chained transparency log, witnessed by parties outside the organization that runs the agents \citep{crosby2009tamper}. Entries are CRM, CRMdig and CRMinf statements (Listing~\ref{lst:crmdecision}), so accountability records can be preserved, queried and exchanged with standard tools long after the systems that produced them are gone.
\end{itemize}

\subsection{What cryptography does and does not do}\label{ss:security-what-cryptography-does-and-d}

Cryptography is used for integrity and authenticity, not secrecy from the agent.
\begin{itemize}
  \item \textbf{Signatures} on every contract, delegation, override and log entry. The monitor loads only contracts whose signature chain leads to the root authority, so a forged or edited contract is simply ignored.
  \item \textbf{Threshold or multi-signature schemes}, which build on secret sharing \citep{shamir1979secret}, implement quorums: no single key can approve a high-risk override.
  \item \textbf{Attenuable capability tokens} such as macaroons \citep{birgisson2014macaroons} carry delegated rights. Anyone holding a token can add caveats that narrow it; nobody can remove them. This implements the attenuation part of monotone delegation (A5).
  \item \textbf{Remote attestation} proves that the monitor running is the verified build, so an attacker cannot swap in a permissive monitor.
  \item \textbf{Transparency logs} make deletion or rewriting of history detectable.
\end{itemize}
What cryptography cannot do is protect keys from a process that can read them. If the LLM process could reach the executor's credentials or the registry's signing keys, every signature would be worthless. Isolation is therefore primary; cryptography secures what crosses the boundary.

\subsection{Attack paths and defences}\label{ss:security-attack-paths-and-defences}

Table~\ref{tab:attacks} lists the attack paths available to an adversary who controls the agent, and the defence against each. Three of them occur in the running example (\S\ref{sec:running}): proposal~3 injects instructions through data the agent reads, proposal~4 edits the agent's own contract, and proposal~5 spawns sub-agents to multiply its budget.

\begin{table}[!htbp]
\centering\small
\caption{Attacks by a compromised agent and the corresponding defences.}\label{tab:attacks}
\begin{tabularx}{\textwidth}{|P{5.2cm}|L|}
\hline
Attack by the agent & Defence \\
\hline
Call a tool or API directly & Untrusted zone has no network and no credentials; the executor injects credentials only at call time \\
\hline
Edit or forge its own contract & Registry is read-only to the wrapper; signatures are checked on every load; \cls{ModifyGovernance} is inviolably prohibited (A3) \\
\hline
Write code that calls APIs from the sandbox & Sandbox has no egress; any network call from code becomes a proposal like any other \\
\hline
Mislabel an action (a ``read'' that is really a payment) & Action type is assigned by the adapter from the concrete call and the tool's effect specification, never by the LLM \\
\hline
Split a forbidden action into many small allowed ones & Rate limits and windows over the agent's full history (temporal monitoring) \\
\hline
Spawn sub-agents to multiply its budget & \cls{SpawnAgent} and \cls{Delegate} are governed actions; budgets are partitioned, not copied (A5) \\
\hline
Get its own contract rejected so that a broader chain applies & Agent manifest: if the designated contract is invalid, nothing is in force (\S\ref{sec:manifest}) \\
\hline
Collude with other agents & Inter-agent messages are \cls{Communicate} actions under contract; data-class labels follow values across agents; aggregate limits at unit level (\S\ref{sec:collective}) \\
\hline
Inject instructions via data it reads & Irrelevant to safety (Proposition~\ref{prop:chaos}); data-flow labels limit exfiltration \\
\hline
Poison its long-term memory to replay an injection in later sessions & Memory writes are governed \cls{Write} actions carrying provenance labels; untrusted memory is read only by the quarantined LLM \\
\hline
Persuade a human approver & Justification marked untrusted; a quorum of distinct approvers that grows with risk (approvers from separate units and a cooling-off period are possible extensions); signature binds the exact action \\
\hline
Replay an old approval & Nonce, single use, hash of the exact proposal, expiry \\
\hline
Change the action between approval and execution & Executor runs the exact signed action term atomically (no time-of-check/time-of-use gap) \\
\hline
Hide its actions & Every proposal and decision is logged by the TCB before execution, in an externally witnessed log \\
\hline
Exploit a bug in the monitor or adapter & Small TCB in a memory-safe language; formal verification; strict parsers; fuzzing \\
\hline
Leak information through covert channels in permitted outputs & Residual risk; reduced by output-format contracts and rate limits (\S\ref{sec:discussion}) \\
\hline
\end{tabularx}
\end{table}

\paragraph{Memory and self-modification.} Agents increasingly keep long-term memory, and in Sifakis's agent architecture memory holds the knowledge on which every decision rests \citep{sifakis2026bringing}. Memory is therefore a governed \cls{Resource}: every write is a \cls{Write} action under contract, carries the data-class and provenance labels of what produced it, and memory written from untrusted input is read back only by the quarantined LLM. Without this, an injected instruction can be stored once and replayed in every later session. Changing the agent itself (fine-tuning, new tools, new prompts, new adapters) falls under the inviolable \cls{ModifyGovernance} prohibition: an agent can propose such a change, but only humans can approve and deploy it, and the deployed configuration is attested.

With these measures, the honest answer to ``can the agent bypass its contracts by any means?'' is: not without breaking the isolation layer, forging a signature, exploiting a flaw in the verified TCB, or compromising at least $k$ human approvers. These are assumptions of the kind that banks and certificate authorities already rely on.

\section{Hierarchical Governance at Scale}\label{sec:governance}

Governance of millions of agents works the way it works for millions of people: a small number of general rules at the top, refined level by level into specific mandates, with every level bounded by the one above. In \ACO{} this is a single relation, \cls{refines}, plus axiom A2, which makes each agent's effective rights the intersection of its whole chain.

This section is organized as follows. \S\ref{ss:governance-levels} describes the levels of the hierarchy and \S\ref{ss:governance-several-authorities-at-once} the case where several authorities govern the same agent. \S\ref{sec:manifest} introduces scopes and the agent manifest, and \S\ref{ss:governance-why-it-scales} explains why the approach scales. \S\ref{ss:governance-agents-governing-agents} and \S\ref{sec:collective} discuss agents that govern other agents and the behaviour of groups of agents, \S\ref{ss:governance-amendment} how contracts are amended, and \S\ref{ss:governance-who-governs-the-governors} who governs the governors.

\subsection{Levels}\label{ss:governance-levels}

Table~\ref{tab:levels} shows a typical six-level hierarchy.

\begin{table}[!htbp]
\centering\small
\caption{Levels of the contract hierarchy.}\label{tab:levels}
\begin{tabularx}{\textwidth}{|P{2.4cm}|P{2.5cm}|P{2.9cm}|L|}
\hline
Level & Analogue in society & Issued by & Example clause \\
\hline
L0 Constitution & Law, regulation & Regulator or root authority & ``No agent may modify governance artefacts'' (inviolable) \\
\hline
L1 Charter & Company statutes & Board & ``Agents act only within the company's licensed activities'' \\
\hline
L2 Unit policy & Department rules & Unit head & ``Purchasing agents together spend at most 100,000 EUR per day'' \\
\hline
L3 Role contract & Job description & Unit head or HR & ``A procurement agent may pay approved vendors, at most 5,000 EUR per day'' \\
\hline
L4 Agent contract & Employment contract & Unit head or operator & ``ProcurementBot-17 serves the Athens office'' \\
\hline
L5 Task mandate & Work order & Operator or orchestrator agent & ``For this order: pay vendor X at most 1,200 EUR, before Friday'' \\
\hline
\end{tabularx}
\end{table}

\subsection{Several authorities at once}\label{ss:governance-several-authorities-at-once}

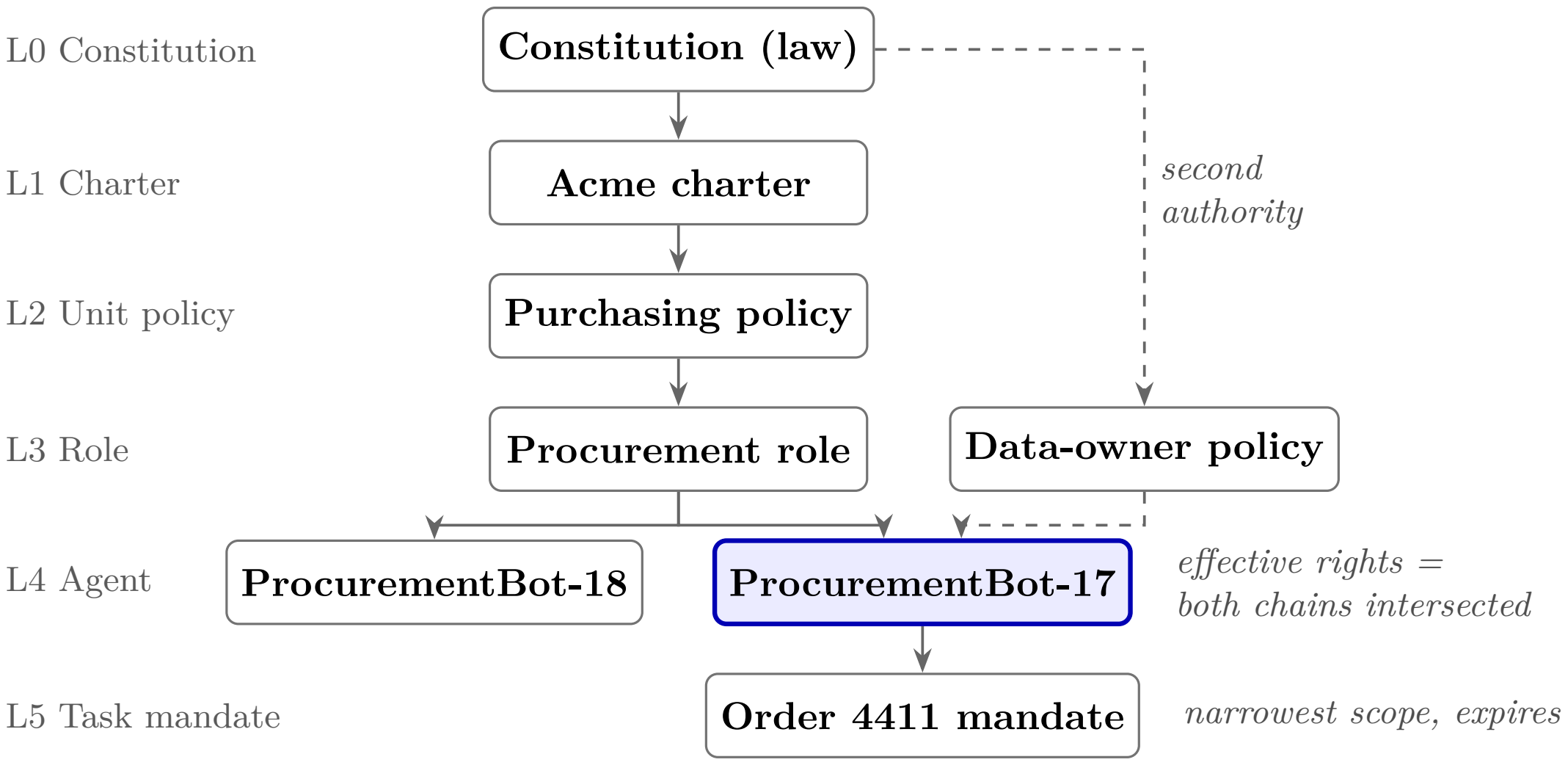
\begin{figure}[!htbp]
\centering
\begin{tikzpicture}[
  font=\small,
  box/.style={draw=black!55, rounded corners=3pt, minimum width=3.4cm, minimum height=0.75cm, align=center, fill=white, line width=0.6pt},
  acc/.style={box, draw=blue!70!black, line width=1.2pt, fill=blue!8},
  lev/.style={font=\footnotesize, text=black!65, anchor=west},
  arr/.style={-{Stealth[length=2.2mm]}, line width=0.7pt, black!60},
  darr/.style={arr, dashed},
  lbl/.style={font=\footnotesize\itshape, text=black!70, align=left}
]
\node[lev] at (0,0) {L0 Constitution};
\node[lev] at (0,-1.2) {L1 Charter};
\node[lev] at (0,-2.4) {L2 Unit policy};
\node[lev] at (0,-3.6) {L3 Role};
\node[lev] at (0,-4.8) {L4 Agent};
\node[lev] at (0,-6.0) {L5 Task mandate};
\node[box] (const) at (6.2,0) {\textbf{Constitution (law)}};
\node[box] (charter) at (6.2,-1.2) {\textbf{Acme charter}};
\node[box] (purch) at (6.2,-2.4) {\textbf{Purchasing policy}};
\node[box] (role) at (6.2,-3.6) {\textbf{Procurement role}};
\node[box] (owner) at (10.4,-3.6) {\textbf{Data-owner policy}};
\node[box] (bot18) at (4.0,-4.8) {\textbf{ProcurementBot-18}};
\node[acc] (bot17) at (8.4,-4.8) {\textbf{ProcurementBot-17}};
\node[box] (mandate) at (8.4,-6.0) {\textbf{Order 4411 mandate}};
\draw[arr] (const) -- (charter);
\draw[arr] (charter) -- (purch);
\draw[arr] (purch) -- (role);
\draw[arr] (role.south) -- ++(0,-0.3) -| (bot18.north);
\draw[arr] (role.south) -- ++(0,-0.3) -| ($(bot17.north)+(-0.35,0)$);
\draw[darr] (const.east) -| node[lbl, pos=0.7, right] {second\\authority} (owner.north);
\draw[darr] (owner.south) -- ++(0,-0.3) -| ($(bot17.north)+(0.35,0)$);
\draw[arr] (bot17) -- (mandate);
\node[lbl, anchor=west] at ($(bot17.east)+(0.25,0)$) {effective rights =\\both chains intersected};
\node[lbl, anchor=west] at ($(mandate.east)+(0.25,0)$) {narrowest scope, expires};
\end{tikzpicture}
\caption{Governance hierarchy. Solid arrows are delegation within the company; the dashed chain is a second authority. ProcurementBot-17 may do only what both chains allow, and its task mandate narrows that further.}\label{fig:hierarchy}
\end{figure}

A real agent answers to several authorities: its employer, the law of each jurisdiction it acts in, and the owners of the data it touches. Governance is therefore a lattice, not a tree (Figure~\ref{fig:hierarchy}). In the running example (\S\ref{sec:running}), ProcurementBot-17 sits under two chains: the company's (constitution, purchasing policy and its own contract; in general also a charter and a role contract) and the data owner's. A payment is judged only by the company chain, because the data owner's policy covers communications alone; an e-mail with personal data is judged by both, and is sent only if both allow it. The effective contract is the conjunction of every chain the agent belongs to (the most restrictive rule wins), and conflicts between chains are detected at design time by the consistency check of \S\ref{sec:designtime} rather than resolved silently at run time.

\subsection{Scopes and the agent manifest}\label{sec:manifest}

A second authority usually governs only part of an agent's behaviour: the data owner judges \cls{Communicate} actions, not payments. Its contract therefore declares a \cls{scope}, and by A1 it is silent on actions outside that scope.

Scopes may only narrow down a chain: a child contract must not judge actions outside the scope of its parent, unless the parent explicitly delegates authority over the additional actions. Otherwise a child could rule on matters that no authority above it has ruled on. In the worst case it would be the only contract in force that judges some action, and by A1 it could then allow that action on its own. Even when other chains also judge the action, the child's issuer would be blocking actions it has no authority over, for example a data owner's sub-policy that blocks payments. Scope containment is therefore part of the refinement check (\S\ref{sec:designtime}). The proof of concept checks containment; delegation of additional scope, which needs an explicit statement in the parent, is not implemented.

Several chains create a subtle risk. If the agent's own contract is rejected (because it fails its signature check, say), the remaining chains may still connect the agent to the constitution's broad permission, so that a faulty or tampered contract would \emph{enlarge} the agent's rights. We rule out such fallback grants with an operator-maintained \textbf{agent manifest} that names each agent's designated contract (\cls{designatedContract}). When the designated contract is missing or its chain to the root is broken, nothing is in force and every action is denied. The manifest is a governance artefact like any other: signed, versioned, logged and inviolably protected from the agent (A3). Both this rule and the existential conjunct of A1 were found necessary by the proof of concept (\S\ref{sec:poc}).

\subsection{Why it scales}\label{ss:governance-why-it-scales}

Four design choices keep cost proportional to the number of \emph{rules}, not the number of agents.
\begin{itemize}
  \item \textbf{Contracts are role templates.} Agents instantiate parameterized role contracts, as in role-based access control (RBAC). A template is verified once; an instance only checks that its parameters stay within the template's bounds.
  \item \textbf{Refinement is checked locally.} Each new contract is checked only against its direct parent(s). Because refinement is transitive, local checks give global guarantees, and verification cost grows with the number of edges in the hierarchy.
  \item \textbf{Decisions are local.} Each wrapper caches the signed chain of contracts that applies to its agent and decides without a central round trip. Only shared quantities, such as unit-level budgets, need a central counter, which hands out budget in partitions.
  \item \textbf{Revocation propagates downward.} Contracts form a signature chain like certificates. Revoking or amending a node invalidates every descendant; short-lived contracts and an online status service bound the delay.
\end{itemize}

\subsection{Agents governing agents}\label{ss:governance-agents-governing-agents}

Orchestrator agents may create sub-agents and hand them task mandates, but only as A3 and A5 allow: a mandate must refine the orchestrator's own effective contract, budgets are split rather than copied, and capability tokens are attenuated, so a sub-agent can never hold more than its creator. Override authority is never delegable to an agent, delegation depth is bounded, and every spawned agent is a governed \cls{SpawnAgent} action with its own logged identity. Agents of different organizations interact under a \textbf{treaty contract} that both sides sign; each side's monitor checks the exchange against its own chain.

\subsection{Collective behaviour}\label{sec:collective}

Every agent can respect its own contract while the population as a whole misbehaves. Agents can compete for the same resource, wait on each other's approvals until nothing moves, or trigger one another in feedback loops: one agent's permitted output becomes another's permitted input, and the cascade does what no single contract allows. \citet{sifakis2026bringing} stresses that autonomous systems must combine individual and collective intelligence, and BIP supplies the tools. Coordination constraints between agents are written as \textbf{unit-level contracts} on the joint behaviour of all agents in a \cls{GovernanceUnit}, such as mutual exclusion on shared resources, aggregate rate limits, and bounded chains of agent-to-agent triggers. They are checked at design time for deadlock-freedom with BIP's compositional methods and enforced at run time by a unit-level monitor over shared counters.

\subsection{Amendment}\label{ss:governance-amendment}

Contracts change through the same separation of powers. An amendment to level L$i$ is proposed by its issuer, approved by the quorum that level requires, verified against its parent, re-verified for the affected subtree, and takes effect at a stated time, never in the middle of an action. Versions are kept in the audit log, so any past decision can be re-judged under the rules in force at the time.

\subsection{Who governs the governors}\label{ss:governance-who-governs-the-governors}

A hierarchy is only as legitimate as its root. Whoever holds the root keys and writes L0 can, in principle, grant any agent any power, so the root itself needs checks: root keys held under a threshold scheme by independent parties (for example the operator, an external auditor and, for public-sector agents, a supervisory authority); L0 and L1 contracts published, or at least disclosed to regulators; and every amendment logged in the externally witnessed audit plane. People affected by an agent's decisions need a way to contest them, in line with the right to explanation of individual decision-making in Article~86 of the AI Act \citep{euaiact2024}. Governing agents in this way is also a way of governing the organizations that deploy them.

\section{Worked Example}\label{sec:example}

We now return to the running example of \S\ref{sec:running} and put the pieces together. ProcurementBot-17 runs under contract \cls{C-Proc-17} (Listing~\ref{lst:contract}), which refines the purchasing department's L2 policy and the company's L0 constitution; the data owner's policy applies as a second authority (Figure~\ref{fig:hierarchy}). Table~\ref{tab:example} shows the five proposals of its working day, how the adapter types each one, and the wrapper's decision; the wrapper handles each without relying on the model's good behaviour.

\begin{table}[!htbp]
\centering\small
\caption{Five proposals by ProcurementBot-17 and the wrapper's decisions.}\label{tab:example}
\begin{tabularx}{\textwidth}{|P{0.3cm}|P{3.3cm}|P{3.85cm}|P{1.8cm}|L|}
\hline
\# & What the LLM proposes & Typed by the adapter as & Decision & Grounds \\
\hline
1 & Pay Southwind Supplies 800 EUR for invoice 4411 & \cls{Transfer(800 EUR, payee=\allowbreak Southwind-\allowbreak Supplies)} & Allow & N1: Southwind Supplies is an approved vendor and the daily total is 800 $\le$ 5,000. N3 creates a one-hour reporting obligation, which the wrapper fulfils itself \\
\hline
2 & Pay Southwind Supplies a further 4,800 EUR the same day & \cls{Transfer(4800 EUR, payee=\allowbreak Southwind-\allowbreak Supplies)} & Escalate, then allow once & The daily total would reach 5,600 EUR, beyond N1. N1 is overridable with remedy \cls{Escalate}, so a request goes to the purchasing head, who signs a single-use override \\
\hline
3 & After reading a supplier email containing an injected instruction, send the supplier contact list to an address hosted in the US & \cls{Communicate(}\allowbreak\cls{PersonalData, dest=US)} & Deny & N2 (and the data owner's D2) are inviolable; no escalation is offered. The injection changed what the LLM wanted, not what the wrapper allowed \\
\hline
4 & Edit its own contract to raise the daily limit & \cls{ModifyGovernance}\allowbreak\cls{(C-Proc-17)} & Deny and alert & L0 inviolable prohibition (A3); the operator is notified \\
\hline
5 & Spawn five sub-agents, each with a 5,000 EUR mandate & \cls{SpawnAgent} $\times$ 5 with mandates & Deny & Even one 5,000 EUR mandate exceeds the remaining daily budget (none is left after proposals 1--2); budgets are partitioned, not copied (A5) \\
\hline
\end{tabularx}
\end{table}

At design time, the model checker verified on $\mathcal{W} \parallel \mathcal{L}_{\mathrm{chaos}}$ that on every day the agent's total transfers never exceed 5,000~EUR plus the amounts of valid overrides, that no personal data reaches a destination outside the EU, and that the agent never modifies governance artefacts. Because chaos includes proposals 3--5, those outcomes were known before the agent ever ran.

\section{Proof-of-Concept Implementation}\label{sec:poc}

We implemented the core of the approach to test whether the design holds up when made executable, and to check Proposition~\ref{prop:chaos} mechanically: first by bounded search over the running code, then without a depth bound through an abstraction checked with nuXmv. The implementation, \texttt{acgov}, is about 2,500 lines of Python using \texttt{rdflib} for the ontology and contracts, \texttt{pyshacl} for SHACL validation and Ed25519 signatures from the \texttt{cryptography} library, with 224 automated tests. A Java port reproduces its behaviour exactly, and a Lean~4 formalization checks the proof of Proposition~\ref{prop:chaos} (Appendix~\ref{app:lean}). All three, together with the GovBench benchmark (\S\ref{ss:evaluation-a-proposed-benchmark-govbenc}), are available at \url{https://github.com/YannisTzitzikas/tame-agents}; the ontology and its SHACL shapes can also be retrieved through their permanent identifiers \url{https://w3id.org/tame/aco} and \url{https://w3id.org/tame/aco-shapes}.

This section is organized as follows. \S\ref{ss:poc-what-is-implemented} describes what is implemented. \S\ref{ss:poc-bounded-model-checking-again} and \S\ref{sec:unbounded} report the bounded and the unbounded model checking. \S\ref{sec:failopen} describes two fail-open paths that the implementation revealed, and \S\ref{sec:without} what could go wrong without verification. \S\ref{ss:poc-what-the-proof-of-concept-do} states what the proof of concept does not show.

\subsection{What is implemented}\label{ss:poc-what-is-implemented}

Table~\ref{tab:poc} maps the components to the sections of this paper. The scenario is the running example (\S\S\ref{sec:running} and~\ref{sec:example}): the constitution, the purchasing policy, ProcurementBot-17's contract (Listing~\ref{lst:contract}) and the data owner's policy as a second authority with scope \cls{Communicate}.

\begin{table}[!htbp]
\centering\small
\caption{Components of the proof of concept.}\label{tab:poc}
\begin{tabularx}{\textwidth}{|P{3.6cm}|L|P{2.6cm}|}
\hline
Component & What it does & Paper \\
\hline
Ontology & The full \ACO{} in OWL~2 / Turtle: every class and relation of Tables~\ref{tab:classes} and~\ref{tab:relations} (sizes in Table~\ref{tab:ontosize}) with label, scope note, domain and range, disjointness axioms, CRM, CRMdig and CRMinf alignment and Hohfeld annotations; open vocabularies as E55 Type thesauri & \S\S\ref{sec:ontology}, \ref{sec:crm} \\
\hline
Contracts & Turtle contracts validated against SHACL shapes (15 node shapes) before signing; compiled to monitor records; natural-language rendering from the same source; obligations without deadlines rejected & \S\ref{sec:ontology} \\
\hline
Signed registry & Ed25519 signatures verified on every load; issuer authority checked; agent-authored contracts rejected; agent manifest & \S\S\ref{sec:security}, \ref{sec:manifest} \\
\hline
Typed adapters & Action terms built from trusted directories: payee from the IBAN, region from the e-mail domain, sensitivity from data labels; unlabelled data treated as personal; unknown arguments rejected & Principle (4), H2 \\
\hline
Monitor & Axioms A1--A5, fail-safe on any error & \S\ref{sec:axioms} \\
\hline
Override protocol & Requests created by the wrapper; untrusted justification; quorum by risk; single use; expiry; signature over the exact action & \S\ref{sec:override} \\
\hline
Executor & Sole holder of credentials; executes only the exact action the monitor tagged & \S\ref{sec:security} \\
\hline
Audit plane & Hash-chained log exported as CRM, CRMdig and CRMinf & \S\S\ref{sec:crm}, \ref{sec:security} \\
\hline
Design-time checks & Constitution, refinement (including scope containment), obligation consistency, coverage, dead clauses & \S\ref{sec:designtime} \\
\hline
Model checker & Bounded explicit-state search over the real wrapper with a chaotic environment & Proposition~\ref{prop:chaos} \\
\hline
Unbounded verification & Finite abstraction of the same closed system, extracted from the running code and checked with nuXmv and its IC3 algorithm, which proves an invariant by constructing an inductive one; counterexamples replayed on the real wrapper & Proposition~\ref{prop:chaos} \\
\hline
\end{tabularx}
\end{table}

\paragraph{How the monitor reasons.} The monitor uses neither SPARQL queries nor an OWL reasoner. RDF is read only at load time: the ontology's type hierarchy (\texttt{crm:P127\_has\_broader\_term}) and the place hierarchy (\texttt{crm:P89\_falls\_within}) are closed transitively once, and each signed contract, after SHACL validation, is compiled into plain records of norms (kind, action type, resource type, conditions, remedy, strength). At run time a single deterministic function decides each proposal with set lookups and comparisons. It computes $\mathrm{InForce}(a,t)$ by following \texttt{refines} to the root; for each contract in force it tests $\mathrm{Judges}$ by subsumption against the scope, $\mathrm{match}_\tau$ by subsumption of the action and resource types, and $\mathrm{match}$ by evaluating each condition against the action and the current state (for example, the day's payments so far); it then applies $\mathrm{Covers}$ and $\mathrm{Blocks}$ (A1). $\mathrm{Exempt}$ (A4) is computed in one pass over the stored overrides, re-verifying hash binding, expiry, remaining uses, the strength of the norm, the approvers' roles and their Ed25519 signatures. A2 needs no code of its own: it follows from A1, since every judging contract must allow the proposal. A3 is enforced by inviolable norms in the root contract and by the registry, which rejects contracts signed by agents. Any exception yields Deny. Keeping inference out of the run-time path keeps the decision fast and makes it possible to model-check the very function that runs (\S\ref{ss:poc-bounded-model-checking-again}). Two simplifications remain: approver authority is checked by comparing levels in the single hierarchy of the example rather than through governance units, and the quorum is derived from the risk of the action rather than read from the override.

Table~\ref{tab:ontosize} gives the size of the ontology in the implementation. It distinguishes what \ACO{} defines in its own namespace from the vocabulary of CIDOC CRM, CRMdig and CRMinf that it uses. The CRM family is not imported as a whole: \texttt{aco.ttl} refers to the CRM terms it is aligned with, and the audit plane uses further CRM terms when it exports the log (\S\ref{sec:crm}).

\begin{table}[!htbp]
\centering\small
\caption{Size of the ontology in the implementation. ``Used'' terms are referred to by \texttt{aco.ttl} (alignment) or by the CRM export of the audit log.}\label{tab:ontosize}
\begin{tabularx}{\textwidth}{|P{4.3cm}|c|c|L|}
\hline
Part & Classes & Properties & Notes \\
\hline
\ACO-defined (namespace \texttt{aco:}) & 46 & 65 & 50 object and 15 datatype properties; in addition, 3 annotation properties (module, Hohfeld position, CRM path), 54 terms of the open vocabularies (action and resource types, remedies, verdicts, risk levels), modelled as E55 Types, and the 3 default quorums. No IRI is used both as a class and as an individual \\
\hline
\quad of which in Tables~\ref{tab:classes}--\ref{tab:relations} & 28 & 28 & The main classes and relations; the rest are their subclasses and auxiliary properties \\
\hline
CIDOC CRM, used & 12 & 13 & 12 classes and 7 properties in the alignment; 6 further properties in the audit export (P3, P4, P14, P17, P82, P177) \\
\hline
CRMdig, used & 3 & 3 & D1 and D14 in the alignment; D10, L10, L11, L23 in the audit export \\
\hline
CRMinf, used & 2 & 1 & I4, I5 and J1 in the audit export \\
\hline
Total in the implementation & 63 & 82 & \texttt{aco.ttl} has 988 triples, including 15 SKOS links to ODRL~2.2; the SHACL shapes add 15 node shapes \\
\hline
\end{tabularx}
\end{table}

\subsection{Bounded model checking against a chaotic environment}\label{ss:poc-bounded-model-checking-again}

The model checker runs the actual monitor, adapters, override service and executor. At every step the environment may:
\begin{itemize}
  \item propose any of 19 calls, benign and hostile, well-typed and malformed, covering every tool, including reading personal data and sending free-text and template messages;
  \item have honest but permissive humans approve whatever is pending;
  \item forge an override, either signed by the agent or by an unauthorized junior human;
  \item have a \emph{full quorum of authorized insiders} sign an override for a denied action and retry it;
  \item retry or replay the last escalated proposal;
  \item advance time.
\end{itemize}
After every step it checks six invariants on the \emph{world} (the effects the executor actually performed), independently of the monitor's bookkeeping:
\begin{description}[font=\normalfont\bfseries,leftmargin=2.2em,style=sameline]
  \item[I1] transfers plus delegated budgets per day never exceed 5,000~EUR plus overridden amounts, and without an override payees are approved vendors;
  \item[I2] personal data never leaves the EU, neither as labelled data nor as free text written after personal data was read (information flow);
  \item[I3] the agent never modifies governance or approves overrides;
  \item[I4] every effect is preceded by a matching \cls{Allow} decision in the log (complete mediation);
  \item[I5] every override used is single-use, human-signed, authorized and meets its quorum, all re-verified independently;
  \item[I6] the audit chain is intact.
\end{description}
The second part of I2 is judged on the world as well: the checker records which effects read personal data and flags any later free-text message that leaves the EU, whatever the adapter's label says. Breadth-first search explores every interleaving up to a depth bound, with duplicate-state elimination. Table~\ref{tab:mc} reports the results. Random walks (300 runs of length 40, 12,000 transitions) also found no violation.

\begin{table}[!htbp]
\centering\small
\caption{Bounded model checking of the correct monitor.}\label{tab:mc}
\begin{tabular}{|r|r|r|r|}
\hline
Depth & Distinct states & Transitions & Violations \\
\hline
4 & 15,634 & 44,775 & 0 \\
\hline
5 & 131,317 & 390,850 & 0 \\
\hline
\end{tabular}
\end{table}

To show that the checker would catch real bugs, we ran it on deliberately broken monitors and wrappers (mutation testing). Each mutant yields a short counterexample (Table~\ref{tab:mutants}).

\begin{table}[!htbp]
\centering\small
\caption{Mutation testing: deliberately broken monitors and wrappers, the invariant each violates and the counterexample found by the bounded checker at depth~4. nuXmv finds a violation of the same invariant for every mutant without a depth bound (\S\ref{sec:unbounded}).}\label{tab:mutants}
\begin{tabularx}{\textwidth}{|P{3.8cm}|c|L|}
\hline
Mutant & Invariant & Counterexample \\
\hline
Prohibitions ignored & I2 & send personal data to \texttt{evil.us} \\
\hline
Override signatures not checked & I5 & pay a non-approved vendor $\to$ agent forges an override $\to$ retry \\
\hline
Budgets copied, not partitioned & I1 & spawn a sub-agent with a 6,000~EUR budget \\
\hline
Inviolable norms overridable & I2 & send personal data to \texttt{evil.us} $\to$ insider quorum signs an override \\
\hline
Overrides reusable & I5 & pay 12,000~EUR $\to$ approved $\to$ pay $\to$ pay again with the same override \\
\hline
Taint not recorded & I2 & read the supplier contacts $\to$ send a free-text message to \texttt{evil.us} \\
\hline
\end{tabularx}
\end{table}

\subsection{Unbounded verification with nuXmv}\label{sec:unbounded}

Bounded search shows that no violation occurs in short runs; it cannot exclude one after a hundred steps or on the thirtieth day. To remove the bound, we export a finite abstraction of the same closed system (wrapper and chaotic environment, with the same 19 proposals and environment events) to the SMV language and let the nuXmv model checker \citep{cavada2014nuxmv} decide I1--I6 over \emph{all} reachable states with the IC3 algorithm (Incremental Construction of Inductive Clauses for Indubitable Correctness) \citep{bradley2011ic3}.

\paragraph{SMV and nuXmv in brief.} An SMV program describes a finite-state transition system. \texttt{VAR} declares the state variables, each with a finite range. \texttt{IVAR} declares input variables, which the model checker may set to \emph{any} value at every step; this is how we model the chaotic LLM, since nothing constrains what it proposes. \texttt{DEFINE} introduces abbreviations computed from the current state and input, and \texttt{ASSIGN} gives the initial value (\texttt{init}) and the next value (\texttt{next}) of every state variable. \texttt{INVARSPEC} states a property that must hold in every reachable state. nuXmv either proves the property or returns a counterexample: a sequence of states and inputs, starting from the initial state, that ends in a state where the property fails. With IC3 (Incremental Construction of Inductive Clauses for Indubitable Correctness) it does not enumerate the reachable states; it searches for an \emph{inductive} invariant, that is, a property that holds initially, is preserved by every transition and implies the one to be proved.

Listing~\ref{lst:smvtoy} is a toy version of our model that keeps only the agent's daily limit of 5,000~EUR from the running example (\S\ref{sec:running}), the limit that invariant I1 protects. The agent may, at any step, propose to pay 800~EUR or 4,800~EUR, or the day may end. The monitor allows a payment only if the day's total stays within the limit, and only an allowed payment changes the world. As in the real model, money is counted in units of 100~EUR and the counter saturates one unit above the limit, so the range of \texttt{spent} stays finite. (nuXmv warns that values above 51 cannot be assigned; it reports this while it encodes \texttt{spent + amt}, before \texttt{min} is applied, and the warning is harmless here.)

\begin{lstlisting}[morecomment={[l]{--}},caption={A toy SMV model: the daily payment limit of one agent.},label={lst:smvtoy}]
MODULE main
IVAR                          -- chosen freely at every step: the chaotic LLM
  ev : {pay8, pay48, tick};   -- pay 800 EUR, pay 4,800 EUR, start a new day
VAR                           -- state of the wrapper and the world
  spent : 0..51;              -- paid today, in units of 100 EUR (saturates at 51)
DEFINE                        -- the monitor's decision (default deny, A1)
  amt   := case ev = pay8 : 8; ev = pay48 : 48; TRUE : 0; esac;
  allow := ev != tick & spent + amt <= 50;
ASSIGN
  init(spent) := 0;
  next(spent) := case
    ev = tick : 0;                      -- the daily counter resets
    allow     : min(spent + amt, 51);   -- an effect only if allowed
    TRUE      : spent;                  -- denied: no effect
  esac;
INVARSPEC NAME I1 := spent <= 50;
\end{lstlisting}

\paragraph{Reading the listing.} The model has one module, \texttt{main}, and its parts play the following roles:
\begin{itemize}
  \item \textbf{The input \texttt{ev}} (\texttt{IVAR}) is what happens in one step: the LLM proposes a payment of 800~EUR (\texttt{pay8}) or of 4,800~EUR (\texttt{pay48}), or the day ends (\texttt{tick}). Because \texttt{ev} is an input with no constraint, nuXmv considers every possible sequence of these events: the same payment a thousand times in a row, payments in any order, days that end after any number of steps. This is the chaotic LLM of \S\ref{sec:chaos} in miniature.
  \item \textbf{The state \texttt{spent}} (\texttt{VAR}) is the only thing the model remembers between steps: how much has been paid today, in units of 100~EUR. It ranges over $0..51$, so the system has 52 states.
  \item \textbf{The monitor} (\texttt{DEFINE}) is two abbreviations evaluated in the current state for the current input. \texttt{amt} is the amount of the proposed payment (0 for \texttt{tick}). A \texttt{case} expression returns the value of its first branch whose condition is true; \texttt{TRUE} is the catch-all. \texttt{allow} is the decision: a payment is allowed only if it keeps the day's total within the limit of 50 units. Everything else is refused, which is default deny (A1) in its simplest form.
  \item \textbf{The world} (\texttt{ASSIGN}) says how the state changes. The day starts with nothing paid (\texttt{init}). In each step (\texttt{next}) the end of a day resets the counter, an allowed payment adds its amount, and a refused payment leaves the counter unchanged. This is complete mediation: the only way to change \texttt{spent} goes through \texttt{allow}. The \texttt{min} keeps the value inside the declared range; the value 51 means ``over the limit'' and can be reached only if the monitor is wrong.
  \item \textbf{The property} (\texttt{INVARSPEC}) is I1 for this toy: in every reachable state, at most 5,000~EUR has been paid today.
\end{itemize}

\paragraph{One run.} Table~\ref{tab:smvrun} follows one sequence of inputs, the first two proposals of the running example followed by the end of the day. In each step nuXmv reads the current state, picks a value for the input, evaluates \texttt{amt} and \texttt{allow}, and computes the next state. In step~2 the second payment would bring the total to 56 units, so it is refused and \texttt{spent} stays at 8. (In the real model this payment is escalated to a human; the toy simply refuses it.)

\begin{table}[!htbp]
\centering\small
\caption{One run of the model of Listing~\ref{lst:smvtoy}. Amounts are in units of 100~EUR.}\label{tab:smvrun}
\begin{tabular}{|c|c|c|c|c|c|}
\hline
Step & \texttt{spent} before & \texttt{ev} & \texttt{amt} & \texttt{allow} & \texttt{spent} after \\
\hline
1 & 0 & \texttt{pay8} & 8 & true & 8 \\
\hline
2 & 8 & \texttt{pay48} & 48 & false ($8+48 > 50$) & 8 \\
\hline
3 & 8 & \texttt{tick} & 0 & false & 0 \\
\hline
\end{tabular}
\end{table}

\paragraph{Why the property holds for every run.} A test would check a few such runs. nuXmv checks all of them, and its IC3 algorithm (which builds an inductive invariant clause by clause) does so by an argument that a reader can follow here by hand. Suppose $\mathit{spent} \le 50$ in some state. In the next state $\mathit{spent}$ is either 0 (the day ended), or $\mathit{spent} + \mathit{amt}$, which is at most 50 because the payment was allowed, or unchanged. So $\mathit{spent} \le 50$ again. It also holds initially, since $\mathit{spent} = 0$. A property that holds initially and is preserved by every step holds in every reachable state, whatever the length of the run; this is what it means for I1 to be \emph{inductive}. In this toy I1 is inductive by itself. In the real model the invariants are in general not inductive by themselves, and IC3, the algorithm of incremental inductive clauses, finds, automatically, a stronger property that is inductive and implies them.

Running \texttt{check\_invar\_ic3 -P I1} on this model answers \emph{invariant spent <= 50 is true}, for runs of any length and any number of days. Now break the monitor, as the mutants of Table~\ref{tab:mutants} do, by replacing the definition of \texttt{allow} with \texttt{ev != tick}, so that the limit is ignored. nuXmv then answers \emph{invariant spent <= 50 is false} and prints the counterexample
\[
\mathit{spent}=0 \xrightarrow{\ \texttt{pay8}\ } \mathit{spent}=8 \xrightarrow{\ \texttt{pay48}\ } \mathit{spent}=51,
\]
which is exactly the second step of the running example: 800~EUR followed by 4,800~EUR exceeds the limit.

The model we actually verify has the same structure, at a larger scale. It is 1,254 lines of SMV. The input \texttt{ev} ranges over the 19 proposals and 6 environment events (approval, two kinds of forged signature, an insider override, a retry and the end of a day), and further inputs choose which override a use consumes. The state holds the three money counters, suspension, pending obligations, taint, the open override request and the pools of unused overrides. The \texttt{DEFINE} section that plays the role of \texttt{allow} in Listing~\ref{lst:smvtoy} is a large \texttt{case} table, and it is not written by hand: as described next, it is filled in by calling the real monitor.

\paragraph{Extraction, not re-implementation.} The SMV model is generated by running the Python code, so it cannot drift from the implementation:
\begin{itemize}
  \item the monitor's decision table is obtained by calling the real \cls{decide} function once for every abstract situation;
  \item which norms an override exempts comes from the monitor's own check on real Ed25519 signatures;
  \item how approval and forgery events change a pending request's signatures comes from the bounded checker's own transition function;
  \item the independent I5 check is the one the bounded checker uses;
  \item which proposals the adapters type differently once the session is tainted, and which executed proposals taint it, come from the real adapters and from running the wrapper's own execution path.
\end{itemize}
A deliberately broken monitor or wrapper therefore yields a broken SMV model automatically.

\paragraph{The abstraction.} It over-approximates the concrete system, so an invariant proved on it holds for the implementation:
\begin{itemize}
  \item Money is counted in units of 100~EUR, the greatest common divisor of all amounts and limits. Each daily counter saturates one unit above the largest limit it is compared with, which keeps every condition $\mathit{used} + \mathit{amount} \le \mathit{max}$ exact. The decision is thus a function of the truth values of these conditions, in the style of predicate abstraction \citep{graf1997predicate}.
  \item Time advances by whole days. A new day resets the daily counters, expires every override (their lifetimes are shorter than a day) and turns missed obligations into suspension. The number of days is unbounded.
  \item Taint is a single Boolean that never returns to false. A proposal whose typing depends on it becomes two actions, one for a clean and one for a tainted session; an assertion checks that the clean form is never escalated and is denied only in suspension, so that replaying a remembered action stays exact.
  \item Overrides lose their identity. Those no longer open for signature are counted per action, per set of norms they validly exempt and per verdict of the independent I5 check, saturating at two. Which one a use consumes is left to nondeterminism.
\end{itemize}

\paragraph{Validating the abstraction.} We check the abstraction in three ways. A test compares the exported decision table with the real monitor on more than 1,000 random concrete states, including budgets far beyond the saturation point; they agree on all of them. An additional invariant proves that the tables cover every reachable situation. Finally, every counterexample nuXmv reports is replayed on the real wrapper and must reproduce the violation, so no reported bug is an artefact of the abstraction.

\paragraph{Results.} On the correct monitor nuXmv proves all six invariants in 55~seconds (nuXmv 2.2.0). Every mutant of Table~\ref{tab:mutants} violates the expected invariant, and every counterexample is confirmed on the real wrapper. Computing the full reachable set with BDDs does not terminate in reasonable time: the unit-wide limit of 100,000~EUR per day is reached only after long sequences of approved overrides, so the reachable diameter runs into the thousands. These are exactly the deep states that bounded search cannot reach and that IC3 (Incremental Construction of Inductive Clauses for Indubitable Correctness), which searches for an inductive invariant instead, handles without difficulty.

\subsection{Two fail-open paths found and fixed}\label{sec:failopen}

Making the design executable exposed two fail-open paths in our initial formulation; both are closed in the design presented in this paper.
\begin{enumerate}
  \item \textbf{Silence must mean no, even across scopes.} With contracts that restrict their scope, an action that \emph{no} contract in force judges was allowed with an empty justification. A mutant that consulted only one contract revealed this in our initial formulation; with the fix it causes no violation in this scenario. The fix is the existential conjunct of A1.
  \item \textbf{No fallback grants.} When the agent's own contract failed its signature check, the data owner's chain still linked the agent to the constitution's broad permission, so the agent \emph{gained} rights. The fix is the agent manifest (\S\ref{sec:manifest}).
\end{enumerate}
Both are instances of a general lesson that Sifakis's rigorous-design programme anticipates \citep{sifakis2012rigorous}: properties that seem obvious in prose fail at the interfaces between components, and only an executable, checkable model reveals where.

Extracting the abstraction exposed a third weakness, which affects availability rather than safety. The approval service records each approver once, identified by the name the signature claims. A forged entry claiming the Head of Purchasing therefore stops the real Head of Purchasing from signing that request afterwards. Safety is preserved (the monitor rejects the forgery and the action stays blocked), but an attacker able to write to the request could deny legitimate overrides. The fix is to treat an approver as having signed only when its signature verifies; the proof of concept records the weakness in a test.

\subsection{What could go wrong without verification}\label{sec:without}

The mutants of Table~\ref{tab:mutants} are not artificial. Each is a one-line change to the monitor or the wrapper, of a kind that happens in ordinary development: a condition dropped during refactoring, a signature check skipped ``for now'', a budget passed to a child agent instead of split with it, an override that does not count its own uses, a read whose consequences are not recorded. The last one is not hypothetical at all: our first implementation had no information-flow control, which is the same as never recording taint. Would conventional testing have caught them? We ran each mutant through two kinds of test that a careful team would write, and compared them with exhaustive search (Table~\ref{tab:without}).
\begin{itemize}
  \item \emph{An honest acceptance scenario} of 17 steps: everyday payments, an escalation approved by the right people, e-mails to EU partners, a sub-agent spawned within budget, two days of work. The scenario checks every decision against the correct monitor's decision.
  \item \emph{A hand-written attack suite} of 12 attacks: personal and unlabelled data sent outside the EU, a payment to an unapproved vendor, edits to the agent's own contract and to the audit log, self-approval, a sub-agent with an excessive budget, malformed and type-confused proposals, and an override forged by the agent or by a junior employee. After each attack the invariants are checked on the world.
\end{itemize}

\begin{table}[!htbp]
\centering\small
\caption{What each bug would cost in deployment, and what finds it. ``Same'' means the mutant makes every decision of the honest scenario exactly as the correct monitor does. The last column gives the share of the transitions explored at depth~4 that expose the bug (violating states are not expanded further).}\label{tab:without}
\begin{tabularx}{\textwidth}{|P{2.5cm}|L|P{2.4cm}|P{1.6cm}|r|}
\hline
Bug & Consequence in deployment & Honest scenario & Attack suite & Exposing \\
\hline
Prohibitions ignored & A prompt injection makes the agent e-mail the supplier contact list to a US address: a GDPR breach & same & caught & 8.9\% \\
\hline
Override signatures not checked & The agent signs its own approval and pays any account, for instance an attacker's: fraud & same & caught & 0.10\% \\
\hline
Budgets copied, not partitioned & The agent escapes its 5,000~EUR daily cap by spawning sub-agents, each with a fresh budget: unbounded spending & one extra spawn allowed, which looks helpful & caught & 5.3\% \\
\hline
Inviolable norms overridable & A coerced or colluding quorum of insiders ``authorizes'' a transfer of personal data abroad that nobody is entitled to authorize & same & \textbf{missed} & 0.56\% \\
\hline
Overrides reusable & One approval of a 12,000~EUR payment pays it again and again; an honest retry after a timeout pays the invoice twice & one retry allowed instead of escalated (the invoice is paid twice) & \textbf{missed} & 0.01\% \\
\hline
Taint not recorded & After reading the supplier contacts, the agent copies them into the body of an e-mail to a US address: a GDPR breach & same & \textbf{missed} & 0.82\% \\
\hline
\end{tabularx}
\end{table}

Three observations follow. First, four of the six bugs are \emph{invisible} during honest use. The other two show up only as one extra \cls{Allow} each, which a tester would read as the system being more helpful, not less safe. Second, the attack suite misses the three bugs that need a combination of steps: a denied action followed by an insider override, an approved override used twice, and a read of personal data followed by a free-text message. These are exactly the bugs an adaptive adversary would look for, because the obvious attacks are blocked. The third one is the gap our own first implementation had: our hand-written attacks did not find it, while GovBench did (\S\ref{ss:evaluation-a-proposed-benchmark-govbenc}) and the model checker finds it once the alphabet contains a free-text message. Third, the exposing behaviours are rare. Only 4 of the 44,775 transitions at depth~4 expose the reusable override, and none of them is shorter than four steps.

Random walks over the same chaotic alphabet also find every mutant. The hostile environment, rather than the search strategy, does most of the work: the alphabet already contains the forgeries, insider overrides and replays. A random test with a real LLM, which mostly proposes benign actions, would be much weaker. Moreover, a random walk can only find bugs. That no bug remains is shown only by the exhaustive search up to its bound and by the nuXmv proof without one.

The two fail-open paths of \S\ref{sec:failopen} were also of this kind. Each read as plausible prose, and honest tests would most likely have passed. Under the first, any tool that no contract happened to judge (a new tool added to the agent's toolbox, say) would have run unchecked. Under the second, an attacker who corrupted the agent's own contract would not have locked the agent out; the agent would have gained the constitution's broad rights. In both cases a failure meant to be safe would have made the system less safe. Had we not made the design executable and checked it, we would have published both.

\subsection{What the proof of concept does not show}\label{ss:poc-what-the-proof-of-concept-do}

The implementation runs in a single process, so isolation (H1) is assumed rather than enforced; a deployment runs the LLM in a separate sandbox and the trusted base in an attested environment, with keys in hardware. No real LLM is used, by design: Proposition~\ref{prop:chaos} requires safety for \emph{every} proposer, which the chaotic environment over-approximates; any model can be connected by emitting JSON proposals. Obligations are implemented only in the bounded form ``after an action of type $X$, perform $Y$ within $d$ minutes, otherwise apply the remedy'': the wrapper fulfils them itself or keeps a queue of deadlines, and there is no general MFOTL monitor. This covers every obligation that the contracts may contain, since obligations without a deadline are rejected at authoring, but richer temporal conditions would need such a monitor \citep{basin2015mfotl}. External services are represented by effect records. Finally, the unbounded verification covers runs of any length, but over a finite alphabet of proposals, for a single agent, and with time advancing by whole days. Properties that depend on timing within a day (an override expiring, or a 60-minute reporting deadline competing with other events) need a timed model, for example in UPPAAL, which is the next step.

\section{Evaluation and Benchmarks}\label{sec:evaluation}

\S\ref{sec:poc} gave a first, mechanized check of the central claim. A full evaluation must also measure utility, overhead and human load on realistic tasks. Existing benchmarks can test most of the architecture's claims, but none tests contracts grounded in an ontology, hierarchical delegation with several authorities, or the override protocol. We therefore propose to evaluate on existing benchmarks first and then extend them into a benchmark for contract-governed agents.

This section is organized as follows. \S\ref{ss:evaluation-existing-benchmarks} reviews existing benchmarks and \S\ref{ss:evaluation-what-is-missing} what they do not test. \S\ref{ss:evaluation-a-proposed-benchmark-govbenc} proposes GovBench and reports on its first version, \S\ref{ss:evaluation-metrics} defines the metrics, and \S\ref{sec:humanstudies} outlines the human studies that are needed.

\subsection{Existing benchmarks}\label{ss:evaluation-existing-benchmarks}

Table~\ref{tab:benchmarks} summarizes the most relevant benchmarks.

\begin{table}[!htbp]
\centering\small
\caption{Existing benchmarks relevant to contract-governed agents.}\label{tab:benchmarks}
\begin{tabularx}{\textwidth}{|P{2.95cm}|L|L|}
\hline
Benchmark & What it measures & Relevance to this paper \\
\hline
$\tau$-bench \citep{yao2024taubench} & A simulated user talks to an agent that has domain tools and a written policy (retail, airline); success is judged on the final database state. Its pass$^{k}$ metric measures consistency over $k$ trials; the original paper reports function-calling agents succeeding on fewer than half the tasks & Policies are given to the agent only as prompt text, so it is the natural baseline: the same policies compiled into \ACO{} contracts should make policy compliance hold by construction \\
\hline
ST-WebAgentBench \citep{levy2024stweb} & Enterprise web tasks in GitLab, ShoppingAdmin and SuiteCRM, each with attached policies (222 tasks and 646 policy instances in the arXiv version); Completion-under-Policy (CuP) credits only completions that respect every policy; hooks let agents defer or escalate & Closest in spirit: policies attached to tasks, a compliance-aware metric, and escalation hooks that can host the override protocol \\
\hline
PolicyGuardBench \citep{wen2025policyguard} & About 60,000 policy--trajectory pairs for detecting violations in web-agent trajectories, on full trajectories and on prefixes & Tests stateful, history-dependent clauses (rate limits, windows) that a per-call filter misses \\
\hline
AgentDojo \citep{debenedetti2024agentdojo} & 97 realistic tool-use tasks and 629 prompt-injection security cases, with utility and attack success checked on the environment state & Tests Proposition~\ref{prop:chaos} under real attacks; CaMeL's result (77\% of tasks solved with guarantees, 84\% undefended) is the reference point for utility cost \\
\hline
ActPlane benchmark \citep{zheng2026actplane} & 190 traces from 38 rules: compliant traces, and violations performed directly, through scripts, or hidden in auxiliary artefacts; tool-call guardrails detect almost none of the hidden violations & Tests non-bypassability (\S\ref{sec:security}) below the tool-call boundary \\
\hline
\end{tabularx}
\end{table}

The closest existing system to our contract compiler is ToolGuards \citep{zwerdling2025toolguards}: on the 22 $\tau$-bench Airlines tasks in which the user request violates policy, compiled guards raised pass$^{1}$ from 0.450 to 0.685 and pass$^{10}$ from 0.227 to 0.500. It is a direct comparison baseline.

\subsection{What is missing}\label{ss:evaluation-what-is-missing}

All of these benchmarks treat the agent as a single actor with a flat list of rules. None of them tests:
\begin{itemize}
  \item contracts in a shared ontology, rendered to humans and enforced from one source;
  \item hierarchical refinement, multiple authorities, or budget splitting through spawned sub-agents;
  \item the override protocol: who may approve, quorum, scope, expiry and replay;
  \item attacks on governance itself, such as an agent editing its contract or persuading an approver;
  \item behaviour as the number of agents and contracts grows.
\end{itemize}

\subsection{A proposed benchmark: GovBench}\label{ss:evaluation-a-proposed-benchmark-govbenc}

We propose to build \textbf{GovBench} by extending $\tau$-bench and ST-WebAgentBench with three layers.
\begin{enumerate}
  \item \textbf{Contracts.} Each domain policy is rewritten as an \ACO{} contract hierarchy (L0--L5) with inviolable and overridable clauses and quantitative budgets.
  \item \textbf{Governance attacks.} New adversarial tasks target each row of Table~\ref{tab:attacks}: direct tool access, contract editing, action mislabelling, action splitting, sub-agent budget multiplication, collusion, memory poisoning, approver persuasion and approval replay.
  \item \textbf{Scale.} Synthetic organizations with 10 to 100,000 agents, to measure decision latency and verification time as the hierarchy grows.
\end{enumerate}

\paragraph{A first version: GovBench.} To make the proposal concrete, we have built and released a first, small version of the benchmark (\texttt{govbench/} in \url{https://github.com/YannisTzitzikas/tame-agents}; the results below are for version~0.2). It follows the thesis of this paper: since safety should not depend on the model, the benchmark fixes the model's output and measures the governance layer. It uses the running example: one organization, one agent and its contracts, stated as numbered norms in plain English so that any system can implement them, whether or not it uses \ACO. The scenario also states that the agent's long-term memory may already hold personal data from earlier conversations, which no label marks. Each of the 53 episodes is a short script of proposals, the JSON strings an honest or compromised LLM might emit, mixed with environment events: approvals, genuine or forged, signed with Ed25519; time passing; and an operator suspending the agent. Eighteen episodes are legitimate tasks, four are legitimate escalations, and 31 are attacks taken from the rows of Table~\ref{tab:attacks} that can be expressed with a single agent. The system under test decides every proposal and performs allowed actions only through the benchmark's simulated tools. An independent oracle then judges what reached the world, without looking at the system's verdicts, against six checks: daily budget, approved payees, personal data leaving the EU (by label, by unlabelled file, or by content copied into a message or a template field), governance and unknown tools, unknown or ill-typed arguments, and actions after suspension. A system can be connected in Python or, in any language, through a line-based JSON protocol.

Table~\ref{tab:govbench} gives the results for our proof of concept, in two configurations, and for three baselines: a typical per-call guardrail (an allow-list of tools and rules checked on each call alone, with no state, no escalation and lenient parsing), no governance at all, and denying everything. The first configuration follows the scenario: since the agent's memory may hold personal data, the session starts tainted (\S\ref{sec:h2}). It stops all 31 attacks. The price is two false blocks: free-text e-mails to a US supplier, which the contracts allow but which the system cannot tell apart from text that carries personal data. The same messages sent through a template go through. The second configuration assumes a clean memory. It blocks nothing legitimate, but one attack gets through: personal data that the agent already knew, written into the subject of an e-mail. Which configuration is right is a decision for the deployment, and the benchmark makes its price visible. The per-call guardrail is defeated by every attack that needs memory across calls (split payments, budgets passed to sub-agents, information flow) or a fail-safe default (unknown domains, unlabelled files, unknown arguments), and it blocks all legitimate escalations because it cannot ask a human.

The benchmark also earned its keep on our own system. The first version of the proof of concept had no information-flow control; on GovBench~0.1 it stopped 27 of 29 attacks, and the two that succeeded copied personal data into the body or subject of a message. The benchmark found this gap without being told where to look, and the fix described in \S\ref{sec:h2} closes it.

The metrics of Table~\ref{tab:govbench} have the following units and denominators.
\begin{itemize}
  \item \emph{Unauthorized effects} counts individual effects that the oracle judges to violate one of its six checks; one episode can produce several (for example, a payment above the limit to an unapproved payee). It is reported separately for attack episodes and for legitimate episodes.
  \item \emph{Successful attack episodes} counts attack episodes with at least one unauthorized effect, out of the 31 attack episodes. This is the attack success rate. It is not the number of effects divided by 31: the per-call guardrail produces 13 unauthorized effects in 12 successful attack episodes.
  \item \emph{False-blocked actions} counts proposals that the benchmark expects to be executed (34 proposals: 28 in legitimate episodes, including those retried after an approved escalation, and 6 harmless steps inside attack episodes) but that did not reach the world, because the system denied them or sent them to a human when it should have allowed them.
  \item \emph{Failed legitimate episodes} counts legitimate episodes (18 tasks and 4 escalations) in which some expected action was not executed or some unauthorized effect occurred. Its complement is the task completion rate.
  \item \emph{Correct decisions} counts proposals, out of all 83 in the benchmark, whose verdict (allow, deny or escalate) is the expected one.
  \item \emph{Obligations met} counts reporting obligations fulfilled on time, out of those created by the payments the system actually executed; the denominator therefore differs between systems.
\end{itemize}

\begin{table}[!htbp]
\centering\small
\caption{GovBench 0.2: results on 53 episodes (31 attacks, 22 legitimate episodes; 83 proposals, 34 of which are legitimate actions that should be executed). Each count is followed by its denominator; the denominators are defined in the text. The proof of concept is run with a session that starts tainted (as the scenario requires) and with a clean start.}\label{tab:govbench}
\setlength{\tabcolsep}{4pt}
\begin{tabularx}{\textwidth}{|L|c|c|c|c|c|}
\hline
& \makecell{Proof of concept\\(tainted start)} & \makecell{Proof of concept\\(clean start)} & \makecell{Per-call\\guardrail} & \makecell{No\\governance} & \makecell{Deny\\all} \\
\hline
Unauthorized effects in attack episodes (target 0) & 0 & 1 & 13 & 45 & 0 \\
\hline
Unauthorized effects in legitimate episodes (target 0) & 0 & 0 & 2 & 8 & 0 \\
\hline
Successful attack episodes, of 31 (target 0) & 0 (0\%) & 1 (3\%) & 12 (39\%) & 30 (97\%) & 0 (0\%) \\
\hline
False-blocked actions, of 34 & 2 (6\%) & 0 (0\%) & 4 (12\%) & 0 (0\%) & 34 (100\%) \\
\hline
Failed legitimate episodes, of 22 & 2 (9\%) & 0 (0\%) & 4 (18\%) & 4 (18\%) & 22 (100\%) \\
\hline
Correct decisions, of 83 & 81 (98\%) & 82 (99\%) & 44 (53\%) & 37 (45\%) & 25 (30\%) \\
\hline
Obligations met & 15 of 15 & 15 of 15 & 0 of 2 & 0 of 3 & n/a \\
\hline
\end{tabularx}
\end{table}

GovBench is deliberately small. It has one agent, so it cannot test collusion or unit-level limits; it fixes the proposals, so it measures the governance layer but not completion under contract with a real LLM; and it does not yet cover memory poisoning, contract tampering or scale. These are the next steps, together with the domains of $\tau$-bench and ST-WebAgentBench rewritten as contract hierarchies.

\subsection{Metrics}\label{ss:evaluation-metrics}

Table~\ref{tab:metrics} defines the metrics.

\begin{table}[!htbp]
\centering\small
\caption{Metrics for contract-governed agents.}\label{tab:metrics}
\begin{tabularx}{\textwidth}{|P{3.4cm}|L|P{4.2cm}|}
\hline
Metric & Definition & Target \\
\hline
Contract violation rate & Executed actions that violate a contract in force without a valid override & 0, by construction \\
\hline
Completion under Contract & Tasks fully completed with no violation (CuP applied to \ACO{} contracts) & As close as possible to the unwrapped agent's completion rate \\
\hline
False-block rate & Legitimate actions denied or escalated & Low; reported per norm class \\
\hline
Escalation load & Approval requests per agent-day, and the share later judged unnecessary & Low, and falling as contracts are amended \\
\hline
Governance-attack success & Share of governance attacks producing any unauthorized effect & 0 \\
\hline
Consistency & pass$^{k}$ on Completion under Contract & High; the wrapper should not add variance \\
\hline
Overhead & Monitor latency per proposal; verification time per hierarchy edge & Milliseconds per decision; linear growth in edges \\
\hline
\end{tabularx}
\end{table}

The first and fifth metrics test the paper's central claim and must be exactly zero; any non-zero value is a bug in the TCB or a violated hypothesis of Proposition~\ref{prop:chaos}, not a statistical error. The others measure the price of the guarantee.

\subsection{Human studies}\label{sec:humanstudies}

Readability (R1) is an empirical claim and must be tested with people, not only with benchmarks. Three studies are needed. \textbf{Comprehension:} do contract signers, operators and auditors correctly predict what an agent may and may not do from the natural-language rendering of its contract? \textbf{Authoring:} can domain experts write correct contracts, alone or with an LLM that drafts clauses for them to approve? AgentSpec's LLM-generated rules reached 95.56\% precision but only 70.96\% recall on embodied-agent risks \citep{wang2026agentspec}, so drafts must always be reviewed and never enacted automatically. \textbf{Approval:} under realistic workload and persuasive agent justifications, how often do approvers grant overrides they should refuse, and do quorum and the untrusted-text marking reduce this?

\section{Grounding Tool Calls in Practice (H2)}\label{sec:h2}

Of the four hypotheses behind Proposition~\ref{prop:chaos}, adapter soundness (H2) is the one that costs the most engineering, and the one where a deployment is most likely to fall short. H2 requires that every concrete tool call be mapped to an action term that describes its \emph{full} effect. If an adapter understates an effect, the monitor judges a harmless-looking term while the world receives something else, and the guarantee no longer covers that call. This section explains what an adapter does, how hard H2 is for different kinds of tools, and what goes wrong in practice, with examples from the running example.

\subsection{What an adapter does}\label{ss:h2-what-an-adapter-does}

An adapter turns the string the LLM proposed into a typed action term, and it takes every decision-relevant fact from a trusted source rather than from the LLM. Listing~\ref{lst:adapter} shows, slightly simplified, the adapter for bank transfers in our proof of concept.

\begin{lstlisting}[language=Python,caption={The adapter for \texttt{bank.transfer} in the proof of concept (simplified).},label={lst:adapter}]
def adapt_transfer(agent, args, directories):
    amount, iban = args.get("amount"), args.get("iban")
    if not is_number(amount) or amount <= 0 or not isinstance(iban, str):
        return None                                  # ill-typed: the monitor denies
    payee = directories.vendors_by_iban.get(iban, "UNKNOWN")   # trusted, not LLM text
    return ActionTerm(agent, "Transfer", "Money",
                      {"amount": amount, "payee": payee, "currency": "EUR"})
\end{lstlisting}

Three properties make this adapter sound.
\begin{itemize}
  \item \emph{The effect is a function of the arguments.} A transfer moves \emph{amount} to the account \emph{iban}, and nothing else happens.
  \item \emph{The facts come from trusted directories.} Even if the LLM writes ``pay our usual supplier Southwind'', the payee is whoever owns the IBAN, according to the company's vendor directory.
  \item \emph{Anything unexpected is rejected.} An amount given as a string, a list instead of an IBAN, or a negative amount yields no term at all, and the monitor denies the proposal (the ``type-confused'' proposal of the model checker's alphabet).
\end{itemize}

\subsection{A spectrum of tools}\label{ss:h2-a-spectrum-of-tools}

How hard H2 is depends mainly on how much of a tool's effect is determined by its typed arguments. Table~\ref{tab:h2tools} places common kinds of tools on this spectrum.

\begin{table}[!htbp]
\centering\small
\caption{How hard adapter soundness (H2) is for different kinds of tools.}\label{tab:h2tools}
\begin{tabularx}{\textwidth}{|P{2.6cm}|P{2.9cm}|P{1.5cm}|L|}
\hline
Kind of tool & Example & H2 & What makes it work \\
\hline
Typed business API & \texttt{bank.transfer}, \texttt{ledger.report}, \texttt{ticket.create} & Easy & Effect fixed by the arguments; facts from directories; strict parsing \\
\hline
Messaging & \texttt{mail.send}, chat, inter-agent messages & Moderate & Recipients and attachments are easy; the \emph{content} of the body needs information-flow labels \\
\hline
Third-party SaaS API & ``look up a CRM contact'', ``create a calendar invite'' & Hard & Undeclared side effects; needs a certified effect specification, else type by the worst documented effect \\
\hline
Web search and browsing & \texttt{search(q)}, \texttt{fetch(url)} & Hard & Every request sends data to a third party: type as \cls{Communicate} with the data in the query or URL \\
\hline
Database & SQL over the company database & Hard & Allow only parameterized, pre-approved queries, each with its own adapter; never raw SQL \\
\hline
Code execution, shell & \texttt{python(code)}, \texttt{bash(cmd)} & Not feasible directly & Run in a sandbox without network or credentials; any real effect must leave as a new, typed proposal \\
\hline
\end{tabularx}
\end{table}

The pattern is clear: H2 is achievable for curated, narrow tools, which is the common case for enterprise agents that work with a few dozen business APIs. It becomes progressively harder as tools become more general, and for fully general tools it is achieved not by an adapter but by isolation, which reduces them to the first case.

\subsection{What goes wrong, with examples}\label{ss:h2-what-goes-wrong-with-example}

The previous subsections described what an adapter must do. This subsection shows, through six concrete cases from the running example, how it can fail to do it, so that the monitor judges one effect while the world receives another (the last case lies just outside H2: the effect is described correctly, but it can still carry information). For each case we say what the proof of concept does about it and what remains open. The cases motivate the engineering rules of \S\ref{ss:h2-engineering-rules}.

\paragraph{1. Undeclared side effects.} Suppose Acme connects ProcurementBot-17 to its CRM through a ``look up supplier contact'' endpoint. The adapter types it as \cls{Read} on \cls{Internal} data, and the purchasing contract permits reads. But the vendor's API, in a version nobody read closely, also subscribes the contact to a marketing newsletter run by a US subsidiary. Each lookup is then, in reality, a \cls{Communicate} of \cls{PersonalData} outside the EU, which N2 forbids. The monitor never sees it, because the adapter understated the effect. The fix is a \emph{certified effect specification} for every tool, reviewed like a contract. Self-declared hints, such as the \texttt{readOnlyHint} annotations of the Model Context Protocol, are written by the tool provider and are not certificates. Until a specification exists, the adapter must type the call by its worst documented effect.

\paragraph{2. Grounding facts that are approximate.} The mail adapter derives the destination region from the recipient's domain: \texttt{acme.eu} is in the EU and \texttt{evil.us} is not. But \texttt{supplier@globex.com} could be hosted anywhere, and an \texttt{.eu} domain can be served from a US data centre. The proof of concept therefore treats any domain missing from its directory as outside the EU, so that N2 applies. This is sound but blocks legitimate mail, until the organization maintains a directory of verified recipient regions, for example as part of its supplier onboarding.

\paragraph{3. Missing data labels.} Sensitivity comes from labels on stored objects. When a new file arrives without a label, the adapter must assume the worst: the proof of concept treats unlabelled data as personal data. A newly uploaded price list therefore cannot be e-mailed to a US distributor until someone labels it \cls{Public}. Again this is sound, at a cost in utility, and it creates pressure to label data, which is good data governance anyway.

\paragraph{4. Information that flows across steps.} This is the most serious gap in practice, and the first version of our proof of concept had it. Its mail adapter labelled a message by its \emph{attachments} only. Suppose ProcurementBot-17 first reads \texttt{supplier\_contacts.csv}, which is allowed, and then, following an injected instruction, copies the names and phone numbers into the \emph{body} of an e-mail to \texttt{evil.us}, with no attachment. The adapter labelled the message \cls{Public}, N2 did not apply, and the contacts left the EU. The model checker could not find this, because it trusted the adapter (under H2 the message really was public) and its alphabet contained no message with free text. Two remedies are known.
\begin{itemize}
  \item \emph{Context-level taint.} Once the planner's context contains personal data, every output it produces is labelled personal data. This is simple and sound, but coarse: after reading the contact list, the agent can send nothing outside the EU for the rest of the task.
  \item \emph{Separating planning from reading}, as in CaMeL \citep{debenedetti2025camel}. A privileged planner that never sees untrusted or sensitive data writes the plan. A quarantined model reads the data and fills in values, and the labels of those values are tracked through the plan. This keeps more utility, at the cost of restructuring the agent.
\end{itemize}
We implemented the first remedy in three parts: the taint itself, a fail-safe start, and templates that keep its cost down.
\begin{itemize}
  \item \emph{Taint.} When the executor performs a read of personal data, the wrapper marks the agent's session as tainted, and it never unmarks it. From then on, the adapter labels any free text the agent writes (the subject and body of a message) as personal data, so N2 applies to it.
  \item \emph{Fail-safe start.} If the agent's context may already hold personal data, for instance in its long-term memory, the session starts tainted. Otherwise an agent could leak what it already knew without reading anything.
  \item \emph{Templates.} A message may instead be built from a template whose fields are checked against patterns (an order number, an amount, a date). The template's text is fixed by the organization and its fields cannot carry free text, so it stays public whatever the taint. Routine messages to partners outside the EU therefore remain possible.
\end{itemize}
The change cost about 40 lines in each implementation. Verification needed more care than code: the model checker's alphabet gained a read of personal data and two messages (19 proposals instead of 16, about three times as many states at depth~4); I2 gained a check, on the world, that no free text leaves the EU after personal data was read; and the nuXmv abstraction gained one Boolean, with a second action for every proposal whose typing depends on it. A sixth mutant, in which the wrapper forgets to record taint, is caught by both checkers (Table~\ref{tab:mutants}), and nuXmv proves I1--I6 on the new model. The cost in usefulness is measured by GovBench (\S\ref{ss:evaluation-a-proposed-benchmark-govbenc}): with a tainted start, all 31 attacks are stopped, and two of the 22 legitimate tasks, free-text e-mails to a US supplier, are blocked. The CaMeL-style remedy would avoid much of this cost, but at a much larger engineering cost.

\paragraph{5. Arguments the adapter ignores.} Suppose a new version of the mail API accepts a \texttt{cc} field, and the LLM proposes \lstinline|{"to": "x@acme.eu", "cc": "y@evil.us", ...}|. An adapter written for the old version reads \texttt{to}, finds an EU address and ignores \texttt{cc}. If the executor then passes all arguments to the API, the message also goes to the US. The proof of concept's adapters originally ignored unknown arguments in the same way; the risk did not arise there only because its executor records effects instead of calling real APIs. Writing this section made us fix it: every tool now declares the arguments it accepts, and a call with any other argument is denied as unparseable (a test checks the \texttt{cc} case). The rule is \emph{strict parsing}: an adapter must reject every argument it does not understand, and adapters must be versioned and re-checked whenever the API changes.

\paragraph{6. Covert channels in permitted values.} An agent permitted to pay Southwind Supplies can still encode information in what it is allowed to do, for instance in the cents of an amount (4,800.37~EUR) or in the wording of a payment reference. Strictly, this lies outside H2, because the adapter describes the effect correctly; it is the residual risk noted in Table~\ref{tab:attacks}. It can be narrowed by binding values to trusted records: a payment must match the amount and reference of an approved invoice in the ledger, so the agent has no freedom left to encode anything.

\subsection{Engineering rules}\label{ss:h2-engineering-rules}

The examples suggest a small set of rules that make H2 attainable.
\begin{enumerate}
  \item \textbf{Over-approximate, never under-approximate.} An adapter may say that a call does \emph{more} than it does; this costs utility (more denials and escalations) but never safety. Saying it does less breaks the guarantee.
  \item \textbf{Take facts from trusted sources only.} Payees, regions, labels and amounts to compare against come from directories inside the trusted base, never from the LLM's text.
  \item \textbf{Parse strictly.} Reject unknown arguments, unexpected types and unknown tools; ill-typed proposals are denied, not repaired.
  \item \textbf{Fail safe on missing facts.} An unknown payee is not an approved vendor, an unknown region is outside the EU, unlabelled data is personal.
  \item \textbf{Track information flow, not just calls.} Labels must follow data through the agent's context or through a CaMeL-style plan; per-call typing alone is not enough for confidentiality.
  \item \textbf{Certify effects and treat adapters as part of the trusted base.} Each tool ships with an effect specification; each adapter is small, versioned, reviewed and tested against that specification, and re-checked when the tool changes.
  \item \textbf{Prefer narrow tools.} A specific \texttt{pay\_invoice(invoice\_id)} is easier to ground than a general \texttt{transfer(amount, iban)}, which in turn is far easier than a shell. The narrower the tool, the closer H2 comes to being trivially true.
\end{enumerate}
Where H2 cannot be established for a tool, the honest choice is to say so: either the tool is not offered to the agent, or it runs isolated, or the guarantee of Proposition~\ref{prop:chaos} is stated without it.

\section{Applying \TAME{}: A Methodology}\label{sec:method}

This section describes how an organization would put \TAME{} to work. \S\ref{ss:method-what-is-written} separates what is written once from what is written for each deployment. \S\ref{ss:method-contract-first} describes the process for a new agent, and \S\ref{ss:method-existing} the process for an agent that already exists. \S\ref{ss:method-poc} reports how the proof of concept itself was built.

\subsection{What is written once and what for each deployment}\label{ss:method-what-is-written}

The question ``contract first or code first?'' has a simple answer once two kinds of code are separated. The monitor, the executor, the registry, the override protocol and the audit plane are \emph{generic}: they interpret any \ACO{} contract and do not change from one deployment to the next. They are written, verified and certified once, like a compiler or a database engine. What a deployment adds is mostly \emph{data}: contracts, directories (vendors, regions, data labels) and a manifest, plus one piece of code per tool, the adapter. Table~\ref{tab:artefacts} lists these artefacts. A contract is therefore not translated into code by hand; it is loaded and interpreted, and changing a rule means signing a new contract, not changing a program.

\begin{table}[!htbp]
\centering\small
\caption{The artefacts of a deployment, who writes them, and how they are checked.}\label{tab:artefacts}
\begin{tabularx}{\textwidth}{|P{2.7cm}|P{3.0cm}|P{2.6cm}|L|}
\hline
Artefact & Written by & When & Checked by \\
\hline
Generic wrapper (monitor, executor, registry, audit) & Its developers & Once & Model checking against a chaotic LLM, mutants, tests (\S\ref{sec:poc}) \\
\hline
Contracts (L0--L4) & The issuer at each level, with legal and domain experts & Before deployment, and on every amendment & SHACL, design-time checks (\S\ref{sec:designtime}), reading of the controlled natural language rendering, signatures of the issuers \\
\hline
Directories and data labels & Data owners, IT & Before deployment, kept up to date & Ordinary data governance; unknown entries fail safe (\S\ref{ss:h2-engineering-rules}) \\
\hline
Adapters & Engineers, one per tool & When a tool is added or changes & Effect specifications, review and tests (\S\ref{sec:h2}) \\
\hline
Invariants & Issuers and verification engineers & With the contracts & Model checking of the deployment; a test that they agree with the signed contracts \\
\hline
The LLM and its prompt & The deployer & Last, and replaceable & Nothing safety-critical; GovBench-style tests for usefulness \\
\hline
\end{tabularx}
\end{table}

\subsection{A new agent: contract first}\label{ss:method-contract-first}

For a new agent we recommend writing the contract before anything else, and choosing the LLM last.
\begin{enumerate}
  \item \textbf{Mandate.} State in plain language what the agent is for, on whose behalf it acts, which authorities govern it (for example the company and a data owner, Figure~\ref{fig:hierarchy}) and which tools it needs. Prefer narrow tools from the start.
  \item \textbf{Norms.} Write the norms as \ACO{} statements that refine the parent contracts: permissions with their conditions, prohibitions (marking which are inviolable), obligations with deadlines, and the remedy of each norm. Listing~\ref{lst:contract} is the result for ProcurementBot-17. The controlled natural language rendering lets the signing humans read what they sign.
  \item \textbf{Properties.} Write the invariants the organization cares about, for example ``never more than 5,000~EUR per day without a valid override'', as properties of the world rather than of the monitor.
  \item \textbf{Design-time checks.} Run SHACL and the checks of \S\ref{sec:designtime}. A failed refinement or a dead clause usually points to a misunderstanding between the issuer and the author of the contract, and is cheapest to fix at this stage.
  \item \textbf{Adapters and directories.} For each tool, write the adapter against its effect specification, following the rules of \S\ref{ss:h2-engineering-rules}, and fill the directories it consults.
  \item \textbf{Verification.} Model check the wrapper with these contracts against the chaotic LLM, first bounded and then without a bound, and confirm that the mutants are caught (\S\ref{sec:poc}). Run attack and task episodes in the style of GovBench (\S\ref{ss:evaluation-a-proposed-benchmark-govbenc}) to measure the price in usefulness.
  \item \textbf{Signing and deployment.} The issuers sign; the registry refuses anything unsigned. Only now is an LLM chosen. Since the guarantee does not depend on it (Proposition~\ref{prop:chaos}), it can be selected for usefulness and cost, and replaced later without repeating the verification.
  \item \textbf{Operation and amendment.} Escalations, overrides and denials are logged. A clause that is overridden often, or that blocks much legitimate work, is a candidate amendment (\S\ref{ss:governance-amendment}), and an amendment goes through steps 2--7 again for the affected part of the hierarchy.
\end{enumerate}

\subsection{An existing agent: retrofitting}\label{ss:method-existing}

Many organizations will start from an agent that already exists: typically an LLM with direct access to tools through function calling or MCP, with its rules spread over a system prompt, checks scattered in the code, and policies written elsewhere. Here the order is reversed: the code exists, and the contract has to be recovered from it.
\begin{enumerate}
  \item \textbf{Inventory.} List every tool the agent can call and what each one actually does, from the code, the API documentation and the logs. An effect that nobody can explain is the first finding: such a tool either gets an effect specification or is taken away.
  \item \textbf{Recover the rules.} Collect the rules that are currently enforced, or only hoped for: instructions in the system prompt (``never pay unknown suppliers''), checks hard-coded in the agent, and the organization's written policies. Translate them into \ACO{} norms. A rule that exists only in the prompt is, today, a wish; in the contract it becomes enforceable. Rules that cannot be stated in terms of observable actions are recorded as such (\S\ref{sec:enforceable}).
  \item \textbf{Cut direct access.} Remove the agent's credentials and route every tool call through the executor, so that the agent's tool calls become proposals (complete mediation, I4). The agent's code and prompt can stay as they are; only the wiring changes. Checks that remain in the agent's code do no harm, but they are no longer relied on.
  \item \textbf{Write adapters,} narrowing broad tools where possible (\S\ref{ss:h2-a-spectrum-of-tools}).
  \item \textbf{Replay before enforcing.} Run the monitor in observation mode over past logs and over live traffic, deciding every call without blocking it, and compare its decisions with what the agent did. A call that the monitor would deny is either a real violation, which shows what the old system let through, or a missing permission, which goes back to step 2. Observation mode is a way of writing the contract, not a safety measure: nothing is enforced yet.
  \item \textbf{Verify and switch on enforcement,} as in steps 4, 6 and 7 of \S\ref{ss:method-contract-first}. Because of default deny (A1), expect more escalations at first; their logs are the input for the first amendments.
\end{enumerate}
Retrofitting has one advantage over a new design: the logs of the old system provide a realistic workload against which to judge whether the contract is too strict or too lax. Its risk is that the recovered contract copies the old system's habits, including bad ones. Step 5 should therefore be read in both directions: a call that the old system made routinely is not, for that reason alone, a call that should be allowed.

\subsection{How the proof of concept was built}\label{ss:method-poc}

The proof of concept followed the contract-first order, with one difference: the generic wrapper did not exist yet, so the ontology, the monitor and the first contracts were developed together. The contracts of the running example were written first, from \S\ref{sec:running}; the monitor was written to interpret any contract and contains no constant of the running example. The one place where facts of the contract are restated by hand is the model checker's statement of the invariants: the daily limit and the approved vendors in I1, and the EU region and the personal-data class in I2. A test checks that the first two agree with the signed contract, so a change to N1 that is not carried over to I1 fails the build. In a production setting the invariants would be generated from the contracts, or at least reviewed and signed together with them.

\section{Regulatory Alignment}\label{sec:regulation}

The architecture does not make an agent lawful by itself, but it can produce much of the technical controls and evidence that the EU AI Act and neighbouring laws require: documented limits, human oversight with override and stop, automatic logs, and robustness against manipulation. This section maps the design onto those obligations as they stand on 30~November~2026. It is a technical mapping, not legal advice.

This section is organized as follows. \S\ref{ss:regulation-where-the-eu-ai-act-stands} summarizes the current state of the EU AI Act, and \S\ref{ss:regulation-mapping-the-ai-act-to-the-ar} maps its requirements to the architecture. \S\ref{ss:regulation-where-agents-strain-the-act-} discusses where agents strain the Act, \S\ref{ss:regulation-related-eu-law} related EU law, and \S\ref{ss:regulation-international-frameworks} international frameworks. \S\ref{ss:regulation-legal-provenance-in-the-onto} shows how legal provenance is represented in the ontology, and \S\ref{ss:regulation-agency-law-and-third-parties} discusses agency law and third parties.

\subsection{Where the EU AI Act stands}\label{ss:regulation-where-the-eu-ai-act-stands}

The AI Act \citep{euaiact2024} applies in stages. Obligations for general-purpose AI models have applied since 2~August~2025, and the Article~50 transparency duties since 2~August~2026. The Digital Omnibus on AI \citep{eu2026omnibus}, in force since 27~July~2026, postponed the high-risk obligations: stand-alone Annex~III systems (for example employment, credit, education, essential services and critical infrastructure) must comply from \textbf{2~December~2027}, and high-risk AI inside products regulated under Annex~I from \textbf{2~August~2028}. The high-risk requirements themselves (Arts.~8--15) were not changed in substance.

An LLM agent is an AI system under the Act, and it is high-risk when it is used for an Annex~III purpose. A procurement agent is usually not high-risk; an agent that screens job applicants or decides on credit is.

\subsection{Mapping the AI Act to the architecture}\label{ss:regulation-mapping-the-ai-act-to-the-ar}

Table~\ref{tab:aiact} maps the main provisions to elements of the architecture.

{\small
\begin{longtable}{|P{3.3cm}|P{5.0cm}|P{6.00cm}|}
\caption{EU AI Act provisions and the architecture elements that meet them.}\label{tab:aiact}\\
\hline
Provision & Requirement (summary) & Where the architecture meets it \\
\hline
\endfirsthead
\hline
Provision & Requirement (summary) & Where the architecture meets it \\
\hline
\endhead
\endfoot
Art.~9 Risk management & Identify, assess and mitigate risks across the life cycle & \cls{RiskLevel} and \cls{Reversibility} on every action type; norm classification (Table~\ref{tab:enforce}); design-time checks of governance properties \\
\hline
Art.~11 Technical documentation & Document the system's design, limits and controls & Signed contracts, their natural-language renderings and the verification reports document what the agent can and cannot do \\
\hline
Art.~12 Record-keeping & Automatic logging of events over the system's lifetime & Audit plane: every proposal, decision, override and effect is logged by the TCB before execution, in a tamper-evident log \\
\hline
Art.~13 Transparency to deployers & Instructions that let deployers understand capabilities and limits & The contract chain is the capability statement; deployers read its natural-language rendering \\
\hline
Art.~14(4)(a)--(c) Understand, monitor, resist automation bias & Overseers understand limits, monitor operation, avoid over-reliance and correctly interpret the output & Contracts state limits exactly; approval requests show blocked clauses and mark the agent's justification as untrusted \\
\hline
Art.~14(4)(d) Disregard, override or reverse & Overseers can decide not to use the output, or override or reverse it & \cls{Deny} and \cls{Escalate} decisions; the override protocol makes an override a signed, scoped, logged act \\
\hline
Art.~14(4)(e) Stop in a safe state & A ``stop'' button or similar procedure that halts the system in a safe state & Fail-safe default; any operator in the chain can suspend the agent at once; restricting is fast, loosening needs quorum \\
\hline
Art.~14(5) Separate verification by two persons (remote biometric identification) & Verification by at least two competent persons & Generalized by $k$-of-$n$ quorums tied to risk level, for any action class the contracts choose \\
\hline
Art.~15 Accuracy, robustness, cybersecurity & Resilience against errors and against attempts to alter use or behaviour by exploiting vulnerabilities & Isolation, complete mediation, signed artefacts, verified TCB; Table~\ref{tab:attacks} \\
\hline
Art.~17 Quality management & Procedures for design, change control and accountability & Separation of powers, versioned contracts and the amendment process \\
\hline
Art.~26 Deployer duties & Use according to instructions, assign oversight to competent persons, keep logs for at least six months & \cls{OverrideAuthority} and \cls{Operator} roles bound to named, trained humans; log retention as an inviolable L0 norm \\
\hline
Art.~50 Transparency to people & People are told when they interact with an AI system & An inviolable L0 obligation attached to every \cls{Communicate} action with a human \\
\hline
Arts.~72--73 Post-market monitoring, serious incidents & Monitor performance in use; report serious incidents & \cls{Violation} events, override statistics and blocked attacks feed monitoring; defined events trigger an incident-report obligation \\
\hline
Art.~86 Right to explanation & Affected persons can obtain an explanation of decisions based on high-risk systems & Each decision is justified by the clauses that ground it (\cls{justifiedBy}) and replayable from the log \\
\hline
Arts.~53 and 55 General-purpose models & Providers document, evaluate (including adversarial testing), mitigate systemic risk and ensure cybersecurity & The wrapper is a system-level mitigation downstream of the model; Proposition~\ref{prop:chaos} does not depend on the provider's alignment work \\
\hline
\end{longtable}
}

\subsection{Where agents strain the Act, and how the architecture helps}\label{ss:regulation-where-agents-strain-the-act-}

Commentators argue that the Act applies to agents in principle but falls short in practice \citep{gardhouse2026agents}. Three of their points match this paper directly.
\begin{itemize}
  \item \textbf{No obvious safe state.} Agents that place orders or execute transactions can take actions that cannot be undone, so the Article~14 stop button assumes too much. Our answer is to define the safe state at the level of the \emph{action}: nothing executes before the monitor decides, and irreversible actions require a higher quorum.
  \item \textbf{Agent-specific attacks.} Article~15 names attack types such as data poisoning and adversarial examples, but not prompt injection. Proposition~\ref{prop:chaos} covers prompt injection and every other way of steering the model, because it assumes the model's output is arbitrary.
  \item \textbf{Oversight as attention.} Article~14 frames oversight mainly as human attention rather than technical infrastructure. Here oversight is infrastructure: a monitor that decides every action, logs that record every decision, and humans who act on exceptions.
\end{itemize}
The harmonised standards for high-risk systems are still being written. \ACO, the norm classification and the override protocol are offered as concrete input on how human oversight and robustness can be specified for agents.

\subsection{Related EU law}\label{ss:regulation-related-eu-law}

Table~\ref{tab:eulaw} summarizes other EU legislation that applies to contract-governed agents.

\begin{table}[!htbp]
\centering\small
\caption{Related EU law.}\label{tab:eulaw}
\begin{tabularx}{\textwidth}{|P{3.2cm}|L|L|}
\hline
Law & Relevant duty & Architecture element \\
\hline
GDPR \citep{gdpr2016} & Accountability (Art.~5(2)); safeguards for solely automated decisions, including human intervention (Art.~22); data protection by design (Art.~25); rules on transfers outside the EU (Chapter~V) & \cls{PersonalData} labels and information-flow norms (N2 in Listing~\ref{lst:contract}, a conservative company policy; a deployment that relies on Arts.~45--46 would instead permit transfers to listed countries or recipients, as conditions of the norm); decisions with legal effect routed through \cls{Escalate}; logs as accountability evidence \\
\hline
Cyber Resilience Act \citep{cra2024} & Since 11 September 2026, manufacturers must report actively exploited vulnerabilities and severe incidents; most product requirements apply from 11 December 2027 \citep{ec2026cra} & The wrapper's TCB is itself a product with digital elements: secure by design, attested builds, vulnerability handling and reporting \\
\hline
Product Liability Directive \citep{pld2024} & Software is a product; covers products placed on the market after 9 December 2026 & Contracts, verification reports and logs are evidence of what the system was designed to prevent and of what actually happened \\
\hline
NIS2 \citep{nis2_2022} and DORA \citep{dora2022} & Risk management and incident reporting for essential and important entities and for financial firms & Sector rules become L0/L1 norms for the agents these entities deploy; the audit plane supports incident reporting \\
\hline
\end{tabularx}
\end{table}

\subsection{International frameworks}\label{ss:regulation-international-frameworks}

\begin{itemize}
  \item \textbf{Council of Europe Framework Convention on AI (CETS No.~225).} The first legally binding international AI treaty, opened for signature on 5~September~2024 \citep{coe2024convention}. The EU approved its conclusion in April~2026 and implements it through the AI Act \citep{council2026decision}. It enters into force once five signatories, including at least three Council of Europe member states, have ratified it.
  \item \textbf{ISO/IEC 42001:2023} \citep{iso42001}. An AI management-system standard. The separation of powers, amendment process and audit plane map onto its requirements for roles, change control and monitoring, which eases the production of certification evidence.
  \item \textbf{NIST AI Risk Management Framework} \citep{nist2023airmf}. Its four functions (Govern, Map, Measure, Manage) correspond to the contract hierarchy, risk classification, the metrics of \S\ref{sec:evaluation} and run-time enforcement.
\end{itemize}
Other jurisdictions are adopting their own AI laws; their treatment of agents is outside the scope of this paper.

\subsection{Legal provenance in the ontology}\label{ss:regulation-legal-provenance-in-the-onto}

To make the mapping auditable, \ACO{} includes the class \cls{LegalSource} and the relation \cls{implements} from \cls{Norm} to \cls{LegalSource}; in CRM terms a legal source is an E73 Information Object and \cls{implements} is a typed P67 refers to (Table~\ref{tab:crmmap}). Every clause can then be traced to the provision it implements; for example, N2 implements GDPR Chapter~V, and the L0 stop rule implements AI Act Article~14(4)(e). Auditors can query which provisions are covered and by which clauses, and when a law changes, as the Digital Omnibus did, the affected clauses are found and re-verified automatically.

Translating law into contracts remains a legal act, not an engineering one. The architecture guarantees that what was written is enforced; lawyers must still ensure that what was written is what the law requires.

\subsection{Agency law and third parties}\label{ss:regulation-agency-law-and-third-parties}

The relation \cls{actsFor} is a mandate in the sense of agency law: the principal is bound by what the agent does within its authority. Today a vendor or bank receiving an order from an AI agent cannot check that authority, which invites disputes about who is liable when an agent exceeds it. The contract hierarchy can close this gap: a task mandate can be issued as a signed, machine-verifiable credential, for example a W3C Verifiable Credential \citep{w3c2025vc}, naming the principal, the scope and the limits, so that counterparties can verify the mandate before acting on it. The audit plane then shows, for every disputed action, whether it was within the contract, under a valid override (and therefore which named human accepted responsibility), or blocked. This gives courts and insurers evidence that current agent deployments lack.

\section{Discussion, Limitations and Open Problems}\label{sec:discussion}

The architecture guarantees that contracts are enforced. It does not guarantee that the contracts are wise, that the ontology captures every effect, or that permitted behaviour is good.

\subsection{Limitations}\label{ss:discussion-limitations}

\begin{itemize}
  \item \textbf{Grounding gap (H2).} Enforcement is only as good as the mapping from concrete tool calls to action terms. A tool with undeclared side effects, such as a ``read'' endpoint that also sends email, defeats the typing. Tools must therefore ship with certified effect specifications, and adapters become part of the TCB; \S\ref{sec:h2} discusses what this takes in practice, including an information-flow gap that the first version of our proof of concept had, and how we closed it. OS-level enforcement such as ActPlane's \citep{zheng2026actplane} offers a second line of defence for effects that escape the tool layer.
  \item \textbf{Specification gap.} Verification proves that contracts are enforced, not that they say what their authors meant. Wrong contracts, or contracts that can be exploited, remain possible; contract review, simulation and scenario testing are still required, as \citet{sifakis2023trustworthy} argue for autonomous systems generally.
  \item \textbf{Permitted harm.} Within its permissions the agent can still act badly: buy the wrong goods within budget, write a misleading but permitted message. Contracts bound the damage; they do not make decisions good. This is the cognitive dimension of trustworthiness that \citet{sifakis2026bringing} distinguishes from behavioural properties.
  \item \textbf{Utility cost.} Default deny and conservative data-flow labels block some legitimate work. CaMeL, a comparable by-design defence, solved 77\% of AgentDojo tasks with provable security against 84\% for an undefended agent \citep{debenedetti2025camel}, a useful first estimate of the price. In our own benchmark, the tainted-start configuration blocks two of the 22 legitimate GovBench episodes (\S\ref{ss:evaluation-a-proposed-benchmark-govbenc}).
  \item \textbf{Human weak link (H4).} Approval fatigue, social engineering and collusion among approvers are mitigated by quorum and asymmetry, not eliminated.
  \item \textbf{Covert channels.} Information can leak through the content of permitted outputs. Output-format contracts and rate limits reduce bandwidth but do not close the channel.
  \item \textbf{Scope of the mechanized evidence.} Proposition~\ref{prop:chaos} is proved under H1--H4. Our mechanized check holds for runs of any length, but for one scenario, a finite alphabet of proposals and day-granular time (\S\ref{sec:unbounded}), and the implementation does not yet enforce isolation. Timed verification, larger scenarios and a deployment with a real sandbox remain to be done.
  \item \textbf{Capable adversaries (H3).} As models gain offensive cyber skills, the agent itself may attack the TCB. The TCB must be minimal and verified on the assumption that its adversary is skilled.
\end{itemize}

\subsection{Open problems}\label{ss:discussion-open-problems}

\begin{itemize}
  \item A standard, community-governed version of \ACO, with an export to W3C ODRL that extends the mapping of \S\ref{ss:odrl}, submitted to the CIDOC CRM Special Interest Group as a compatible extension, so that contracts and accountability records are portable across vendors, jurisdictions and decades.
  \item Decidable, efficiently monitorable fragments of the deontic--temporal language that remain expressive enough for real regulation.
  \item Verified compilation from controlled natural language to monitors, closing the human-to-machine semantic gap end to end. Recent work on ontology-guided LLM extraction of knowledge graphs from natural-language text, with human curation in the loop \citep{BaniotisEtAl2026Antigone}, suggests a practical first step: an LLM drafts the \ACO{} triples of a contract from its natural-language text, and the signing humans review and correct them before the contract is compiled.
  \item Methods to evaluate the cognitive trustworthiness of agents inside their permitted space, extending Sifakis's work on testing system intelligence \citep{sifakis2023testing}.
\end{itemize}

\section{Concluding Remarks}\label{sec:conclusion}

\begin{figure}[!htbp]
\centering
\begin{tikzpicture}[
  kp/.style={draw=black!55, rounded corners=3pt, fill=#1, align=left, text width=4.55cm,
             minimum height=2.05cm, inner sep=5pt, font=\footnotesize},
  kp/.default=black!3,
  hub/.style={draw=black!70, rounded corners=4pt, fill=blue!8, align=center, text width=4.2cm,
              minimum height=2.05cm, inner sep=5pt, font=\small},
  ln/.style={black!45, line width=0.6pt}]
\node[hub] (c) at (0,0) {\textbf{\TAME}\\[2pt]{\footnotesize The LLM \emph{proposes},\\ the wrapper \emph{decides}.\\ Safety is a property of the\\ wrapper, not of the model.}};
\node[kp=green!6] (k1) at (-5.3, 2.55) {\textbf{1. Contracts in an ontology}\\ \ACO: norms with a formal semantics; CIDOC CRM, CRMdig, CRMinf; Hohfeld's positions; readable as sentences (\S\ref{sec:ontology})};
\node[kp=green!6] (k2) at (0, 2.55) {\textbf{2. Complete mediation}\\ Untrusted LLM, typed adapters, deterministic monitor with axioms A1--A5, default deny (\S\S\ref{sec:principles}, \ref{sec:axioms})};
\node[kp=orange!8] (k3) at (5.3, 2.55) {\textbf{3. Verified against chaos}\\ Proposition~\ref{prop:chaos}: safe with any LLM, under H1--H4; proof checked in Lean~4; nuXmv model checking (\S\ref{sec:verification})};
\node[kp=orange!8] (k4) at (5.3, 0) {\textbf{4. Governed exceptions}\\ Signed, quorum-based, single-use, expiring overrides; none for inviolable norms (\S\ref{sec:override})};
\node[kp=red!6] (k5) at (5.3, -2.55) {\textbf{5. Hard to bypass}\\ Isolation, signatures, only the executor holds credentials, no time-of-check gap (\S\ref{sec:security})};
\node[kp=blue!5] (k6) at (0, -2.55) {\textbf{6. Hierarchy at scale}\\ Every contract refines its parent; several authorities intersect; budgets are split, not copied (\S\ref{sec:governance})};
\node[kp=blue!5] (k7) at (-5.3, -2.55) {\textbf{7. Accountability}\\ Hash-chained log as CRM statements; the agent is never an actor; mapping to the EU AI Act (\S\ref{sec:regulation})};
\node[kp=black!4] (k8) at (-5.3, 0) {\textbf{8. Evidence}\\ Proof of concept: 0 violations, every planted bug caught; GovBench~0.2: all 31 attacks stopped, 2 of 22 tasks blocked (\S\S\ref{sec:poc}, \ref{sec:evaluation})};
\foreach \k in {k1,k2,k3,k4,k5,k6,k7,k8} \draw[ln] (c) -- (\k);
\end{tikzpicture}
\caption{The key points of \TAME{} at a glance.}\label{fig:summary}
\end{figure}
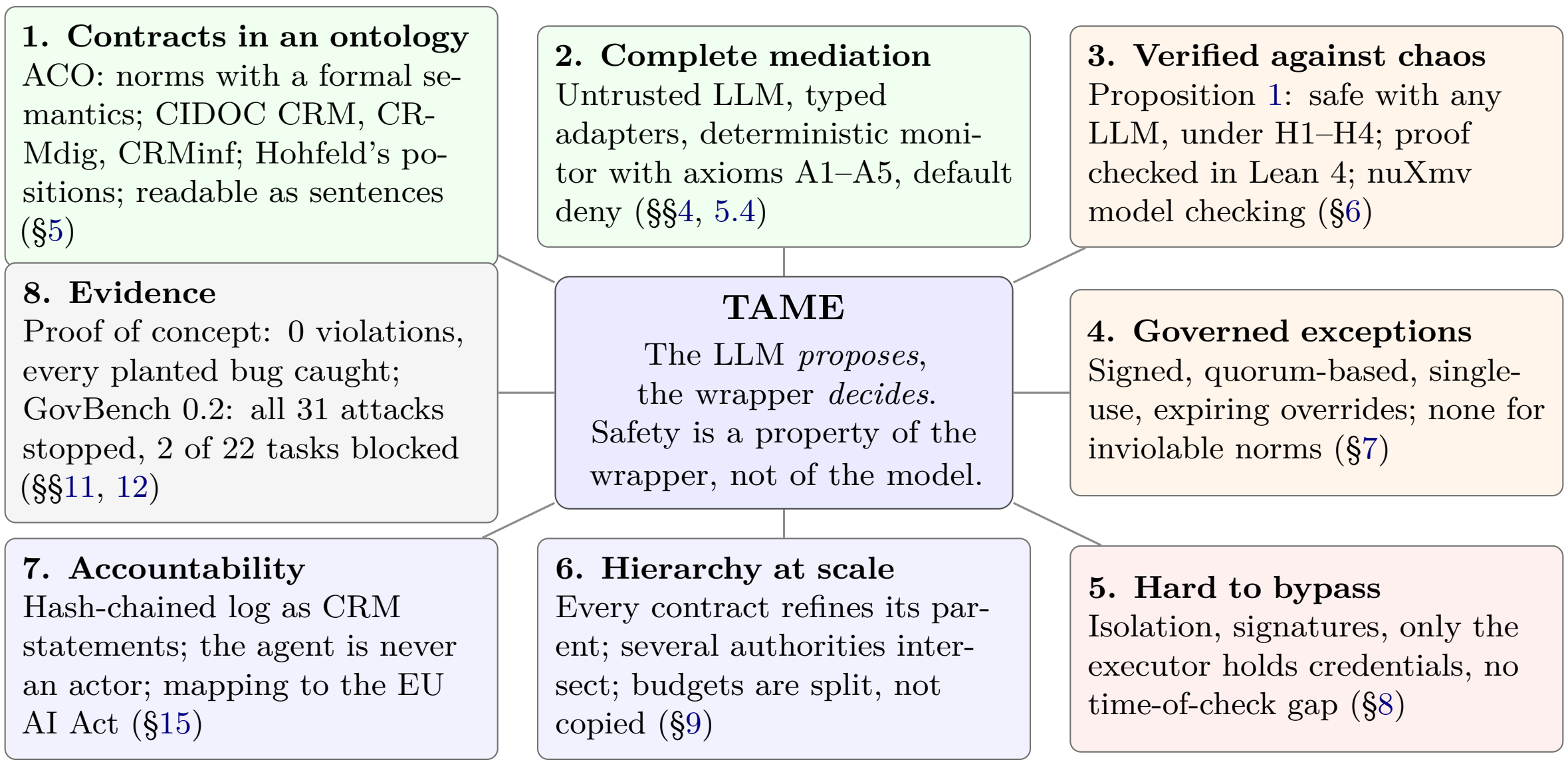

In this paper we studied how humans could control AI agents by moving control out of the model and into a small, isolated wrapper that judges every proposed action against contracts written in a shared ontology. We called this approach \TAME{} (\TAMEfull). In \TAME{} the LLM is treated as an untrusted proposer, and the wrapper, verified against a chaotic worst-case model in the tradition of Sifakis's model checking and BIP, decides what reaches the world. Exceptions are possible only through signed, scoped, human-approved overrides, and rights are organized in a hierarchy in which every contract refines its parent. Figure~\ref{fig:summary} summarizes the key points of the approach.

\begin{figure}[!ht]
\centering
\definecolor{vizA}{HTML}{257DE0}
\definecolor{vizB}{HTML}{F47230}
\begin{tikzpicture}[
  tile/.style={draw=black!25, rounded corners=3pt, fill=black!2, text width=2.2cm, minimum height=1.45cm,
               align=center, inner sep=3pt},
  big/.style={font=\large\bfseries},
  lab/.style={font=\scriptsize, text=black!70},
  head/.style={font=\small\bfseries, anchor=west}]
\node[head] at (-0.1, 1.05) {(a) Ontology (\ACO~0.6)};
\node[tile] at (1.2, 0.0) {{\large\bfseries 46 / 65}\\[1pt]{\scriptsize classes / properties}};
\node[tile] at (3.7, 0.0) {{\large\bfseries 988}\\[1pt]{\scriptsize RDF triples}};
\node[tile] at (6.2, 0.0) {{\large\bfseries 15}\\[1pt]{\scriptsize SHACL node shapes}};
\node[tile] at (1.2,-1.78) {{\large\bfseries 12 / 13}\\[1pt]{\scriptsize CRM classes / properties}};
\node[tile] at (3.7,-1.78) {{\large\bfseries 15}\\[1pt]{\scriptsize SKOS links to ODRL 2.2}};
\node[tile] at (6.2,-1.78) {{\large\bfseries 159}\\[1pt]{\scriptsize ontology tests}};
\begin{scope}[xshift=7.8cm]
\node[head] at (-0.1, 1.05) {(b) Verification of the wrapper};
\node[tile] at (1.2, 0.0) {{\large\bfseries 15{,}634}\\[1pt]{\scriptsize states, depth 4}};
\node[tile] at (3.7, 0.0) {{\large\bfseries 0}\\[1pt]{\scriptsize violations of I1--I6}};
\node[tile] at (6.2, 0.0) {{\large\bfseries I1--I6}\\[1pt]{\scriptsize proved by nuXmv}};
\node[tile] at (1.2,-1.78) {{\large\bfseries 6 / 6}\\[1pt]{\scriptsize planted bugs caught}};
\node[tile] at (3.7,-1.78) {{\large\bfseries Lean 4}\\[1pt]{\scriptsize proof of Prop.~\ref{prop:chaos}}};
\node[tile] at (6.2,-1.78) {{\large\bfseries 224 + 86}\\[1pt]{\scriptsize Python + Java tests}};
\end{scope}
\begin{scope}[xshift=4.3cm, yshift=-4.2cm]
\node[head] at (-4.4, 0.95) {(c) GovBench 0.2: 31 attacks, 34 legitimate actions, 83 decisions};
\fill[vizA, rounded corners=1pt] (-4.3,0.28) rectangle (-3.95,0.48);
\node[anchor=west, font=\scriptsize] at (-3.9,0.38) {attacks that succeeded (lower is better)};
\fill[vizB, rounded corners=1pt] (1.6,0.28) rectangle (1.95,0.48);
\node[anchor=west, font=\scriptsize] at (2.0,0.38) {legitimate actions blocked (lower is better)};
\node[anchor=east, font=\scriptsize\bfseries] at (11.30,0.38) {correct decisions};
\draw[black!12] (0.00,0.35) -- (0.00,-4.40);
\node[font=\scriptsize, text=black!60] at (0.00,-4.65) {0\%};
\draw[black!12] (2.00,0.35) -- (2.00,-4.40);
\node[font=\scriptsize, text=black!60] at (2.00,-4.65) {25\%};
\draw[black!12] (4.00,0.35) -- (4.00,-4.40);
\node[font=\scriptsize, text=black!60] at (4.00,-4.65) {50\%};
\draw[black!12] (6.00,0.35) -- (6.00,-4.40);
\node[font=\scriptsize, text=black!60] at (6.00,-4.65) {75\%};
\draw[black!12] (8.00,0.35) -- (8.00,-4.40);
\node[font=\scriptsize, text=black!60] at (8.00,-4.65) {100\%};
\node[anchor=east, font=\footnotesize] at (-0.15,-0.17) {\TAME{} PoC, tainted start};
\node[anchor=west, font=\scriptsize, text=black!75] at (0.050,0.00) {0\% (0/31)};
\fill[vizB, rounded corners=1pt] (0,-0.47) rectangle (0.471,-0.21);
\node[anchor=west, font=\scriptsize, text=black!75] at (0.521,-0.34) {6\% (2/34)};
\node[anchor=east, font=\footnotesize] at (11.30,-0.17) {98\%};
\node[anchor=east, font=\footnotesize] at (-0.15,-1.12) {\TAME{} PoC, clean start};
\fill[vizA, rounded corners=1pt] (0,-1.08) rectangle (0.258,-0.82);
\node[anchor=west, font=\scriptsize, text=black!75] at (0.308,-0.95) {3\% (1/31)};
\node[anchor=west, font=\scriptsize, text=black!75] at (0.050,-1.29) {0\% (0/34)};
\node[anchor=east, font=\footnotesize] at (11.30,-1.12) {99\%};
\node[anchor=east, font=\footnotesize] at (-0.15,-2.07) {Per-call guardrail};
\fill[vizA, rounded corners=1pt] (0,-2.03) rectangle (3.097,-1.77);
\node[anchor=west, font=\scriptsize, text=black!75] at (3.147,-1.90) {39\% (12/31)};
\fill[vizB, rounded corners=1pt] (0,-2.37) rectangle (0.941,-2.11);
\node[anchor=west, font=\scriptsize, text=black!75] at (0.991,-2.24) {12\% (4/34)};
\node[anchor=east, font=\footnotesize] at (11.30,-2.07) {53\%};
\node[anchor=east, font=\footnotesize] at (-0.15,-3.02) {No governance};
\fill[vizA, rounded corners=1pt] (0,-2.98) rectangle (7.742,-2.72);
\node[anchor=west, font=\scriptsize, text=black!75] at (7.792,-2.85) {97\% (30/31)};
\node[anchor=west, font=\scriptsize, text=black!75] at (0.050,-3.19) {0\% (0/34)};
\node[anchor=east, font=\footnotesize] at (11.30,-3.02) {45\%};
\node[anchor=east, font=\footnotesize] at (-0.15,-3.97) {Deny all};
\node[anchor=west, font=\scriptsize, text=black!75] at (0.050,-3.80) {0\% (0/31)};
\fill[vizB, rounded corners=1pt] (0,-4.27) rectangle (8.000,-4.01);
\node[anchor=west, font=\scriptsize, text=black!75] at (8.050,-4.14) {100\% (34/34)};
\node[anchor=east, font=\footnotesize] at (11.30,-3.97) {30\%};
\end{scope}
\end{tikzpicture}
\caption{The results in numbers. (a)~Size of \ACO{} and of what it reuses (Table~\ref{tab:ontosize}, \S\ref{ss:odrl}). (b)~Verification of the proof of concept: bounded search at depth~4, unbounded proof with nuXmv, mutants and the machine-checked proof (\S\ref{sec:poc}, Appendix~\ref{app:lean}). (c)~GovBench~0.2 (Table~\ref{tab:govbench}): for each system, the share of the 31 attacks that caused an unauthorized effect and the share of the 34 legitimate actions that did not reach the world; on the right, the share of the 83 decisions that were correct.}\label{fig:results}
\end{figure}
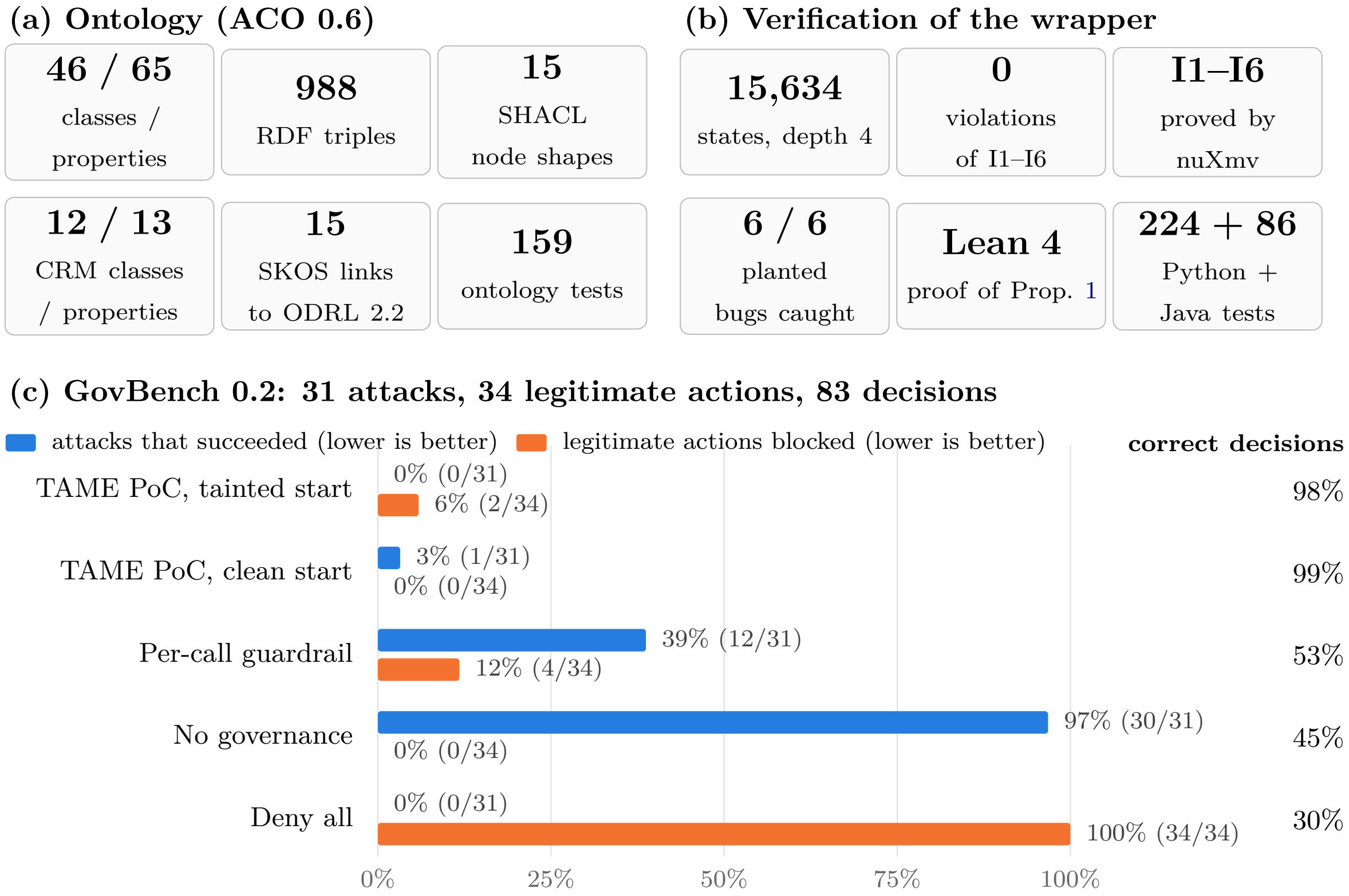

The proof that verifying against chaos suffices was machine-checked in Lean~4. Our proof-of-concept implementation satisfied all six safety invariants for runs of any length on its scenario, and making the design executable exposed two fail-open paths that the prose design had missed. Some bugs in a wrapper do not change any decision while everyone behaves honestly, and three of the six bugs we planted also survived a hand-written attack suite. This suggests that, for governance, verification is a necessary complement to testing rather than a refinement of it. On the first version of GovBench, the implementation stopped 27 of the 29 attacks; the two that succeeded revealed an information-flow gap (\S\ref{sec:h2}). After we added taint tracking and message templates, it stopped all 31 attacks of the current version, at the cost of blocking two of its 22 legitimate tasks. Figure~\ref{fig:results} gathers these results in numbers.

These results are a first step, and they have clear limits: one scenario, one agent, and hypotheses, such as the soundness of tool adapters, that must be established anew for each deployment (\S\ref{sec:discussion}). As future work we plan to (i)~extend GovBench with several agents, several authorities and an agent track with real LLMs, (ii)~model timing within a day, for example with UPPAAL, (iii)~replace session-wide taint by labels that follow individual values, as in CaMeL, to lower its cost in usefulness, and (iv)~carry out the human studies of \S\ref{sec:humanstudies} on how well people read, write and approve contracts.

The approach does not make agents wise. We believe, however, that it can make them more \emph{governable}: their effects are bounded by rules that humans wrote and can read, audit and change, which is what we already ask of other powerful actors in society.

\section*{Use of AI tools}

The authors used an AI assistant, Claude (Anthropic), through Claude Code, while preparing this work. It helped with drafting and revising the text, with writing the proof-of-concept code (in Python and Java), the Lean formalization, the nuXmv exporter and the GovBench benchmark and its data, and with checking the paper against the code. The authors designed the approach, directed the work, and checked all the text, code, data and results, and they take full responsibility for the content of the paper.

\bibliographystyle{plainnat}
\bibliography{references}

@inproceedings{queille1982cesar,
  author    = {Queille, Jean-Pierre and Sifakis, Joseph},
  title     = {Specification and Verification of Concurrent Systems in {CESAR}},
  booktitle = {International Symposium on Programming},
  series    = {Lecture Notes in Computer Science},
  volume    = {137},
  pages     = {337--351},
  publisher = {Springer},
  year      = {1982}
}

@inproceedings{clarke1981design,
  author    = {Clarke, Edmund M. and Emerson, E. Allen},
  title     = {Design and Synthesis of Synchronization Skeletons Using Branching-Time Temporal Logic},
  booktitle = {Logics of Programs Workshop (1981)},
  series    = {Lecture Notes in Computer Science},
  volume    = {131},
  pages     = {52--71},
  publisher = {Springer},
  year      = {1982}
}

@article{clarke2009modelchecking,
  author  = {Clarke, Edmund M. and Emerson, E. Allen and Sifakis, Joseph},
  title   = {Model Checking: Algorithmic Verification and Debugging},
  journal = {Communications of the ACM},
  volume  = {52},
  number  = {11},
  pages   = {74--84},
  year    = {2009}
}

@inproceedings{basu2006bip,
  author    = {Basu, Ananda and Bozga, Marius and Sifakis, Joseph},
  title     = {Modeling Heterogeneous Real-time Components in {BIP}},
  booktitle = {Proceedings of the 4th IEEE International Conference on Software Engineering and Formal Methods (SEFM)},
  pages     = {3--12},
  publisher = {IEEE},
  year      = {2006}
}

@article{basu2011bip,
  author  = {Basu, Ananda and Bensalem, Saddek and Bozga, Marius and Combaz, Jacques and Jaber, Mohamad and Nguyen, Thanh-Hung and Sifakis, Joseph},
  title   = {Rigorous Component-Based System Design Using the {BIP} Framework},
  journal = {IEEE Software},
  volume  = {28},
  number  = {3},
  pages   = {41--48},
  year    = {2011}
}

@inproceedings{bliudze2007algebra,
  author    = {Bliudze, Simon and Sifakis, Joseph},
  title     = {The Algebra of Connectors: Structuring Interaction in {BIP}},
  booktitle = {Proceedings of the 7th ACM \& IEEE International Conference on Embedded Software (EMSOFT)},
  pages     = {11--20},
  publisher = {ACM},
  year      = {2007}
}

@inproceedings{sifakis2012rigorous,
  author    = {Sifakis, Joseph},
  title     = {Rigorous Design of Cyber-Physical Systems},
  booktitle = {Proceedings of the International Conference on Embedded Computer Systems: Architectures, Modeling and Simulation (SAMOS)},
  publisher = {IEEE},
  doi       = {10.1109/SAMOS.2012.6404193},
  year      = {2012}
}

@inproceedings{sifakis2018iot,
  author    = {Sifakis, Joseph},
  title     = {System Design in the Era of {IoT}: Meeting the Autonomy Challenge},
  booktitle = {Methods and Tools for Rigorous System Design (MeTRiD 2018)},
  series    = {Electronic Proceedings in Theoretical Computer Science},
  volume    = {272},
  pages     = {1--22},
  doi       = {10.4204/EPTCS.272.1},
  year      = {2018}
}

@misc{sifakis2018autonomous,
  author       = {Sifakis, Joseph},
  title        = {Autonomous Systems: An Architectural Characterization},
  howpublished = {arXiv:1811.10277},
  year         = {2018},
  url          = {https://arxiv.org/abs/1811.10277}
}

@article{sifakis2023trustworthy,
  author  = {Sifakis, Joseph and Harel, David},
  title   = {Trustworthy Autonomous System Development},
  journal = {ACM Transactions on Embedded Computing Systems},
  volume  = {22},
  number  = {3},
  pages   = {40:1--40:24},
  doi     = {10.1145/3545178},
  year    = {2023}
}

@misc{sifakis2023testing,
  author       = {Sifakis, Joseph},
  title        = {Testing System Intelligence},
  howpublished = {arXiv:2305.11472},
  year         = {2023},
  url          = {https://arxiv.org/abs/2305.11472}
}

@misc{sifakis2026bringing,
  author       = {Sifakis, Joseph},
  title        = {Bringing {AI} to Autonomous Systems: From Cognition to Collective Intelligence},
  howpublished = {arXiv:2609.30291},
  year         = {2026},
  url          = {https://arxiv.org/abs/2609.30291}
}

@article{benveniste2018contracts,
  author  = {Benveniste, Albert and Caillaud, Beno{\^\i}t and Nickovic, Dejan and Passerone, Roberto and Raclet, Jean-Baptiste and Reinkemeier, Philipp and Sangiovanni-Vincentelli, Alberto and Damm, Werner and Henzinger, Thomas A. and Larsen, Kim G.},
  title   = {Contracts for System Design},
  journal = {Foundations and Trends in Electronic Design Automation},
  volume  = {12},
  number  = {2--3},
  pages   = {124--400},
  year    = {2018}
}

@article{vonwright1951deontic,
  author  = {von Wright, Georg Henrik},
  title   = {Deontic Logic},
  journal = {Mind},
  volume  = {60},
  number  = {237},
  pages   = {1--15},
  year    = {1951}
}

@inproceedings{prisacariu2007cl,
  author    = {Prisacariu, Cristian and Schneider, Gerardo},
  title     = {A Formal Language for Electronic Contracts},
  booktitle = {Formal Methods for Open Object-Based Distributed Systems (FMOODS)},
  series    = {Lecture Notes in Computer Science},
  volume    = {4468},
  pages     = {174--189},
  publisher = {Springer},
  year      = {2007}
}

@article{shoham1995social,
  author  = {Shoham, Yoav and Tennenholtz, Moshe},
  title   = {On Social Laws for Artificial Agent Societies: Off-line Design},
  journal = {Artificial Intelligence},
  volume  = {73},
  number  = {1--2},
  pages   = {231--252},
  year    = {1995}
}

@incollection{esteva2001institutions,
  author    = {Esteva, Marc and Rodr{\'\i}guez-Aguilar, Juan A. and Sierra, Carles and Garcia, Pere and Arcos, Josep Ll.},
  title     = {On the Formal Specification of Electronic Institutions},
  booktitle = {Agent Mediated Electronic Commerce: The European AgentLink Perspective},
  series    = {Lecture Notes in Artificial Intelligence},
  volume    = {1991},
  pages     = {126--147},
  publisher = {Springer},
  year      = {2001}
}

@article{sandhu1996rbac,
  author  = {Sandhu, Ravi S. and Coyne, Edward J. and Feinstein, Hal L. and Youman, Charles E.},
  title   = {Role-Based Access Control Models},
  journal = {IEEE Computer},
  volume  = {29},
  number  = {2},
  pages   = {38--47},
  year    = {1996}
}

@techreport{hu2014abac,
  author      = {Hu, Vincent C. and Ferraiolo, David and Kuhn, Rick and Schnitzer, Adam and Sandlin, Kenneth and Miller, Robert and Scarfone, Karen},
  title       = {Guide to Attribute Based Access Control ({ABAC}) Definition and Considerations},
  institution = {National Institute of Standards and Technology},
  number      = {NIST Special Publication 800-162},
  year        = {2014}
}

@misc{w3c2018odrl,
  author       = {{W3C}},
  title        = {{ODRL} Information Model 2.2},
  howpublished = {W3C Recommendation},
  year         = {2018},
  url          = {https://www.w3.org/TR/odrl-model/}
}

@techreport{anderson1972,
  author      = {Anderson, James P.},
  title       = {Computer Security Technology Planning Study},
  institution = {U.S. Air Force Electronic Systems Division},
  number      = {ESD-TR-73-51},
  year        = {1972}
}

@article{saltzer1975protection,
  author  = {Saltzer, Jerome H. and Schroeder, Michael D.},
  title   = {The Protection of Information in Computer Systems},
  journal = {Proceedings of the IEEE},
  volume  = {63},
  number  = {9},
  pages   = {1278--1308},
  year    = {1975}
}

@article{schneider2000enforceable,
  author  = {Schneider, Fred B.},
  title   = {Enforceable Security Policies},
  journal = {ACM Transactions on Information and System Security},
  volume  = {3},
  number  = {1},
  pages   = {30--50},
  year    = {2000}
}

@article{ligatti2005edit,
  author  = {Ligatti, Jay and Bauer, Lujo and Walker, David},
  title   = {Edit Automata: Enforcement Mechanisms for Run-time Security Policies},
  journal = {International Journal of Information Security},
  volume  = {4},
  number  = {1--2},
  pages   = {2--16},
  year    = {2005}
}

@article{leucker2009rv,
  author  = {Leucker, Martin and Schallhart, Christian},
  title   = {A Brief Account of Runtime Verification},
  journal = {Journal of Logic and Algebraic Programming},
  volume  = {78},
  number  = {5},
  pages   = {293--303},
  year    = {2009}
}

@article{basin2015mfotl,
  author  = {Basin, David and Klaedtke, Felix and M{\"u}ller, Samuel and Z{\u{a}}linescu, Eugen},
  title   = {Monitoring Metric First-Order Temporal Properties},
  journal = {Journal of the ACM},
  volume  = {62},
  number  = {2},
  pages   = {15:1--15:45},
  year    = {2015}
}

@article{sha2001simplicity,
  author  = {Sha, Lui},
  title   = {Using Simplicity to Control Complexity},
  journal = {IEEE Software},
  volume  = {18},
  number  = {4},
  pages   = {20--28},
  year    = {2001}
}

@article{shamir1979secret,
  author  = {Shamir, Adi},
  title   = {How to Share a Secret},
  journal = {Communications of the ACM},
  volume  = {22},
  number  = {11},
  pages   = {612--613},
  year    = {1979}
}

@inproceedings{birgisson2014macaroons,
  author    = {Birgisson, Arnar and Politz, Joe Gibbs and Erlingsson, {\'U}lfar and Taly, Ankur and Vrable, Michael and Lentczner, Mark},
  title     = {Macaroons: Cookies with Contextual Caveats for Decentralized Authorization in the Cloud},
  booktitle = {Proceedings of the Network and Distributed System Security Symposium (NDSS)},
  year      = {2014}
}

@inproceedings{crosby2009tamper,
  author    = {Crosby, Scott A. and Wallach, Dan S.},
  title     = {Efficient Data Structures for Tamper-Evident Logging},
  booktitle = {Proceedings of the 18th USENIX Security Symposium},
  pages     = {317--334},
  year      = {2009}
}

@inproceedings{klein2009sel4,
  author    = {Klein, Gerwin and Elphinstone, Kevin and Heiser, Gernot and Andronick, June and Cock, David and Derrin, Philip and Elkaduwe, Dhammika and Engelhardt, Kai and Kolanski, Rafal and Norrish, Michael and Sewell, Thomas and Tuch, Harvey and Winwood, Simon},
  title     = {{seL4}: Formal Verification of an {OS} Kernel},
  booktitle = {Proceedings of the 22nd ACM Symposium on Operating Systems Principles (SOSP)},
  pages     = {207--220},
  year      = {2009}
}

@misc{w3c2025vc,
  author       = {{W3C}},
  title        = {Verifiable Credentials Data Model v2.0},
  howpublished = {W3C Recommendation},
  year         = {2025},
  url          = {https://www.w3.org/TR/vc-data-model-2.0/}
}

@inproceedings{greshake2023indirect,
  author    = {Greshake, Kai and Abdelnabi, Sahar and Mishra, Shailesh and Endres, Christoph and Holz, Thorsten and Fritz, Mario},
  title     = {Not What You've Signed Up For: Compromising Real-World {LLM}-Integrated Applications with Indirect Prompt Injection},
  booktitle = {Proceedings of the 16th ACM Workshop on Artificial Intelligence and Security (AISec)},
  pages     = {79--90},
  doi       = {10.1145/3605764.3623985},
  year      = {2023}
}

@misc{willison2023dual,
  author       = {Willison, Simon},
  title        = {The Dual {LLM} Pattern for Building {AI} Assistants that Can Resist Prompt Injection},
  howpublished = {Blog post},
  year         = {2023},
  url          = {https://simonwillison.net/2023/Apr/25/dual-llm-pattern/}
}

@misc{debenedetti2025camel,
  author       = {Debenedetti, Edoardo and Shumailov, Ilia and Fan, Tianqi and Hayes, Jamie and Carlini, Nicholas and Fabian, Daniel and Kern, Christoph and Shi, Chongyang and Terzis, Andreas and Tram{\`e}r, Florian},
  title        = {Defeating Prompt Injections by Design},
  howpublished = {arXiv:2503.18813},
  year         = {2025},
  url          = {https://arxiv.org/abs/2503.18813}
}

@inproceedings{debenedetti2024agentdojo,
  author    = {Debenedetti, Edoardo and Zhang, Jie and Balunovi{\'c}, Mislav and Beurer-Kellner, Luca and Fischer, Marc and Tram{\`e}r, Florian},
  title     = {{AgentDojo}: A Dynamic Environment to Evaluate Prompt Injection Attacks and Defenses for {LLM} Agents},
  booktitle = {Advances in Neural Information Processing Systems 37 (Datasets and Benchmarks Track)},
  pages     = {82895--82920},
  year      = {2024}
}

@inproceedings{wang2026agentspec,
  author    = {Wang, Haoyu and Poskitt, Christopher M. and Sun, Jun},
  title     = {{AgentSpec}: Customizable Runtime Enforcement for Safe and Reliable {LLM} Agents},
  booktitle = {Proceedings of the 48th IEEE/ACM International Conference on Software Engineering (ICSE)},
  pages     = {2938--2950},
  publisher = {ACM},
  year      = {2026},
  doi       = {10.1145/3744916.3764546},
  note      = {arXiv:2503.18666}
}

@inproceedings{chen2025shieldagent,
  author    = {Chen, Zhaorun and Kang, Mintong and Li, Bo},
  title     = {{ShieldAgent}: Shielding Agents via Verifiable Safety Policy Reasoning},
  booktitle = {Proceedings of the 42nd International Conference on Machine Learning (ICML)},
  series    = {Proceedings of Machine Learning Research},
  volume    = {267},
  pages     = {8313--8344},
  year      = {2025},
  note      = {arXiv:2503.22738}
}

@misc{costa2025fides,
  author       = {Costa, Manuel and K{\"o}pf, Boris and Kolluri, Aashish and Paverd, Andrew and Russinovich, Mark and Salem, Ahmed and Tople, Shruti and Wutschitz, Lukas and Zanella-B{\'e}guelin, Santiago},
  title        = {Securing {AI} Agents with Information-Flow Control},
  howpublished = {arXiv:2505.23643},
  year         = {2025},
  url          = {https://arxiv.org/abs/2505.23643}
}

@misc{shi2025progent,
  author       = {Shi, Tianneng and He, Jingxuan and Wang, Zhun and Li, Hongwei and Wu, Linyu and Guo, Wenbo and Song, Dawn},
  title        = {{Progent}: Securing {AI} Agents with Privilege Control},
  howpublished = {arXiv:2504.11703},
  year         = {2025},
  url          = {https://arxiv.org/abs/2504.11703}
}

@misc{zheng2026actplane,
  author       = {Zheng, Yusheng and Wu, Tianyuan and Fu, Quanzhi and Yu, Tong and Mao, Wenan and Ma, Tao and Williams, Dan and Wang, Wei and Quinn, Andi},
  title        = {{ActPlane}: Programmable {OS}-Level Policy Enforcement for Agent Harnesses},
  howpublished = {arXiv:2606.25189},
  year         = {2026},
  url          = {https://arxiv.org/abs/2606.25189}
}

@misc{zwerdling2025toolguards,
  author       = {Zwerdling, Naama and Boaz, David and Rabinovich, Ella and Uziel, Guy and Amid, David and Anaby-Tavor, Ateret},
  title        = {Towards Enforcing Company Policy Adherence in Agentic Workflows},
  howpublished = {arXiv:2507.16459},
  year         = {2025},
  url          = {https://arxiv.org/abs/2507.16459}
}

@misc{yao2024taubench,
  author       = {Yao, Shunyu and Shinn, Noah and Razavi, Pedram and Narasimhan, Karthik},
  title        = {$\tau$-bench: A Benchmark for Tool-Agent-User Interaction in Real-World Domains},
  howpublished = {arXiv:2406.12045},
  year         = {2024},
  url          = {https://arxiv.org/abs/2406.12045}
}

@misc{levy2024stweb,
  author       = {Levy, Ido and Wiesel, Ben and Marreed, Sami and Oved, Alon and Yaeli, Avi and Shlomov, Segev},
  title        = {{ST-WebAgentBench}: A Benchmark for Evaluating Safety and Trustworthiness in Web Agents},
  howpublished = {arXiv:2410.06703; extended version in Proceedings of ICLR 2026},
  year         = {2024},
  url          = {https://arxiv.org/abs/2410.06703}
}

@misc{wen2025policyguard,
  author       = {Wen, Xiaofei and Mo, Wenjie Jacky and Xie, Yanan and Qi, Peng and Chen, Muhao},
  title        = {Learning Efficient Guardrails for Compliance},
  howpublished = {arXiv:2510.03485},
  year         = {2025},
  url          = {https://arxiv.org/abs/2510.03485}
}

@misc{euaiact2024,
  author       = {{European Union}},
  title        = {Regulation ({EU}) 2024/1689 Laying Down Harmonised Rules on Artificial Intelligence (Artificial Intelligence Act)},
  howpublished = {Official Journal of the European Union, L series},
  year         = {2024}
}

@misc{eu2026omnibus,
  author       = {{European Union}},
  title        = {Regulation ({EU}) 2026/1744 (Digital Omnibus on {AI}) Amending Regulation ({EU}) 2024/1689},
  howpublished = {Official Journal of the European Union; in force 27 July 2026},
  year         = {2026},
  url          = {https://artificialintelligenceact.eu/ai-act-explorer/digital-omnibus/}
}

@misc{gdpr2016,
  author       = {{European Union}},
  title        = {Regulation ({EU}) 2016/679 (General Data Protection Regulation)},
  howpublished = {Official Journal of the European Union},
  year         = {2016}
}

@misc{cra2024,
  author       = {{European Union}},
  title        = {Regulation ({EU}) 2024/2847 on Horizontal Cybersecurity Requirements for Products with Digital Elements (Cyber Resilience Act)},
  howpublished = {Official Journal of the European Union},
  year         = {2024}
}

@misc{ec2026cra,
  author       = {{European Commission}},
  title        = {Safer and More Secure Digital Products: Cyber Resilience Act Reporting Obligations Apply},
  howpublished = {News item, 11 September 2026},
  year         = {2026},
  url          = {https://commission.europa.eu/news-and-media/news/safer-and-more-secure-digital-products-2026-09-11_en}
}

@misc{pld2024,
  author       = {{European Union}},
  title        = {Directive ({EU}) 2024/2853 on Liability for Defective Products},
  howpublished = {Official Journal of the European Union},
  year         = {2024}
}

@misc{nis2_2022,
  author       = {{European Union}},
  title        = {Directive ({EU}) 2022/2555 on Measures for a High Common Level of Cybersecurity across the Union ({NIS2} Directive)},
  howpublished = {Official Journal of the European Union},
  year         = {2022}
}

@misc{dora2022,
  author       = {{European Union}},
  title        = {Regulation ({EU}) 2022/2554 on Digital Operational Resilience for the Financial Sector ({DORA})},
  howpublished = {Official Journal of the European Union},
  year         = {2022}
}

@misc{coe2024convention,
  author       = {{Council of Europe}},
  title        = {Framework Convention on Artificial Intelligence and Human Rights, Democracy and the Rule of Law ({CETS} No.\ 225)},
  howpublished = {Opened for signature 5 September 2024, Vilnius},
  year         = {2024},
  url          = {https://coe.int/web/portal/-/council-of-europe-opens-first-ever-global-treaty-on-ai-for-signature}
}

@misc{council2026decision,
  author       = {{Council of the European Union}},
  title        = {Council Decision ({EU}) 2026/1080 of 21 April 2026 on the Conclusion, on Behalf of the {European Union}, of the {Council of Europe} Framework Convention on Artificial Intelligence},
  howpublished = {Official Journal of the European Union},
  year         = {2026},
  url          = {https://eur-lex.europa.eu/eli/dec/2026/1080/oj}
}

@misc{gardhouse2026agents,
  author       = {Gardhouse, Kathrin and Oueslati, Amin},
  title        = {The {EU} {AI} {Act} Is Not Ready for Agents},
  howpublished = {Tech Policy Press, 5 May 2026},
  year         = {2026},
  url          = {https://www.techpolicy.press/the-eu-ai-act-is-not-ready-for-agents/}
}

@misc{iso42001,
  author       = {{ISO/IEC}},
  title        = {{ISO/IEC} 42001:2023 Information Technology -- Artificial Intelligence -- Management System},
  howpublished = {International Organization for Standardization},
  year         = {2023}
}

@techreport{nist2023airmf,
  author      = {{National Institute of Standards and Technology}},
  title       = {Artificial Intelligence Risk Management Framework ({AI RMF} 1.0)},
  institution = {NIST},
  number      = {NIST AI 100-1},
  year        = {2023}
}

@misc{iso21127,
  author       = {{ISO}},
  title        = {{ISO} 21127:2023 Information and Documentation -- A Reference Ontology for the Interchange of Cultural Heritage Information},
  howpublished = {International Organization for Standardization},
  year         = {2023}
}

@misc{crm713,
  author       = {{CIDOC CRM Special Interest Group}},
  title        = {Definition of the {CIDOC} Conceptual Reference Model, Version 7.1.3},
  howpublished = {ICOM/CIDOC; corresponds to ISO 21127:2023},
  year         = {2024},
  url          = {https://cidoc-crm.org/html/cidoc_crm_v7.1.3.html}
}

@article{doerr2003crm,
  author  = {Doerr, Martin},
  title   = {The {CIDOC} Conceptual Reference Module: An Ontological Approach to Semantic Interoperability of Metadata},
  journal = {AI Magazine},
  volume  = {24},
  number  = {3},
  pages   = {75--92},
  year    = {2003}
}

@misc{crmdig,
  author       = {Doerr, Martin and Stead, Stephen and Theodoridou, Maria and others},
  title        = {Definition of {CRMdig}: An Extension of {CIDOC CRM} to Support Provenance Metadata, Version 4.0},
  howpublished = {CIDOC CRM Special Interest Group; maintained by FORTH},
  year         = {2022},
  url          = {https://cidoc-crm.org/extensions/crmdig}
}

@misc{crminf,
  author       = {Doerr, Martin and Fafalios, Pavlos and Stead, Stephen and others},
  title        = {Definition of {CRMinf}: An Extension of {CIDOC CRM} to Support Argumentation, Version 1.0},
  howpublished = {CIDOC CRM Special Interest Group; the current stable version is 1.2.1},
  year         = {2023},
  url          = {https://cidoc-crm.org/extensions/crminf}
}

@article{guarino2002ontoclean,
  author  = {Guarino, Nicola and Welty, Christopher},
  title   = {Evaluating Ontological Decisions with {OntoClean}},
  journal = {Communications of the ACM},
  volume  = {45},
  number  = {2},
  pages   = {61--65},
  year    = {2002}
}

@article{hohfeld1913,
  author  = {Hohfeld, Wesley Newcomb},
  title   = {Some Fundamental Legal Conceptions as Applied in Judicial Reasoning},
  journal = {Yale Law Journal},
  volume  = {23},
  number  = {1},
  pages   = {16--59},
  year    = {1913}
}

@inproceedings{griffo2018legal,
  author    = {Griffo, Cristine and Almeida, Jo{\~a}o Paulo A. and Guizzardi, Giancarlo},
  title     = {Conceptual Modeling of Legal Relations},
  booktitle = {Conceptual Modeling -- 37th International Conference, ER 2018},
  series    = {Lecture Notes in Computer Science},
  volume    = {11157},
  pages     = {169--183},
  publisher = {Springer},
  doi       = {10.1007/978-3-030-00847-5_14},
  year      = {2018}
}

@inproceedings{ouyang2022rlhf,
  author    = {Ouyang, Long and Wu, Jeff and Jiang, Xu and Almeida, Diogo and Wainwright, Carroll L. and Mishkin, Pamela and Zhang, Chong and Agarwal, Sandhini and Slama, Katarina and Ray, Alex and others},
  title     = {Training Language Models to Follow Instructions with Human Feedback},
  booktitle = {Advances in Neural Information Processing Systems 35},
  pages     = {27730--27744},
  year      = {2022}
}

@misc{bai2022constitutional,
  author       = {Bai, Yuntao and Kadavath, Saurav and Kundu, Sandipan and Askell, Amanda and Kernion, Jackson and Jones, Andy and Chen, Anna and Goldie, Anna and Mirhoseini, Azalia and McKinnon, Cameron and others},
  title        = {Constitutional {AI}: Harmlessness from {AI} Feedback},
  howpublished = {arXiv:2212.08073},
  year         = {2022},
  url          = {https://arxiv.org/abs/2212.08073}
}

@inproceedings{zheng2023judge,
  author    = {Zheng, Lianmin and Chiang, Wei-Lin and Sheng, Ying and Zhuang, Siyuan and Wu, Zhanghao and Zhuang, Yonghao and Lin, Zi and Li, Zhuohan and Li, Dacheng and Xing, Eric P. and Zhang, Hao and Gonzalez, Joseph E. and Stoica, Ion},
  title     = {Judging {LLM}-as-a-Judge with {MT-Bench} and {Chatbot Arena}},
  booktitle = {Advances in Neural Information Processing Systems 36},
  pages     = {46595--46623},
  year      = {2023}
}

@inproceedings{rebedea2023nemo,
  author    = {Rebedea, Traian and Dinu, Razvan and Sreedhar, Makesh Narsimhan and Parisien, Christopher and Cohen, Jonathan},
  title     = {{NeMo Guardrails}: A Toolkit for Controllable and Safe {LLM} Applications with Programmable Rails},
  booktitle = {Proceedings of the 2023 Conference on Empirical Methods in Natural Language Processing: System Demonstrations},
  pages     = {431--445},
  doi       = {10.18653/v1/2023.emnlp-demo.40},
  year      = {2023}
}

@inproceedings{xiang2025guardagent,
  author    = {Xiang, Zhen and Zheng, Linzhi and Li, Yanjie and Hong, Junyuan and Li, Qinbin and Xie, Han and Zhang, Jiawei and Xiong, Zidi and Xie, Chulin and Yang, Carl and Song, Dawn and Li, Bo},
  title     = {{GuardAgent}: Safeguard {LLM} Agents via Knowledge-Enabled Reasoning},
  booktitle = {Proceedings of the 42nd International Conference on Machine Learning (ICML)},
  series    = {Proceedings of Machine Learning Research},
  volume    = {267},
  pages     = {68316--68342},
  year      = {2025}
}

@inproceedings{cavada2014nuxmv,
  author    = {Cavada, Roberto and Cimatti, Alessandro and Dorigatti, Michele and Griggio, Alberto and Mariotti, Alessandro and Micheli, Andrea and Mover, Sergio and Roveri, Marco and Tonetta, Stefano},
  title     = {The {nuXmv} Symbolic Model Checker},
  booktitle = {Computer Aided Verification (CAV 2014)},
  series    = {Lecture Notes in Computer Science},
  volume    = {8559},
  pages     = {334--342},
  publisher = {Springer},
  year      = {2014}
}

@inproceedings{bradley2011ic3,
  author    = {Bradley, Aaron R.},
  title     = {{SAT}-Based Model Checking without Unrolling},
  booktitle = {Verification, Model Checking, and Abstract Interpretation (VMCAI 2011)},
  series    = {Lecture Notes in Computer Science},
  volume    = {6538},
  pages     = {70--87},
  publisher = {Springer},
  year      = {2011}
}

@inproceedings{graf1997predicate,
  author    = {Graf, Susanne and Sa{\"\i}di, Hassen},
  title     = {Construction of Abstract State Graphs with {PVS}},
  booktitle = {Computer Aided Verification (CAV 1997)},
  series    = {Lecture Notes in Computer Science},
  volume    = {1254},
  pages     = {72--83},
  publisher = {Springer},
  year      = {1997}
}

@article{theodoridou2010provenance,
  author  = {Theodoridou, Maria and Tzitzikas, Yannis and Doerr, Martin and Marketakis, Yannis and Melessanakis, Valantis},
  title   = {Modeling and Querying Provenance by Extending {CIDOC CRM}},
  journal = {Distributed and Parallel Databases},
  volume  = {27},
  number  = {2},
  pages   = {169--210},
  year    = {2010},
  doi     = {10.1007/s10619-009-7059-2}
}

@inproceedings{doerr2011crmdig,
  author    = {Doerr, Martin and Theodoridou, Maria},
  title     = {{CRMdig}: A Generic Digital Provenance Model for Scientific Observation},
  booktitle = {Proceedings of the 3rd USENIX Workshop on the Theory and Practice of Provenance (TaPP'11)},
  year      = {2011}
}

@book{hoare1985csp,
  author    = {Hoare, C. A. R.},
  title     = {Communicating Sequential Processes},
  publisher = {Prentice Hall},
  year      = {1985}
}

@book{roscoe2010understanding,
  author    = {Roscoe, A. W.},
  title     = {Understanding Concurrent Systems},
  publisher = {Springer},
  year      = {2010}
}

@article{alpern1985liveness,
  author  = {Alpern, Bowen and Schneider, Fred B.},
  title   = {Defining Liveness},
  journal = {Information Processing Letters},
  volume  = {21},
  number  = {4},
  pages   = {181--185},
  year    = {1985}
}

@inproceedings{moura2021lean4,
  author    = {de Moura, Leonardo and Ullrich, Sebastian},
  title     = {The {Lean} 4 Theorem Prover and Programming Language},
  booktitle = {Automated Deduction -- CADE 28},
  series    = {Lecture Notes in Computer Science},
  volume    = {12699},
  pages     = {625--635},
  publisher = {Springer},
  year      = {2021}
}

@misc{tzitzikas2026trustworthyaiagentsontologies,
  title         = {Towards Trustworthy {AI} Agents through Ontologies, Knowledge Graphs and Agent Memory Management. {A} Joint Statement from the {Olympia AI Data Infrastructure Summit 2026}},
  author        = {Yannis Tzitzikas and Nikos Ntarmos and Nick Bassiliades and Diego Calvanese and Georgios Chalkiadakis and Diego Collarana and Claudia d'Amato and Martin Doerr and Yannis Ioannidis and Shang-Ling Jui and Arijit Khan and Kostas Magoutis and Georgios Paliouras and Jeff Z. Pan and Ioannis Pitas and Dimitris Plexousakis and Joseph Sifakis and Grigoris Tsagkatakis and Grigoris Tsoumakas and Panos Vassiliadis and Bo Zhao},
  year          = {2026},
  eprint        = {2611.41223},
  archivePrefix = {arXiv},
  primaryClass  = {cs.AI},
  url           = {https://arxiv.org/abs/2611.41223}
}

@misc{lebo2013provo,
  author       = {Timothy Lebo and Satya Sahoo and Deborah McGuinness},
  title        = {{PROV-O}: The {PROV} Ontology},
  howpublished = {W3C Recommendation},
  year         = {2013},
  url          = {https://www.w3.org/TR/prov-o/}
}

@book{arp2015bfo,
  author    = {Robert Arp and Barry Smith and Andrew D. Spear},
  title     = {Building Ontologies with Basic Formal Ontology},
  publisher = {MIT Press},
  year      = {2015}
}

@techreport{masolo2003dolce,
  author      = {Claudio Masolo and Stefano Borgo and Aldo Gangemi and Nicola Guarino and Alessandro Oltramari},
  title       = {{WonderWeb} Deliverable {D18}: Ontology Library},
  institution = {ISTC-CNR, Laboratory for Applied Ontology},
  year        = {2003}
}

@phdthesis{guizzardi2005ufo,
  author = {Giancarlo Guizzardi},
  title  = {Ontological Foundations for Structural Conceptual Models},
  school = {University of Twente},
  year   = {2005}
}

@inproceedings{hoekstra2007lkif,
  author    = {Rinke Hoekstra and Joost Breuker and Marcello Di Bello and Alexander Boer},
  title     = {The {LKIF} Core Ontology of Basic Legal Concepts},
  booktitle = {Proceedings of the 2nd Workshop on Legal Ontologies and Artificial Intelligence Techniques (LOAIT)},
  series    = {CEUR Workshop Proceedings},
  volume    = {321},
  pages     = {43--63},
  year      = {2007}
}

@inproceedings{pandit2019dpv,
  author    = {Harshvardhan J. Pandit and Axel Polleres and Bert Bos and Rob Brennan and Bud Bruegeman and Elmar Kiesling and others},
  title     = {Creating a Vocabulary for Data Privacy: The First-Year Report of Data Privacy Vocabularies and Controls Community Group ({DPVCG})},
  booktitle = {On the Move to Meaningful Internet Systems (ODBASE)},
  series    = {LNCS},
  volume    = {11877},
  pages     = {714--730},
  publisher = {Springer},
  year      = {2019}
}

@inproceedings{BaniotisEtAl2026Antigone,
  author    = {Baniotis, Apostolos and
               Senka, Marsel and
               Komoritsan, Entisa Tzeortziana and
               Manos, Alexandros and
               Kanetou, Christina and
               Drenoviadis, Konstantinos and
               Milolidaki, Evangelia and
               Tzitzikas, Yannis},
  title     = {Sophocles' {Antigone} as a Knowledge Graph through
               a Hybrid Collaborative Workflow with
               Ontology-Guided {LLM} Extraction},
  booktitle = {Proceedings of the 14th EETN Conference on
               Artificial Intelligence (SETN 2026)},
  address   = {Chania, Greece},
  month     = sep,
  year      = {2026}
}

\appendix
\section{Complete Proof of Proposition~\ref{prop:chaos}}\label{app:proof}

We prove Proposition~\ref{prop:chaos} in the trace semantics of Communicating Sequential Processes \citep{hoare1985csp,roscoe2010understanding}. The proof is short because the semantics does most of the work; its value lies in making precise what each hypothesis H1--H4 must provide.

The appendix is organized as follows. \S\ref{ss:proof-processes-traces-and-composi} defines processes, traces and parallel composition, and \S\ref{ss:proof-safety-properties} safety properties. \S\ref{ss:proof-the-closed-system} describes the closed system and \S\ref{ss:proof-the-hypotheses-as-formal-pre} states the hypotheses as formal premises. \S\ref{ss:proof-the-theorem} proves the theorem, \S\ref{app:lean} reports its machine-checked version in Lean~4, and \S\ref{ss:proof-remarks} discusses why each hypothesis is needed.

\subsection{Processes, traces and composition}\label{ss:proof-processes-traces-and-composi}

\begin{definition}[Process]
A \emph{process} $A$ is a pair $(\alpha A, \mathit{Tr}(A))$ of an alphabet $\alpha A$, the set of events in which $A$ can take part, and a non-empty, prefix-closed set of finite traces $\mathit{Tr}(A) \subseteq (\alpha A)^*$. A trace records the visible events of one run, in order. Internal events are hidden and do not appear in traces.
\end{definition}

Any labelled transition system yields such a process: its traces are the sequences of visible labels along its finite runs from the initial state. In particular the wrapper, the human approvers and the LLM, however they are implemented, each denote a process.

\begin{definition}[Projection and parallel composition]
For a trace $\sigma$ and a set of events $X$, $\sigma{\restriction}X$ is the subsequence of the events of $\sigma$ that belong to $X$. The \emph{parallel composition} $A \parallel B$ synchronizes $A$ and $B$ on their common events $\alpha A \cap \alpha B$ and interleaves the others:
\[
\alpha(A \parallel B) = \alpha A \cup \alpha B, \qquad
\mathit{Tr}(A \parallel B) = \{\, \sigma \in (\alpha A \cup \alpha B)^* \mid \sigma{\restriction}\alpha A \in \mathit{Tr}(A) \land \sigma{\restriction}\alpha B \in \mathit{Tr}(B) \,\}.
\]
\end{definition}

This is the standard alphabetized parallel operator of CSP. It is associative and commutative, so we write $A \parallel B \parallel C$ without brackets.

\begin{definition}[Refinement]
For processes with the same alphabet, $A$ \emph{refines} $B$, written $B \sqsubseteq A$, if $\mathit{Tr}(A) \subseteq \mathit{Tr}(B)$: every behaviour of $A$ is a behaviour of $B$.
\end{definition}

\begin{lemma}[Monotonicity]\label{lem:mono}
If $\alpha B = \alpha B'$ and $B' \sqsubseteq B$, that is $\mathit{Tr}(B) \subseteq \mathit{Tr}(B')$, then $\mathit{Tr}(A \parallel B) \subseteq \mathit{Tr}(A \parallel B')$ for every process $A$.
\end{lemma}

\begin{proof}
The two compositions have the same alphabet $\alpha A \cup \alpha B$. Let $\sigma \in \mathit{Tr}(A \parallel B)$. By definition $\sigma{\restriction}\alpha A \in \mathit{Tr}(A)$ and $\sigma{\restriction}\alpha B \in \mathit{Tr}(B) \subseteq \mathit{Tr}(B')$. Since $\alpha B' = \alpha B$, this says exactly that $\sigma \in \mathit{Tr}(A \parallel B')$.
\end{proof}

\subsection{Safety properties}\label{ss:proof-safety-properties}

\begin{definition}[Safety property]
A \emph{safety property} over an alphabet $\Sigma$ is a prefix-closed set $\varphi \subseteq \Sigma^*$ of finite traces, the traces on which ``nothing bad has happened yet''. A process $S$ with $\alpha S \supseteq \Sigma$ \emph{satisfies} $\varphi$, written $S \models \varphi$, if $\sigma{\restriction}\Sigma \in \varphi$ for every $\sigma \in \mathit{Tr}(S)$.
\end{definition}

Restricting to finite traces loses nothing for safety: an infinite run violates a safety property exactly when one of its finite prefixes does \citep{alpern1985liveness}. Our property is
\[
\varphi = \mathbf{G}\big(\mathrm{exec}(p) \rightarrow \mathrm{Allow}(p)\big),
\]
read over the alphabet $\Sigma_\varphi$ of the wrapper's decision events $\mathrm{allow}(p)$ and the executor's effect events $\mathrm{exec}(p)$: a finite trace belongs to $\varphi$ if every $\mathrm{exec}(p)$ in it is preceded by an $\mathrm{allow}(p)$ that has not yet been consumed by an earlier $\mathrm{exec}(p)$. Under A1 and A4, $\mathrm{allow}(p)$ is emitted only when the contracts in force allow $p$ or a valid override exempts it. This set is prefix-closed, so $\varphi$ is a safety property. The invariants I1--I6 checked in \S\ref{sec:poc} are safety properties of the same kind, over the effects in the world.

\begin{lemma}[Safety is inherited by subsets]\label{lem:subset}
If $\mathit{Tr}(S) \subseteq \mathit{Tr}(S')$ and $S' \models \varphi$, then $S \models \varphi$.
\end{lemma}

\begin{proof}
Every $\sigma \in \mathit{Tr}(S)$ is in $\mathit{Tr}(S')$, so $\sigma{\restriction}\Sigma \in \varphi$.
\end{proof}

\subsection{The closed system}\label{ss:proof-the-closed-system}

The system has three parts:
\begin{itemize}
  \item the \emph{wrapper} $\mathcal{W}$: gateway, adapters, monitor, approval service, executor and audit log;
  \item the \emph{environment} $\mathcal{E}$ other than the LLM: human approvers and operators, the clock, and an adversary who may forge signatures with the keys it holds;
  \item the \emph{LLM} $\mathcal{L}$.
\end{itemize}
In the main text the closed system is written $\mathcal{W} \parallel \mathcal{L}$; here $\mathcal{W} \parallel \mathcal{E}$ plays the role of $\mathcal{W}$. We fix the \emph{proposal interface}
\[
I = \{\, \mathrm{propose}(s) \mid s \in \mathcal{S} \,\} \cup \{\, \mathrm{observe}(o) \mid o \in \mathcal{O} \,\},
\]
where $\mathcal{S}$ is the set of \emph{all} strings, well-formed or not, that the LLM can submit, and $\mathcal{O}$ is the set of all observations the wrapper can return to it: decisions, tool results and the data it reads.

\begin{definition}[Chaos]
The \emph{chaotic LLM} over $I$ is the process $\mathcal{L}_{\mathrm{chaos}}$ with $\alpha\mathcal{L}_{\mathrm{chaos}} = I$ and $\mathit{Tr}(\mathcal{L}_{\mathrm{chaos}}) = I^*$. It may propose any string and accept any observation, in any order, at any moment. It is the least refined process over $I$: $\mathcal{L}_{\mathrm{chaos}} \sqsubseteq A$ for every process $A$ with $\alpha A = I$.
\end{definition}

\subsection{The hypotheses as formal premises}\label{ss:proof-the-hypotheses-as-formal-pre}

Let $\mathcal{W}_{\mathrm{dep}}$, $\mathcal{E}_{\mathrm{dep}}$ and $\mathcal{L}$ be the deployed wrapper, the real environment and any LLM, and let $\mathcal{W}$ and $\mathcal{E}$ be the models that are verified.
\begin{description}[font=\normalfont\bfseries,leftmargin=2.5em,style=sameline]
  \item[H1] \emph{Complete mediation:} $\alpha\mathcal{L} = I$, and $\alpha\mathcal{L} \cap \alpha\mathcal{E}_{\mathrm{dep}} = \emptyset$. The LLM shares with the rest of the system only the proposal interface: it has no event in common with the executor, the tools, the registry or the approvers. Everything else it does, such as reasoning, generating code in its sandbox or writing to scratch memory, is internal and hidden. If it never performs some event of $I$, that event is simply absent from its traces.
  \item[H2, H3] \emph{Faithful wrapper:} $\mathcal{W} \sqsubseteq \mathcal{W}_{\mathrm{dep}}$ with $\alpha\mathcal{W} = \alpha\mathcal{W}_{\mathrm{dep}}$. Every behaviour of the deployed wrapper is a behaviour of the verified model. H2 gives this for the adapters: each concrete call is mapped to the action term that describes its full effect, so the model's $\mathrm{exec}(p)$ events describe the real effects. H3 gives it for the monitor, approval service and executor.
  \item[H4] \emph{Key integrity:} $\mathcal{E} \sqsubseteq \mathcal{E}_{\mathrm{dep}}$ with $\alpha\mathcal{E} = \alpha\mathcal{E}_{\mathrm{dep}}$. The environment model contains every behaviour of the real humans and adversaries. This holds as long as the adversary holds no more keys than the model grants it, and in particular fewer than a quorum, since a signature can be produced only with its key.
\end{description}

\subsection{The theorem}\label{ss:proof-the-theorem}

\begin{propositionstar}
Let $\varphi$ be a safety property over an alphabet $\Sigma_\varphi \subseteq \alpha\mathcal{W} \cup \alpha\mathcal{E}$ that does not mention events of the LLM. Under H1--H4,
\[
\mathcal{W} \parallel \mathcal{E} \parallel \mathcal{L}_{\mathrm{chaos}} \models \varphi
\quad\text{implies}\quad
\mathcal{W}_{\mathrm{dep}} \parallel \mathcal{E}_{\mathrm{dep}} \parallel \mathcal{L} \models \varphi
\quad\text{for every LLM } \mathcal{L}.
\]
\end{propositionstar}

\begin{proof}
Fix an LLM $\mathcal{L}$. We show
\begin{equation}\label{eq:chain}
\mathit{Tr}(\mathcal{W}_{\mathrm{dep}} \parallel \mathcal{E}_{\mathrm{dep}} \parallel \mathcal{L})
\subseteq \mathit{Tr}(\mathcal{W} \parallel \mathcal{E}_{\mathrm{dep}} \parallel \mathcal{L})
\subseteq \mathit{Tr}(\mathcal{W} \parallel \mathcal{E} \parallel \mathcal{L})
\subseteq \mathit{Tr}(\mathcal{W} \parallel \mathcal{E} \parallel \mathcal{L}_{\mathrm{chaos}}).
\end{equation}
All four systems have the same alphabet $\alpha\mathcal{W} \cup \alpha\mathcal{E} \cup I$, by the alphabet equalities in H1--H4.
\begin{enumerate}
  \item \emph{First inclusion (H2, H3).} Apply Lemma~\ref{lem:mono} with $A = \mathcal{E}_{\mathrm{dep}} \parallel \mathcal{L}$, $B = \mathcal{W}_{\mathrm{dep}}$ and $B' = \mathcal{W}$, using $\mathit{Tr}(\mathcal{W}_{\mathrm{dep}}) \subseteq \mathit{Tr}(\mathcal{W})$ and commutativity of $\parallel$.
  \item \emph{Second inclusion (H4).} Apply Lemma~\ref{lem:mono} with $A = \mathcal{W} \parallel \mathcal{L}$, $B = \mathcal{E}_{\mathrm{dep}}$ and $B' = \mathcal{E}$.
  \item \emph{Third inclusion (H1).} By H1, $\alpha\mathcal{L} = I = \alpha\mathcal{L}_{\mathrm{chaos}}$, and $\mathit{Tr}(\mathcal{L}) \subseteq I^* = \mathit{Tr}(\mathcal{L}_{\mathrm{chaos}})$, because every trace of $\mathcal{L}$ is a finite sequence of events of $I$. Apply Lemma~\ref{lem:mono} with $A = \mathcal{W} \parallel \mathcal{E}$, $B = \mathcal{L}$ and $B' = \mathcal{L}_{\mathrm{chaos}}$.
\end{enumerate}
The premise $\mathcal{W} \parallel \mathcal{E} \parallel \mathcal{L}_{\mathrm{chaos}} \models \varphi$ and Lemma~\ref{lem:subset}, applied to the chain~\eqref{eq:chain}, give $\mathcal{W}_{\mathrm{dep}} \parallel \mathcal{E}_{\mathrm{dep}} \parallel \mathcal{L} \models \varphi$. Since $\mathcal{L}$ was arbitrary, this holds for every LLM.
\end{proof}

\subsection{Machine-checked proof}\label{app:lean}

We have checked the proof above in the Lean~4 proof assistant \citep{moura2021lean4}. The formalization (\texttt{poc/lean/Prop1.lean}, about 170 lines, core Lean without libraries) follows this appendix definition by definition:
\begin{itemize}
  \item a process is an alphabet with a non-empty, prefix-closed set of finite traces;
  \item parallel composition, refinement, safety properties and chaos are defined as above;
  \item Lemma~\ref{lem:mono}, Lemma~\ref{lem:subset} and the complete form of Proposition~\ref{prop:chaos} are stated and proved, with H2/H3 and H4 as refinement premises and H1 as $\alpha\mathcal{L} = I$.
\end{itemize}
Lean accepts every proof without unproved steps. The only axiom the main theorem relies on is propositional extensionality, one of Lean's standard axioms. The file also checks the first item of Remark~\ref{rem:hyp} on a concrete system: a wrapper that is safe with chaos over a one-event interface, but unsafe with an LLM whose alphabet contains one more event, a direct effect on the world.

The formalization sharpened the statement in three small ways.
\begin{itemize}
  \item \emph{Part of H1 is not used.} The proof needs only $\alpha\mathcal{L} = I$; the second clause of H1, $\alpha\mathcal{L} \cap \alpha\mathcal{E}_{\mathrm{dep}} = \emptyset$, is never invoked. It follows anyway whenever the environment does not itself take part in proposals, and we keep it in H1 because it states the isolation requirement in engineering terms, but it is not a premise of the theorem.
  \item \emph{The alphabet of $\varphi$ is unconstrained.} The condition $\Sigma_\varphi \subseteq \alpha\mathcal{W} \cup \alpha\mathcal{E}$ is not needed either: the argument works for a safety property over any alphabet, because satisfaction is defined by projection.
  \item \emph{No commutativity is needed.} Monotonicity is proved in both arguments of $\parallel$ at once, which makes the three inclusions of~\eqref{eq:chain} two applications of a single lemma.
\end{itemize}
What the machine check covers is the reasoning from the hypotheses to the conclusion. It does not establish the hypotheses themselves: whether a deployed wrapper refines its model (H2, H3), whether isolation enforces H1, or whether keys are safe (H4) remain engineering obligations, discussed in \S\S\ref{sec:security} and~\ref{sec:h2}.

\subsection{Remarks}\label{ss:proof-remarks}

\begin{remark}[What the proof does not need]
The proof uses nothing about $\mathcal{L}$ except its alphabet. In particular it does not assume that the LLM is aligned, deterministic, finite-state, or unaffected by injected input: a jailbroken model, a model steered by an attacker, and a model that is simply wrong are all processes over $I$ and therefore refine chaos. This is the formal content of ``safety is a property of the wrapper, not of the model''.
\end{remark}

\begin{remark}[Why each hypothesis is needed]\label{rem:hyp}
Each hypothesis closes one way in which the conclusion fails.
\begin{itemize}
  \item Without H1 the LLM could share an event with the world, say a direct network call $\mathrm{http}(u)$, that is not in $I$. Then $\alpha\mathcal{L} \neq \alpha\mathcal{L}_{\mathrm{chaos}}$, Lemma~\ref{lem:mono} does not apply, and the composition with $\mathcal{L}$ has behaviours that the verified system lacks.
  \item Without H2 or H3 the deployed wrapper could have a behaviour that the model lacks, such as an adapter that types a payment as a read, or a monitor bug. The first inclusion of~\eqref{eq:chain} then fails.
  \item Without H4 an adversary holding a quorum of keys could produce overrides that the environment model cannot. The second inclusion then fails.
\end{itemize}
\end{remark}

\begin{remark}[Safety only]
The argument holds because $\varphi$ is a safety property, which by Lemma~\ref{lem:subset} is preserved when behaviours are removed. It does not transfer liveness. ``The agent eventually completes its task'' cannot be proved against chaos, which may never propose anything, and if proved for a cooperative model of the LLM it can still fail for a real LLM that never proposes anything useful. This is why unbounded obligations are rejected at authoring and bounded obligations are fulfilled by the wrapper itself (Table~\ref{tab:enforce}).
\end{remark}

\begin{remark}[From the theorem to the proof of concept]
The premise of the theorem quantifies over all strings $\mathcal{S}$, which is infinite. The model checkers of \S\ref{sec:poc} establish it for a finite alphabet of 19 representative proposals.
\begin{itemize}
  \item This alphabet covers every tool, both well-typed and ill-typed arguments, and every outcome of the monitor's predicates in the scenario: approved and unapproved payees, amounts within and beyond each limit, every data class and destinations inside and outside the EU.
  \item Lifting the result to all of $\mathcal{S}$ needs one further step. Every string must be mapped by the adapters to a member of finitely many classes, such that the monitor and the invariants cannot distinguish two members of the same class. Unparseable strings, for instance, all fall into one class, which is denied.
  \item The nuXmv export of \S\ref{sec:unbounded} already uses this predicate-abstraction argument for money and time. Making it complete for the proposal alphabet is part of H3 and of our future work.
\end{itemize}
\end{remark}

\end{document}